\PassOptionsToPackage{table}{xcolor}
\documentclass[11pt, a4paper]{techreport}

\usepackage[authoryear, sort&compress, round]{natbib}
\usepackage{amsmath,amsfonts,bm}

\def\eqref#1{equation~\ref{#1}}

\def\1{\bm{1}}

\DeclareMathAlphabet{\mathsfit}{\encodingdefault}{\sfdefault}{m}{sl}
\SetMathAlphabet{\mathsfit}{bold}{\encodingdefault}{\sfdefault}{bx}{n}

\usepackage{placeins}
\usepackage{tikz,pgfplots}
\pgfplotsset{compat=1.17}
\usepgfplotslibrary{groupplots}
\pgfplotsset{compat=1.18}
\definecolor{sFiveAccent}{HTML}{943762}
\providecommand{\sFiveStat}[2]{\ensuremath{#1\,{\scriptstyle\pm}\,#2}}

\usepackage{hyperref}
\usepackage{url}
\usepackage{amsmath,amssymb,amsthm}

\usepackage{booktabs}
\usepackage{graphicx}
\usepackage{microtype}
\usepackage{subcaption}
\usepackage[table]{xcolor}
\usepackage{wrapfig}
\usepackage{enumitem}
\usepackage{adjustbox}
\usepackage{xcolor}
\usepackage{tikz}
\usepackage{multirow}
\DeclareMathSizes{4.2}{4.2}{3.0}{2.4}
\DeclareMathSizes{4.5}{4.5}{3.2}{2.6}
\DeclareMathSizes{4.6}{4.6}{3.3}{2.6}
\DeclareMathSizes{5.5}{5.5}{3.9}{3.0}
\pgfplotsset{compat=1.18}
\usepgfplotslibrary{groupplots,fillbetween}
\usetikzlibrary{arrows.meta,shapes,shapes.geometric,positioning,calc,fit,backgrounds}
\usepackage{etoolbox}
\usepackage{algorithm}
\usepackage{algpseudocode}
\providecommand{\sFiveStat}[2]{\ensuremath{#1\,{\scriptstyle\pm}\,#2}}
\providecommand{\sFiveYes}{\ensuremath{\checkmark}}
\providecommand{\sFiveNo}{\ensuremath{\times}}
\ifdefined\sFiveTableBox\else\newsavebox{\sFiveTableBox}\fi
\providecommand{\sFiveTabular}[3]{%
  \sbox{\sFiveTableBox}{\setlength{\tabcolsep}{0pt}\begin{tabular}{#2}#3\end{tabular}}%
  \ifdim\wd\sFiveTableBox>\linewidth\PackageWarning{s5}{Table natural width exceeds line}\fi%
  \setlength{\tabcolsep}{\dimexpr(\linewidth-\wd\sFiveTableBox)/#1\relax}%
  \begin{tabular}{#2}#3\end{tabular}}
\definecolor{sFiveProbe}{HTML}{A77700}
\definecolor{sFiveReference}{HTML}{0072B2}
\definecolor{sFiveAutonomous}{HTML}{00876C}
\definecolor{sFiveProbeTint}{HTML}{FFF5D9}
\definecolor{sFiveReferenceTint}{HTML}{E9F2FA}
\definecolor{sFiveAutonomousTint}{HTML}{E6F3ED}
\definecolor{sFiveProbeCell}{HTML}{F9E4A7}
\definecolor{sFiveReferenceCell}{HTML}{CCE2F1}
\definecolor{sFiveAutonomousCell}{HTML}{C6E6D8}
\definecolor{sFiveDenseTint}{HTML}{F3F3F3}
\definecolor{sFiveBaseline}{HTML}{6B6B6B}
\makeatletter
\algnewcommand{\LState}[1]{\State\parbox[t]{\dimexpr\linewidth-\ALG@thistlm}{\strut#1\strut}}
\makeatother

\definecolor{sTwoTeal}{HTML}{007D65}
\definecolor{sTwoBlue}{HTML}{0072B2}
\definecolor{sTwoOrange}{HTML}{C17A00}
\definecolor{sTwoGray}{HTML}{737373}
\definecolor{sTwoPale}{HTML}{EFF7F4}
\pgfplotsset{sTwoTeaserAxis/.style={
  font=\footnotesize, tick label style={font=\footnotesize},
  label style={font=\small}, axis line style={black!45,line width=.5pt},
  tick style={black!60}, grid style={black!12,densely dotted},
  ymajorgrids=true, tick align=outside, clip=false,
  scaled ticks=false, /pgf/number format/1000 sep={}}}

\usepackage{tabularx,array,makecell}
\definecolor{headblue}{HTML}{071D4A}
\definecolor{lightblue}{HTML}{F2F6FC}
\definecolor{lightgreen}{HTML}{F1F8EE}
\definecolor{rulegray}{HTML}{CCD2DC}

\usepackage{fontawesome5}

\newcolumntype{L}{>{\centering\arraybackslash\bfseries}p{2.6cm}}
\newcolumntype{C}[1]{>{\centering\arraybackslash}m{#1}}

\makeatletter
\newcommand{\rowstretch}[1]{%
  \global\setbox\@arstrutbox\hbox{%
    \vrule
      \@height #1\ht\strutbox
      \@depth  #1\dp\strutbox
      \@width  0pt}}
\makeatother

\makeatletter
\renewcommand\paragraph{\@startsection{paragraph}{4}{\z@}%
  {1ex \@plus .2ex \@minus .2ex}%
  {-1em}%
  {\normalfont\normalsize\bfseries}}
\makeatother

\renewcommand{\mid}{\,|\,}

\newcommand{\rev}[1]{#1}



\usepackage[capitalize,nameinlink]{cleveref}

\newtheorem{proposition}{Proposition}

\crefname{figure}{Fig.}{Figs.}
\crefname{table}{Tab.}{Tabs.}
\Crefname{table}{Table}{Tables}
\crefname{section}{\S}{\S\S}
\Crefname{section}{Section}{Sections}
\crefname{subsection}{\S}{\S\S}
\Crefname{subsection}{Section}{Sections}
\crefname{subsubsection}{\S}{\S\S}
\Crefname{subsubsection}{Section}{Sections}
\crefname{equation}{Equation}{Equations}
\Crefname{equation}{Equation}{Equations}
\crefname{algorithm}{Algorithm}{Algorithms}
\Crefname{algorithm}{Algorithm}{Algorithms}
\crefname{appendix}{App.}{Apps.}
\Crefname{appendix}{App.}{Apps.}
\crefname{proposition}{Proposition}{Propositions}
\Crefname{proposition}{Proposition}{Propositions}

\crefalias{subsection}{section}
\crefalias{subsubsection}{section}

\AddToHook{cmd/appendix/before}{%
  \crefalias{section}{appendix}%
  \crefalias{subsection}{appendix}%
  \crefalias{subsubsection}{appendix}%
}

\logo{assets/MBZUAI_Logo_EN_Dark_Navy_Blue_RGB} 

\addlink[\faGlobe]{Project page}{https://mbzuai-oryx.github.io/S2-JEPA/}
\addlink[\faGithub]{Code}{https://github.com/mbzuai-oryx/S2-JEPA}

\titlelogo[1.6cm]{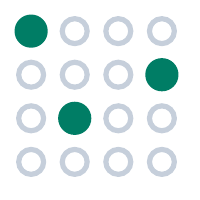}
\renewcommand{\titlefont}{\color{black}\normalfont\bfseries\fontsize{19}{22}\selectfont} 
\title{S$^2$-JEPA: Self-Sparsifying Representations in Joint-Embedding Predictive Architectures}

\author[1]{Shravan Venkatraman}
\author[1]{Abdelrahman Shaker}
\author[1,2]{Rao Muhammad Anwer}
\author[1,3]{Salman Khan}
\author[1,4]{Fahad~Shahbaz~Khan}
\affil[1]{Mohamed bin Zayed University of AI}
\affil[2]{Aalto University}
\affil[3]{Australian National University}
\affil[4]{Link\"oping University}

\begin{abstract}
Rectified LpJEPA enables direct control over representation sparsity in joint-embedding predictive architectures (JEPA), yet its performance degrades as representations approach extreme sparsity. We show that much of this degradation is an optimization cost rather than a limit of the sparse code, as aggressive sparsity shrinks gradients and limits early formation of informative features. We therefore introduce S$^2$-JEPA, a self-sparsifying JEPA that paces sparsification from loss curvature and corrects optimization strength from code density, adapting both throughout learning without labels or reference runs. At $\sim 96\%$ sparsity, reference-free S$^2$-JEPA improves frozen encoder and sparse projector accuracy over fixed-sparse training by up to $14.4$ and $14.5$ points, and exceeds its dense counterpart on CIFAR-100 and STL-10, while retaining $97.2\%$ of its accuracy on ImageNet-100. On ImageNet-1K, it improves encoder accuracy by $10.0$ points over fixed-sparse training at the same $95\%$ sparsity, with gains consistent across ResNet and ViT backbones and four optimizers. Pretrained on CIFAR-100, S$^2$-JEPA improves mean transfer accuracy across five datasets by $8.7$ points over fixed-sparse training, matches dense transfer accuracy, and outperforms dense JEPA codes in nearest-neighbor retrieval while using $12\times$ less storage. On the full ImageNet-1K gallery, its codes enable $11.4\times$ faster exact search on CPU and $3.1\times$ faster on GPU, with a $10\times$ smaller index.
\end{abstract}

\begin{document}

\maketitle

\section{Introduction}
\label{sec:intro}

\begin{wrapfigure}{r}{0.42\textwidth}
\centering
\vspace{-5pt}
\begingroup
\input{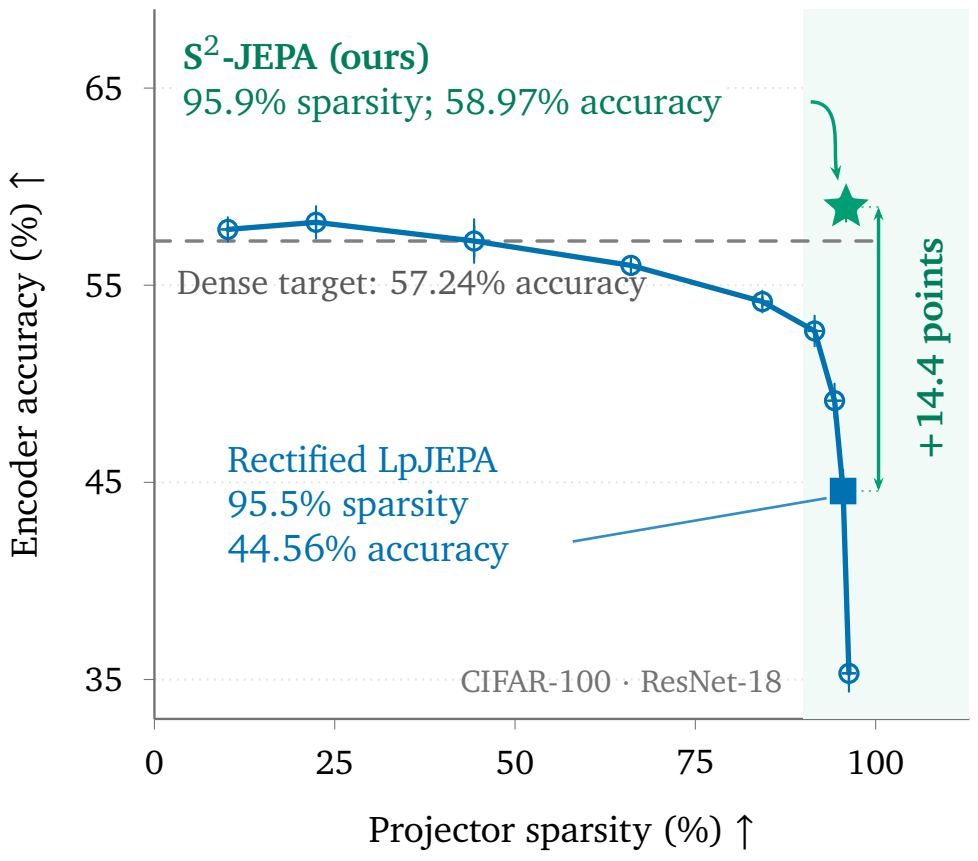}
\definecolor{s2WrapBlue}{HTML}{0072B2}
\definecolor{s2WrapGreen}{HTML}{009E73}
\begin{tikzpicture}
\vspace{-2pt}
\begin{axis}[
  width=\linewidth,height=.90\linewidth,
  xmin=0,xmax=113,ymin=33,ymax=69,
  xtick={0,25,50,75,100},ytick={35,45,55,65},
  xlabel={Projector sparsity (\%) $\uparrow$},
  ylabel={Encoder accuracy (\%) $\uparrow$},
  font=\fontsize{7}{8}\selectfont,
  tick label style={font=\fontsize{6.5}{7.5}\selectfont},
  label style={font=\fontsize{7}{8}\selectfont},
  axis lines=left,axis line style={black!55,line width=.45pt,-},
  tick align=outside,tick style={black!55},
  major tick length=2pt,
  ymajorgrids=true,grid style={black!10,densely dotted},
  scaled ticks=false,clip=true,
  /pgf/number format/1000 sep={},
  every axis plot/.append style={line cap=round},
]
\fill[s2WrapGreen!5] (axis cs:90,33) rectangle (axis cs:113,69);
\addplot[black!50,dashed,line width=.65pt,domain=0:100,samples=2]
  {\STwoTeaserDenseAccuracy};
\addplot[s2WrapBlue,line width=1pt,mark=o,mark size=1.7pt,
  mark options={fill=white,line width=.6pt},
  error bars/.cd,x dir=both,x explicit,y dir=both,y explicit,
  error bar style={line width=.45pt},error mark options={mark size=1.2pt}]
  table[col sep=comma,x=sparsity,y=accuracy,
    x error=sparsity_sd,y error=accuracy_sd]{fig/teaser_fixed_targets.csv};
\addplot[only marks,s2WrapBlue,mark=square*,mark size=2.3pt]
  coordinates {(\STwoTeaserFixedSparsity,\STwoTeaserFixedAccuracy)};
\addplot[only marks,s2WrapGreen,mark=none,
  error bars/.cd,x dir=both,x explicit,y dir=both,y explicit,
  error bar style={line width=.65pt},error mark options={mark size=1.6pt}]
  table[col sep=comma,x=sparsity,y=accuracy,
    x error=sparsity_sd,y error=accuracy_sd]{fig/teaser_autonomous.csv};
\node[star,star points=5,star point ratio=2.2,fill=s2WrapGreen,
  draw=s2WrapGreen,inner sep=0pt,minimum size=8pt]
  at (axis cs:\STwoTeaserAutoSparsity,\STwoTeaserAutoAccuracy) {};
\node[anchor=north west,align=left,text=s2WrapGreen!80!black,
  font=\fontsize{7}{8.4}\selectfont,fill=white,inner sep=1pt]
  at (axis cs:3,68)
  {\textbf{S$^2$-JEPA (ours)}\\
   \STwoTeaserSparsityDisplay\% sparsity; \STwoTeaserAutoDisplay\% accuracy};
\draw[s2WrapGreen,line width=.65pt,-{Stealth[length=2.8pt]}]
  (axis cs:91,64.3) to[out=0,in=100]
  (axis cs:94.8,60.3);
\node[anchor=north west,text=black!65,inner sep=0pt,
  font=\fontsize{6.5}{7.5}\selectfont]
  at (axis cs:3,55.8) {Dense target: \STwoTeaserDenseDisplay\% accuracy};
\node[anchor=north west,align=left,text=s2WrapBlue,inner sep=0pt,
  font=\fontsize{7}{8.4}\selectfont]
  at (axis cs:10,47.0)
  {Rectified LpJEPA\\
   \STwoTeaserFixedSparsityDisplay\% sparsity\\
   \pgfmathprintnumber[fixed,precision=2]{\STwoTeaserFixedAccuracy}\% accuracy};
\draw[s2WrapBlue!80,line width=.5pt]
  (axis cs:58,42.0) -- (axis cs:93.2,44.2);
\draw[s2WrapGreen,line width=.65pt,
  {Stealth[length=2.5pt]}-{Stealth[length=2.5pt]}]
  (axis cs:100.4,\STwoTeaserFixedAccuracy) --
  (axis cs:100.4,\STwoTeaserAutoAccuracy);
\draw[s2WrapGreen!65,line width=.4pt,densely dotted]
  (axis cs:97,\STwoTeaserAutoAccuracy) --
  (axis cs:100.4,\STwoTeaserAutoAccuracy)
  (axis cs:97,\STwoTeaserFixedAccuracy) --
  (axis cs:100.4,\STwoTeaserFixedAccuracy);
\node[anchor=south east,align=right,text=black!55,inner sep=1pt,
  font=\fontsize{6}{7}\selectfont]
  at (axis cs:88,34)
  {CIFAR-100 $\cdot$ ResNet-18};
\node[rotate=90,anchor=center,text=s2WrapGreen!80!black,
  inner sep=0pt,font=\fontsize{7}{8}\selectfont]
  at (axis cs:108,{(\STwoTeaserFixedAccuracy+\STwoTeaserAutoAccuracy)/2})
  {\textbf{+\STwoTeaserGainFixed\ points}};
\end{axis}
\end{tikzpicture}
\endgroup
\caption{\textbf{S$^2$-JEPA recovers accuracy under high sparsity.}
At comparable projector sparsity, it outperforms the fixed-target
Rectified LpJEPA setting (square) and exceeds the dense target (dashed).}
\vspace{-20pt}
\label{fig:s2_teaser_results}
\end{wrapfigure}

Sparse representations encode inputs using vectors with mostly zero
coordinates. They reduce retrieval-index storage \citep{csr2025,csrv2}, allow
inference to skip inactive computations \citep{kurtz2020,mirzadeh2024}, and
make learned features easier to inspect \citep{cunningham2024,gao2024}.
Sparse coding also models efficient information processing in sensory systems
\citep{olshausen1996emergence}. These benefits motivate learning sparse
representations directly during self-supervised training.

Joint-Embedding Predictive Architectures (JEPA) \citep{jepa} learn by
aligning embeddings of augmented views. LeJEPA \citep{lejepa} prevents
collapse through distribution matching, and CNN-JEPA \citep{cnnjepa} extends
JEPAs to convolutional encoders. Rectified LpJEPA \citep{kuang2026}
extends this approach to sparse representations using a rectified target whose
mean controls the expected active fraction. Unlike penalty-based
SparseJEPA \citep{sparsejepa}, this sets the sparsity level directly, so
training procedures can be compared at matched sparsity. However, its accuracy
drops sharply near $95\%$ sparsity, especially under a practical $100$-epoch
budget. On CIFAR-100, a fixed target at $95.5\%$ sparsity loses $12.7$
points of frozen encoder accuracy relative to the dense target. We call this
drop the \emph{sparsity cliff}.

Similar cliffs also occur with activation penalties \citep{glorot2011,prosparse},
top-$k$ selection \citep{topk,makhzani2013,gao2024,csrv2}, and gradual weight
sparsification \citep{zhugupta2017,rigl2020,hoefler2021}. Prior work links
this degradation to impaired gradient flow \citep{evci} and
normalization-induced gradient skew \citep{sparseopt2026}, leading to
sparsity-aware parameterizations \citep{supar}, learning-rate schedules
\citep{silo}, and gradual sparsification \citep{csrv2,prosparse}. Yet it
remains unclear whether the loss comes from the sparse code or from its
training dynamics. Existing corrections also rely on proxy models, labeled
validation data, or sweeps that must be repeated for each optimizer, backbone,
or training budget.

We find that much of the cliff is an optimization cost that training can recover. With $10 \times$ more
updates, the fixed-target encoder reaches dense accuracy at $97.4\%$ sparsity
($65.1\%$ vs.\ $65.3\%$), although projector accuracy remains $4.8$ points
lower. We identify two causes. First, sparse targets shrink gradients.
Without optimizer-side rescaling, parameter movement falls to $0.18\times$
that of dense training. Second,
high sparsity from the start restricts feature formation, causing an
additional loss even at matched update magnitude. Both effects vary across training settings. Across various combinations of
dataset, backbone, and optimizer, the encoder gap ranges from $1.7$ to $12.7$
points, and dense and sparse runs prefer different update magnitudes.
A correction that improves CIFAR-100 encoder accuracy by $5.0$ points reduces ImageNet-100 projector accuracy by $3.1$ points when used throughout training. Thus, fixed corrections do not transfer reliably across settings.

We introduce S$^2$-JEPA, which adapts both corrections using measurements from
the current run. Sparsity pacing lowers the target mean after loss curvature
indicates adaptation, while magnitude correction scales the update magnitude
from code density and remains active only during a movement shortfall. The
method requires no labels or
reference runs. At about $96\%$ sparsity on CIFAR-100, it improves frozen encoder
accuracy by $14.4$ points over the fixed target, $14.5$ points for the sparse projector code, and by $1.7$ points over \rev{dense target} (\cref{fig:s2_teaser_results}). Its frozen encoder matches or outperforms dense transfer accuracy across all five downstream datasets while maintaining 95–96\% sparsity. With longer training, it comes within $0.5$ points of dense ImageNet-100 accuracy using $20\times$ fewer active coordinates. \rev{On ImageNet-1K, it improves encoder accuracy by $10.0$ points over the fixed target at the same $95\%$ sparsity, while enabling $11.4\times$ faster exact search across $1.28$M images on CPU.}

\noindent \textbf{Contributions.}
\begin{itemize}[leftmargin=1.5em,itemsep=2pt,topsep=2pt]
\item We show that the sparsity cliff in JEPA is largely an optimization cost, driven by density-dependent gradient shrinkage and restricted feature
formation under early sparsification.

\item We propose S$^2$-JEPA, which uses loss curvature to pace sparsification and code density to correct update magnitude, applying each only when needed without labels or reference runs.

\item We evaluate S$^2$-JEPA across multiple datasets, backbones, optimizers, and training budgets\rev{, up to ImageNet-1K}. It improves on fixed-sparse Rectified LpJEPA in every setting, exceeds dense encoder accuracy on CIFAR-100 and STL-10, and remains competitive with dense
training everywhere else. Its sparse codes retrieve better than dense JEPA codes, even when these are compressed to the same size\rev{, and make search up to $11.4\times$ faster on large galleries}.

\end{itemize}

\section{Related Work}
\label{sec:related}

Here, we position S$^2$-JEPA within two lines of work: sparse representation
learning and optimization and scheduling under sparsity. Much of the existing
work focuses on weight sparsity or codes added after pretraining
\citep{hoefler2021}. In contrast, we study activation sparsity learned during
self-supervised pretraining.

\subsection{Sparse representation learning}
\label{sec:related_sparse}

Sparse representations have a long history, from sparse coding of natural
images \citep{olshausen1996emergence} to rectifier networks \citep{glorot2011}.
Activation sparsity is also used to improve inference efficiency in CNNs and
LLMs, often through regularization or modified activation functions
\citep{kurtz2020,mirzadeh2024,prosparse}. Sparse autoencoders and top-$k$
codes \citep{makhzani2013,cunningham2024,gao2024}, as well as compact
embeddings \citep{matryoshka2022,csr2025}, learn sparse representations for
interpretability or retrieval. These methods provide direct control over the
number of active units, but typically start from a densely pretrained model
and introduce sparsity afterwards. We compare S$^2$-JEPA codes with a TopK sparse autoencoder in \cref{app:sae}.

Closer to our setting are methods that learn sparse or non-negative
representations during self-supervised training. Non-negative contrastive
learning \citep{ncl} constrains contrastive features to be non-negative,
which induces sparsity. SparseJEPA \citep{sparsejepa} adds a penalty that
encourages latent variables to be shared across semantically related features.
Rectified LpJEPA \citep{kuang2026} matches features to a rectified generalized
Gaussian whose target distribution determines the expected sparsity. We build
on this formulation because its location $\mu$ provides direct control over
sparsity. For post-hoc codes, CSRv2 \citep{csrv2} reports dead neurons and
unstable training at very small $k$, which it addresses through $k$-annealing
and a supervised contrastive loss. S$^2$-JEPA instead studies why sparse JEPA
representations learned directly during pretraining degrade at extreme
sparsity, and adapts the training process rather than introducing a new
sparsity objective.

\subsection{Optimization and scheduling under sparsity}
\label{sec:related_opt}

Sparsity also changes optimization. Sparse networks can suffer from poor
gradient flow at initialization \citep{evci}, normalization can skew gradients
across neurons \citep{sparseopt2026}, and the best learning rate and
initialization can vary with density \citep{supar}. Learning rate schedules
after pruning also affect performance \citep{renda2020,silo}. These methods
address such effects using rules defined in advance from density or a fixed
schedule, primarily for weight sparsity. Our square-root factor is a similar
density-based correction. S$^2$-JEPA adds feedback to determine whether this
correction is needed---it applies correction only when the optimizer's
layerwise scaling is saturated, keeps it while the run misses its movement
targets and movement continues to fall, and increases it only while training
remains stable (\cref{sec:reffree}).

Several methods also introduce sparsity gradually, including gradual magnitude
pruning \citep{zhugupta2017}, pruning with regrowth \citep{granet2021},
progressive sparsity regularization in LLMs \citep{prosparse}, and
$k$-annealing for ultra-sparse embeddings \citep{csrv2}. AC/DC
\citep{acdc2021} instead alternates between dense and sparse phases. Our
results similarly show that delaying sparsification helps; a linear schedule
alone raises CIFAR-100 encoder accuracy from $44.56$ to $53.47$
(\cref{tab:s5_openloop}), while abrupt switches between dense and sparse
targets perform worse than gradual schedules in our setting
(\cref{tab:s5_abrupt}). Prior schedules map training time to a sparsity level
chosen in advance, requiring the pace to be tuned for each setting. S$^2$-JEPA
instead uses training dynamics to choose the next target, taking larger steps
while curvature falls, smaller steps otherwise, and holding $\mu$ after a
sharp change.

Other methods adapt sparsity using feedback. Dynamic pruning with feedback
\citep{dpf2020} uses updates from dense weights to reactivate pruned weights,
while RigL \citep{rigl2020} uses gradients to select connections for regrowth.
Curvature-based pruning \citep{obd1990,woodfisher2020} uses second-order
information to decide which weights to remove. STR \citep{str2020} learns
layerwise thresholds through gradient descent, while \citet{aloradi2026}
adjust the $\ell_1$ strength so that measured sparsity tracks a target. In
these methods, feedback determines which units are zero or how a sparsity level
is reached. In S$^2$-JEPA, the final target is fixed by $\mu_{\min}$; feedback
instead controls how quickly it is approached and how much the update is
corrected. S$^2$-JEPA therefore uses two feedback loops: curvature controls
target pacing, while optimizer saturation and parameter movement gate the LR
correction.

\section{Background}
\label{sec:background}

Rectified LpJEPA \citep{kuang2026} learns sparse, non-negative representations
by rectifying the projector output and regularizing its distribution. Given two
augmented views $x$ and $x'$ of the same input, it computes
$z = \mathrm{ReLU}(h_\theta(x))$ and $z' = \mathrm{ReLU}(h_\theta(x'))$, where
$h_\theta$ is the encoder followed by the projector and
$z,z' \in \mathbb{R}_{\geq 0}^{D}$, with $D=512$ ($2048$ on ImageNet-100).
The ReLU activation allows individual coordinates to be exactly zero. The
training objective combines an invariance loss with Rectified Distribution
Matching Regularization,
\begin{equation}
\label{eq:loss}
\small
L_\mu(\theta)
=
\alpha\,\mathbb{E}\lVert z-z'\rVert_2^2
+
\lambda\,\mathbb{E}_{c}\!\left[
W_2^2\!\left(P_{c^\top z},P_{c^\top y_\mu}\right)
+
W_2^2\!\left(P_{c^\top z'},P_{c^\top y_\mu}\right)
\right],
\qquad
y_\mu \sim \textstyle\prod_{i=1}^{D}\mathcal{RGN}_p(\mu,\sigma).
\end{equation}
where $\alpha$ and $\lambda$ weight the two terms, $c$ is sampled uniformly
from the unit sphere, and $W_2$ denotes the 2-Wasserstein distance. Each
coordinate of $y_\mu$ follows a rectified generalized Gaussian distribution,
obtained by applying ReLU to a generalized Gaussian random variable with
location $\mu$ and scale $\sigma$.

The probability that a target coordinate is nonzero determines its expected
active fraction,
\begin{equation}
\label{eq:sparsitylaw}
\frac{\mathbb{E}\lVert y_\mu\rVert_0}{D}
=
\Phi_{\mathcal{GN}_p(0,1)}
\!\left(\frac{\mu}{\sigma}\right).
\end{equation}
For fixed $p$ and $\sigma$, $\mu$ controls target sparsity, allowing comparisons at the same target. Unless stated otherwise, we use $p=1$ and $\sigma=\sigma_{\mathrm{GN}}=1/\sqrt{2}$ following \citet{kuang2026}. At $\mu=0$, the target has $50\%$ zeros (which we call dense), while $\mu=-2.5$ gives about $98.5\%$ zeros. Learned codes are denser, reaching $95.5\%$ zeros on CIFAR-100 at $\mu=-2.5$. We report sparsity on learned projector outputs and denote their active fraction by $f$. We otherwise follow the optimization setup of \citet{kuang2026} and use LARS \citep{lars}, which scales each layer's update by its weight-to-gradient norm ratio.

\section{Diagnosing the Sparsity Cliff}
\label{sec:diagnosis}

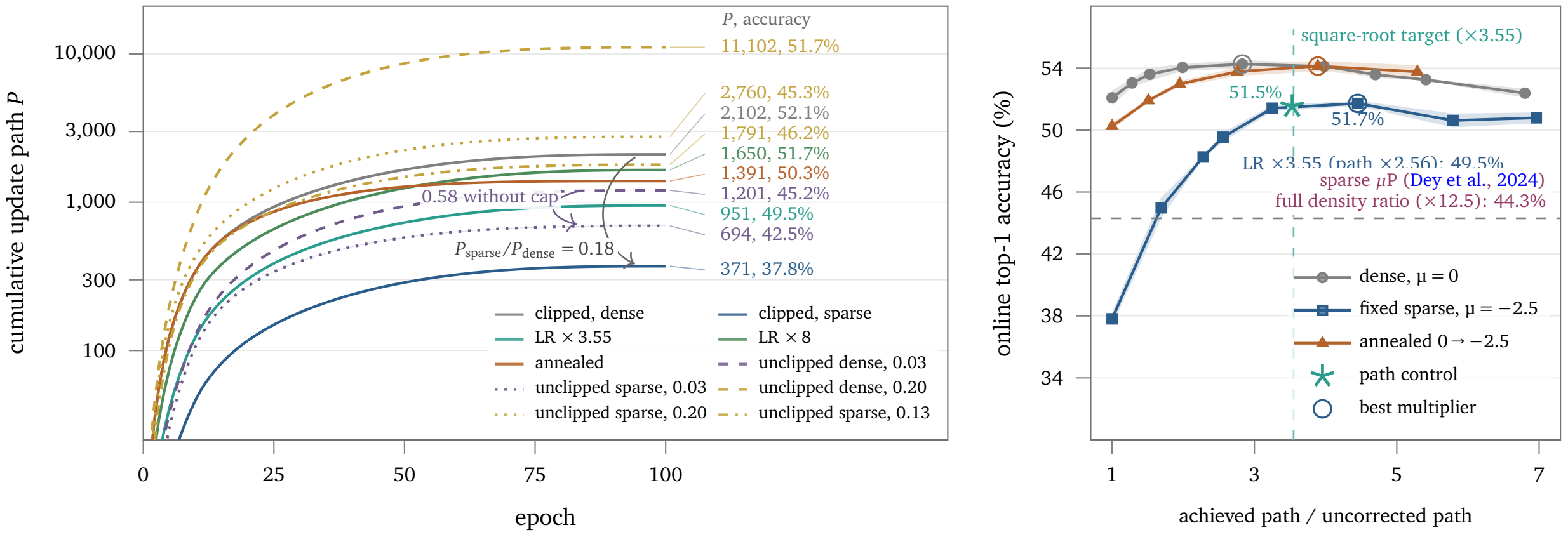
\begin{figure}[t]
\centering
\begin{minipage}[t]{0.60\textwidth}
\centering\vspace{0pt}
\begin{tikzpicture}
\color{black}
\pgfplotsset{every axis/.append style={
  font=\fontsize{7}{8}\selectfont,
  line width=0.5pt,
  tick style={line width=0.4pt},
  xmajorgrids=false, ymajorgrids=true,
  grid style={line width=0.3pt,draw=black!10},
  axis line style={draw=black!55},
  tick align=outside, tick pos=left
}}

\definecolor{cDense}{HTML}{808080}
\definecolor{cFixed}{HTML}{2B5D8C}
\definecolor{cSqrt}{HTML}{2A9D8F}
\definecolor{cBest}{HTML}{4C8C5A}
\definecolor{cAnneal}{HTML}{B5622A}
\definecolor{cUnclipped}{HTML}{6F5A8A}
\definecolor{cRetuned}{HTML}{C4A23C}

\begin{axis}[
  width=\linewidth,
  height=6.1cm,
  xlabel={epoch},
  ylabel={cumulative update path \textit{P}},
  xlabel style={font=\fontsize{7}{8}\selectfont},
  ylabel style={font=\fontsize{7}{8}\selectfont},
  tick label style={font=\fontsize{6}{7}\selectfont},
  ymode=log,
  log basis y=10,
  xmin=0,
  xmax=154,
  ymin=25,
  ymax=21000,
  xtick={0,25,50,75,100},
  xticklabels={0,25,50,75,100},
  ytick={100,300,1000,3000,10000},
  yticklabels={100,300,{1,000},{3,000},{10,000}},
  legend columns=2,
  legend style={
    at={(0.99,0.015)},
    anchor=south east,
    font=\fontsize{5.2}{6}\selectfont,
    draw=none,
    fill=white,
    fill opacity=0.95,
    draw opacity=0.85,
    text opacity=1,
    column sep=2pt,
    row sep=0pt,
    inner sep=1.5pt,
    nodes={inner sep=1pt}
  },
  legend cell align=left,
  legend image post style={scale=0.5},
]

\addplot[draw=none,forget plot,name path=hiDense]
  table[col sep=comma,x=epoch,y=hi]{fig/p_dense.csv};
\addplot[draw=none,forget plot,name path=loDense]
  table[col sep=comma,x=epoch,y=lo]{fig/p_dense.csv};
\addplot[cDense!35,forget plot]
  fill between[of=hiDense and loDense];

\addplot[draw=none,forget plot,name path=hiFixed]
  table[col sep=comma,x=epoch,y=hi]{fig/p_fixed.csv};
\addplot[draw=none,forget plot,name path=loFixed]
  table[col sep=comma,x=epoch,y=lo]{fig/p_fixed.csv};
\addplot[cFixed!35,forget plot]
  fill between[of=hiFixed and loFixed];

\addplot[draw=none,forget plot,name path=hiSqrt]
  table[col sep=comma,x=epoch,y=hi]{fig/p_sqrt.csv};
\addplot[draw=none,forget plot,name path=loSqrt]
  table[col sep=comma,x=epoch,y=lo]{fig/p_sqrt.csv};
\addplot[cSqrt!35,forget plot]
  fill between[of=hiSqrt and loSqrt];

\addplot[draw=none,forget plot,name path=hiBest]
  table[col sep=comma,x=epoch,y=hi]{fig/p_flat8.csv};
\addplot[draw=none,forget plot,name path=loBest]
  table[col sep=comma,x=epoch,y=lo]{fig/p_flat8.csv};
\addplot[cBest!35,forget plot]
  fill between[of=hiBest and loBest];

\addplot[draw=none,forget plot,name path=hiAnneal]
  table[col sep=comma,x=epoch,y=hi]{fig/p_anneal.csv};
\addplot[draw=none,forget plot,name path=loAnneal]
  table[col sep=comma,x=epoch,y=lo]{fig/p_anneal.csv};
\addplot[cAnneal!35,forget plot]
  fill between[of=hiAnneal and loAnneal];

\addplot[draw=none,forget plot,name path=hiNoClipDense]
  table[col sep=comma,x=epoch,y=hi]{fig/p_ncd.csv};
\addplot[draw=none,forget plot,name path=loNoClipDense]
  table[col sep=comma,x=epoch,y=lo]{fig/p_ncd.csv};
\addplot[cUnclipped!30,forget plot]
  fill between[of=hiNoClipDense and loNoClipDense];

\addplot[draw=none,forget plot,name path=hiNoClipSparse]
  table[col sep=comma,x=epoch,y=hi]{fig/p_ncs.csv};
\addplot[draw=none,forget plot,name path=loNoClipSparse]
  table[col sep=comma,x=epoch,y=lo]{fig/p_ncs.csv};
\addplot[cUnclipped!30,forget plot]
  fill between[of=hiNoClipSparse and loNoClipSparse];

\addplot[cDense,no marks,thick]
  table[col sep=comma,x=epoch,y=mean]{fig/p_dense.csv};
\addlegendentry{clipped, dense}

\addplot[cFixed,no marks,thick]
  table[col sep=comma,x=epoch,y=mean]{fig/p_fixed.csv};
\addlegendentry{clipped, sparse}

\addplot[cSqrt,no marks,thick]
  table[col sep=comma,x=epoch,y=mean]{fig/p_sqrt.csv};
\addlegendentry{LR \texttimes\,3.55}

\addplot[cBest,no marks,thick]
  table[col sep=comma,x=epoch,y=mean]{fig/p_flat8.csv};
\addlegendentry{LR \texttimes\,8}

\addplot[cAnneal,no marks,thick]
  table[col sep=comma,x=epoch,y=mean]{fig/p_anneal.csv};
\addlegendentry{annealed}

\addplot[cUnclipped,no marks,thick,dashed]
  table[col sep=comma,x=epoch,y=mean]{fig/p_ncd.csv};
\addlegendentry{unclipped dense, 0.03}

\addplot[cUnclipped,no marks,thick,dotted]
  table[col sep=comma,x=epoch,y=mean]{fig/p_ncs.csv};
\addlegendentry{unclipped sparse, 0.03}

\addplot[cRetuned,no marks,thick,dashed]
  table[col sep=comma,x=epoch,y=mean]{fig/p_ncd20.csv};
\addlegendentry{unclipped dense, 0.20}

\addplot[cRetuned,no marks,thick,dotted]
  table[col sep=comma,x=epoch,y=mean]{fig/p_ncs20.csv};
\addlegendentry{unclipped sparse, 0.20}

\addplot[cRetuned,no marks,thick,dashdotted]
  table[col sep=comma,x=epoch,y=mean]{fig/p_ncs13.csv};
\addlegendentry{unclipped sparse, 0.13}

\draw[->,draw=black!60,line width=0.5pt,shorten <=1.5pt,shorten >=1.5pt]
  (axis cs:95,2102) .. controls (axis cs:86,1300) and (axis cs:86,520) .. (axis cs:95,371);
\node[anchor=east,font=\fontsize{5.5}{6.2}\selectfont,text=black!75,fill=white,inner sep=1pt] at (axis cs:91,470) {\textit{P}\textsubscript{sparse}/\textit{P}\textsubscript{dense}\,=\,0.18};
\draw[->,draw=cUnclipped,line width=0.5pt,shorten <=1.5pt,shorten >=1.5pt]
  (axis cs:84,1201) .. controls (axis cs:77,1050) and (axis cs:77,800) .. (axis cs:84,694);
\node[anchor=east,font=\fontsize{5.5}{6.2}\selectfont,text=cUnclipped,fill=white,fill opacity=0.9,text opacity=1,inner sep=0.6pt] at (axis cs:80,1075) {0.58 without cap};

\node[anchor=west,font=\fontsize{5.3}{6}\selectfont,text=black!60] at (axis cs:108.5,16798) {\textit{P}, accuracy};
\draw[draw=cRetuned!55,line width=0.3pt] (axis cs:100.8,11102) -- (axis cs:107.5,11100);
\node[anchor=west,font=\fontsize{5.5}{6.2}\selectfont,text=cRetuned] at (axis cs:108,11100) {11,102, 51.7\%};
\draw[draw=cRetuned!55,line width=0.3pt] (axis cs:100.8,2760) -- (axis cs:107.5,5400);
\node[anchor=west,font=\fontsize{5.5}{6.2}\selectfont,text=cRetuned] at (axis cs:108,5400) {2,760, 45.3\%};
\draw[draw=cDense!55,line width=0.3pt] (axis cs:100.8,2102) -- (axis cs:107.5,3950);
\node[anchor=west,font=\fontsize{5.5}{6.2}\selectfont,text=cDense] at (axis cs:108,3950) {2,102, 52.1\%};
\draw[draw=cRetuned!55,line width=0.3pt] (axis cs:100.8,1791) -- (axis cs:107.5,2890);
\node[anchor=west,font=\fontsize{5.5}{6.2}\selectfont,text=cRetuned] at (axis cs:108,2890) {1,791, 46.2\%};
\draw[draw=cBest!55,line width=0.3pt] (axis cs:100.8,1650) -- (axis cs:107.5,2110);
\node[anchor=west,font=\fontsize{5.5}{6.2}\selectfont,text=cBest] at (axis cs:108,2110) {1,650, 51.7\%};
\draw[draw=cAnneal!55,line width=0.3pt] (axis cs:100.8,1391) -- (axis cs:107.5,1545);
\node[anchor=west,font=\fontsize{5.5}{6.2}\selectfont,text=cAnneal] at (axis cs:108,1545) {1,391, 50.3\%};
\draw[draw=cUnclipped!55,line width=0.3pt] (axis cs:100.8,1201) -- (axis cs:107.5,1130);
\node[anchor=west,font=\fontsize{5.5}{6.2}\selectfont,text=cUnclipped] at (axis cs:108,1130) {1,201, 45.2\%};
\draw[draw=cSqrt!55,line width=0.3pt] (axis cs:100.8,951) -- (axis cs:107.5,825);
\node[anchor=west,font=\fontsize{5.5}{6.2}\selectfont,text=cSqrt] at (axis cs:108,825) {951, 49.5\%};
\draw[draw=cUnclipped!55,line width=0.3pt] (axis cs:100.8,694) -- (axis cs:107.5,603);
\node[anchor=west,font=\fontsize{5.5}{6.2}\selectfont,text=cUnclipped] at (axis cs:108,603) {694, 42.5\%};
\draw[draw=cFixed!55,line width=0.3pt] (axis cs:100.8,371) -- (axis cs:107.5,350);
\node[anchor=west,font=\fontsize{5.5}{6.2}\selectfont,text=cFixed] at (axis cs:108,350) {371, 37.8\%};

\end{axis}
\end{tikzpicture}
\end{minipage}\hfill
\begin{minipage}[t]{0.39\textwidth}
\centering\vspace{0pt}
\begin{tikzpicture}
\color{black}
\pgfplotsset{every axis/.append style={
  font=\fontsize{7}{8}\selectfont,
  line width=0.5pt,
  tick style={line width=0.4pt},
  xmajorgrids=false, ymajorgrids=true,
  grid style={line width=0.3pt,draw=black!10},
  axis line style={draw=black!55},
  tick align=outside, tick pos=left
}}
\definecolor{cDense}{HTML}{808080}
\definecolor{cFixed}{HTML}{2B5D8C}
\definecolor{cSqrt}{HTML}{2A9D8F}
\definecolor{cAnneal}{HTML}{B5622A}
\pgfplotstableread{
x mean lo hi
1.00 52.08 51.60 52.56
1.28 53.04 52.78 53.30
1.53 53.60 53.18 54.02
1.99 54.04 53.81 54.27
2.83 54.26 54.00 54.52
3.98 54.11 53.91 54.31
4.70 53.58 53.37 53.79
5.41 53.25 53.19 53.31
6.80 52.38 52.09 52.67
}\multDense
\pgfplotstableread{
x mean lo hi
1.00 37.81 37.39 38.23
1.69 44.98 44.31 45.65
2.28 48.26 48.17 48.35
2.56 49.54 49.24 49.84
3.25 51.41 51.22 51.60
4.45 51.72 51.54 51.90
5.79 50.62 50.18 51.06
6.96 50.79 50.44 51.14
}\multFixed
\pgfplotstableread{
x mean lo hi
1.00 50.25 50.03 50.47
1.51 51.91 51.80 52.02
1.95 52.98 52.80 53.16
2.76 53.77 53.50 54.04
3.89 54.13 53.79 54.47
5.29 53.76 53.34 54.18
}\multAnneal
\begin{axis}[
  width=\linewidth,
  height=6.1cm,
  xlabel={achieved path / uncorrected path},
  ylabel={online top-1 accuracy (\%)},
  xlabel style={font=\fontsize{6}{7}\selectfont},
  ylabel style={font=\fontsize{7}{8}\selectfont},
  tick label style={font=\fontsize{6}{7}\selectfont},
  xmin=0.7, xmax=7.3,
  ymin=30, ymax=58,
  xtick={1,3,5,7}, xticklabels={1,3,5,7},
  ytick={34,38,42,46,50,54}, yticklabels={34,38,42,46,50,54},
  legend style={
    at={(0.98,0.02)}, anchor=south east,
    font=\fontsize{5.5}{6.3}\selectfont,
    draw=none, fill=white, fill opacity=0.7, text opacity=1,
    row sep=0pt, inner sep=1.5pt
  },
  legend cell align=left,
]
\addplot[draw=none,forget plot,name path=multDenseHi] table[x=x,y=hi]{\multDense};
\addplot[draw=none,forget plot,name path=multDenseLo] table[x=x,y=lo]{\multDense};
\addplot[cDense!22,forget plot] fill between[of=multDenseHi and multDenseLo];
\addplot[draw=none,forget plot,name path=multFixedHi] table[x=x,y=hi]{\multFixed};
\addplot[draw=none,forget plot,name path=multFixedLo] table[x=x,y=lo]{\multFixed};
\addplot[cFixed!18,forget plot] fill between[of=multFixedHi and multFixedLo];
\addplot[draw=none,forget plot,name path=multAnnealHi] table[x=x,y=hi]{\multAnneal};
\addplot[draw=none,forget plot,name path=multAnnealLo] table[x=x,y=lo]{\multAnneal};
\addplot[cAnneal!18,forget plot] fill between[of=multAnnealHi and multAnnealLo];

\addplot[cDense,thick,mark=*,mark size=1.3pt] table[x=x,y=mean]{\multDense};
\addlegendentry{dense, \textmu\,=\,0}
\addplot[cFixed,thick,mark=square*,mark size=1.3pt] table[x=x,y=mean]{\multFixed};
\addlegendentry{fixed sparse, \textmu\,=\,\textminus2.5}
\addplot[cAnneal,thick,mark=triangle*,mark size=1.5pt] table[x=x,y=mean]{\multAnneal};
\addlegendentry{annealed 0\,\textrightarrow\,\textminus2.5}

\draw[cSqrt!70,dashed,line width=0.5pt] (axis cs:3.55,30) -- (axis cs:3.55,56.5);
\node[font=\fontsize{5.6}{6.4}\selectfont,text=cSqrt,anchor=south west,inner sep=1pt]
  at (axis cs:3.6,55.2) {square-root target (\texttimes3.55)};
\path[fill=cSqrt!25,draw=none] (axis cs:3.45,51.24) rectangle (axis cs:3.61,51.82);
\addplot[cSqrt,only marks,mark=star,mark size=3.6pt,line width=0.9pt]
  coordinates {(3.53,51.53)};
\addlegendentry{path control}

\addplot[only marks,mark=o,mark size=2.6pt,line width=0.6pt,cDense,forget plot] coordinates {(2.83,54.26)};
\addplot[only marks,mark=o,mark size=2.6pt,line width=0.6pt,cAnneal,forget plot] coordinates {(3.89,54.13)};
\addplot[only marks,mark=o,mark size=2.6pt,line width=0.6pt,cFixed] coordinates {(4.45,51.72)};
\addlegendentry{best multiplier}

\node[font=\fontsize{5.6}{6.4}\selectfont,text=cFixed,anchor=north west,align=left]
  at (axis cs:2.65,49.2) {LR \texttimes3.55 (path \texttimes2.56): 49.5\%};
\node[font=\fontsize{5.6}{6.4}\selectfont,text=cSqrt,anchor=south east,fill=white,inner sep=0.5pt]
  at (axis cs:3.42,51.9) {51.5\%};
\node[font=\fontsize{5.6}{6.4}\selectfont,text=cFixed,anchor=north,fill=white,fill opacity=0.8,text opacity=1,inner sep=0.5pt]
  at (axis cs:4.45,51.3) {51.7\%};

\draw[black!50,dashed,line width=0.5pt] (axis cs:0.7,44.3) -- (axis cs:7.3,44.3);
\node[font=\fontsize{5.5}{6.3}\selectfont,text=sFiveAccent,anchor=south east,fill=white,inner sep=1pt,align=right]
  at (axis cs:7.15,44.5) {sparse $\mu$P~\citep{supar}\\full density ratio (\texttimes12.5): 44.3\%};
\end{axis}
\end{tikzpicture}
\end{minipage}
\caption{\textbf{Update magnitude of ResNet-18 on CIFAR-100.}
(Left) Cumulative update paths over $100$ epochs; endpoint labels show the
final path and online encoder accuracy. (Right) Online encoder accuracy versus
achieved path, normalized by each family's unscaled run. The star enforces the
square-root target in closed loop; the dashed line shows full-density accuracy,
whose path lies off-axis.}
\label{fig:path}
\label{fig:multiplier}
\end{figure}

If the sparsity cliff is a limit of sparse codes, changing training while keeping the same final sparsity should not recover accuracy. We test two possible causes. Density-dependent gradient shrinkage may limit parameter updates, while early sparsification may restrict feature formation. We first measure the effect of update magnitude. We then compare fixed and annealed targets with matched total update paths to study sparsification timing. 

\subsection{Density-dependent gradient shrinkage}
\label{sec:magnitude}

We begin with two Rectified LpJEPA models that differ only in their target
mean. We use $\mu=0$ for the dense reference and $\mu=-2.5$ for the
fixed-sparse run. Under this setting, sparse training produces a $14.3$-point
deficit in online accuracy. To determine whether both models receive
comparable updates, we measure the integrated update path
$P=\sum_{k<K}\lVert\theta_{k+1}-\theta_k\rVert_2$ over the encoder and
projector parameters, where $k$ indexes optimization steps. Despite taking the
same number of steps, the sparse run accumulates only $0.18\times$ the path of
the dense run (\cref{fig:path}, left). This large reduction in parameter
movement suggests that update magnitude contributes to the sparsity cliff.

The effect of smaller gradients depends on how the optimizer rescales them.
Optimizers that normalize each coordinate's update, such as
AdamW~\citep{adamw}, can compensate for changes in gradient scale. With AdamW,
a ResNet-18 loses only $1.7$ frozen encoder points under the same sparse target
(\cref{sec:scale}).
LARS~\citep{lars} instead assigns each layer $\ell$ a trust ratio based on its
weight and gradient norms. The implementation used by \citet{kuang2026} also
caps the layerwise learning rate (LR) at the base LR. For tensors receiving
LARS scaling, the trust ratio and pre-momentum update direction are

\noindent
\begin{minipage}[c]{0.48\linewidth}
\centering
\refstepcounter{equation}
\[
\lambda_\ell
= \eta\,\frac{\lVert w_\ell\rVert}
{\lVert g_\ell\rVert + \gamma\lVert w_\ell\rVert + \epsilon}
\tag{\theequation}\label{eq:trust}
\]
\end{minipage}
\hfill
\begin{minipage}[c]{0.48\linewidth}
\centering
\refstepcounter{equation}
\[
u_\ell
= \min\!\left(
\frac{\lambda_\ell}{\mathrm{lr}},\,1
\right)
\left(g_\ell + \gamma w_\ell\right)
\tag{\theequation}\label{eq:lars}
\]
\end{minipage}

where $\eta$ denotes the trust coefficient, $\gamma$ is the weight decay, and
$\epsilon=10^{-8}$. Momentum is then updated as
$v_{\ell,k+1}=0.9v_{\ell,k}+u_{\ell,k}$, producing the displacement
$\Delta w_{\ell,k}=-\mathrm{lr}_k v_{\ell,k+1}$. Smaller gradient norms
increase $\lambda_\ell$ and should, in principle, allow LARS to compensate for
changes in gradient scale. In our experiments, however, the cap remains active
throughout training for every tensor receiving LARS scaling. The gradient
norms also exceed the weight-decay term by approximately two orders of
magnitude, yielding $u_\ell\approx g_\ell$. Smaller gradients therefore enter
the momentum buffer without compensating rescaling.

We first test whether this reduction comes from the zero derivative of inactive
ReLU coordinates. We keep hard ReLU in the forward pass but use the GELU
derivative~\citep{gelu} for backpropagation, allowing gradients through inactive
coordinates. The path ratio and accuracy gap remain nearly unchanged at $0.17$
and $15.6$ points. Removing the LARS cap raises the ratio to $0.58$ and narrows
the gap, though part of this recovery at the original LR comes from lower dense
accuracy because the rate was tuned for clipped LARS. After retuning with shared
or separate rates, a gap of $\sim 6$ points remains. Thus, sparse-target performance depends on both the optimizer and sparse code.

We therefore keep LARS, the default in the Rectified LpJEPA recipe, and rescale
its LR. Switching optimizers alone is not enough, as a fixed sparse target
still costs $9.6$ points with AdamW on ViT-S (\cref{sec:scale}). As a simple heuristic, if active coordinates contribute comparably to the squared gradient norm, the gradient norm scales with $\sqrt{f}$, which suggests the starting scale
\begin{equation}
\label{eq:sqrt}
\mathrm{lr}\;\longrightarrow\;m^\star\,\mathrm{lr},
\qquad
m^\star=\sqrt{\frac{f_0}{f_\mu}},
\end{equation}
where $f_0$ and $f_\mu$ are the measured active fractions for the dense
reference and target $\mu$, respectively. At $\mu=-2.5$, this estimate gives
$m^\star=3.55$. Applying it as a fixed LR multiplier recovers $82\%$ of the
online accuracy gap. The update path increases by only $2.56\times$, however,
because changing the LR also changes the optimization trajectory. Directly
controlling the achieved path at approximately $3.5\times$ places accuracy
within $0.2$ points of the best fixed-sparse multiplier
(\cref{fig:multiplier}, right), with the target determined from the measured
density. In comparison, the full density ratio $f_0/f_\mu$~\citep{supar}
specifies a substantially larger target and reduces accuracy by more than
seven points.
The appropriate rescaling also varies across runs. Dense and fixed-sparse training perform best at different path multipliers, so no single value suits both. The square-root rule therefore provides an initial scale that must be evaluated during training.

\subsection{Preserving capacity during feature formation}
\label{sec:capacity}

\begin{wrapfigure}{r}{0.38\textwidth}
\centering
\vspace{-\baselineskip}
\begin{tikzpicture}
\color{black}
\pgfplotsset{every axis/.append style={
  font=\fontsize{7}{8}\selectfont,
  line width=0.5pt,
  tick style={line width=0.4pt},
  xmajorgrids=false, ymajorgrids=true,
  grid style={line width=0.3pt,draw=black!10},
  axis line style={draw=black!55},
  tick align=outside, tick pos=left
}}
\definecolor{cFixed}{HTML}{2B5D8C}
\definecolor{cExp}{HTML}{C4A23C}
\definecolor{cLinear}{HTML}{4C8C5A}
\definecolor{cCosine}{HTML}{B5622A}
\definecolor{cSthree}{HTML}{909090}
\definecolor{cStwo}{HTML}{8C3B5E}
\begin{axis}[
  width=\linewidth,
  height=4.2cm,
  xlabel={epoch},
  ylabel={active fraction},
  xlabel style={yshift=4pt},
  ylabel style={yshift=-4pt},
  xmin=0,
  xmax=100,
  ymin=0,
  ymax=0.59,
  xtick={0,25,50,75,100},
  ytick={0,0.2,0.4},
  xticklabels={0,25,50,75,100},
  yticklabels={0,0.2,0.4},
  major tick length=2pt,
  tick label style={font=\fontsize{6}{7}\selectfont},
  legend style={
    at={(axis cs:36,0.585)},
    anchor=north west,
    font=\fontsize{5}{5.8}\selectfont,
    draw=none,
    fill=white,
    fill opacity=0.7,
    text opacity=1,
    legend columns=1,
    row sep=-1.5pt,
    inner sep=1pt,
    nodes={inner sep=0.8pt},
  },
  legend image code/.code={\draw[#1] (0cm,0cm) -- (0.32cm,0cm);},
  legend cell align=left,
]
\fill[black!5] (axis cs:0,0) rectangle (axis cs:20,0.59);

\addplot[cFixed,no marks,thick,dashed]
  table[col sep=comma,x=epoch,y=mean]{fig/d_fixed.csv};
\addlegendentry{fixed}

\addplot[cSthree,no marks,thick,dash dot]
  table[col sep=comma,x=epoch,y=mean]{fig/d_inv.csv};
\addlegendentry{inverted}

\addplot[cExp,no marks,thick]
  table[col sep=comma,x=epoch,y=mean]{fig/d_exp.csv};
\addlegendentry{exp.\ (0.128,\,46.9)}

\addplot[cLinear,no marks,thick]
  table[col sep=comma,x=epoch,y=mean]{fig/d_lin.csv};
\addlegendentry{linear (0.210,\,49.9)}

\addplot[cCosine,no marks,thick]
  table[col sep=comma,x=epoch,y=mean]{fig/d_cos.csv};
\addlegendentry{cosine (0.235,\,50.4)}

\addplot[cStwo,no marks,very thick]
  table[col sep=comma,x=epoch,y=mean]{fig/d_ssc.csv};
\addlegendentry{S\textsuperscript{2}-JEPA}
\end{axis}
\end{tikzpicture}
\vspace{-3pt}
\caption{\textbf{Sparsification during training on CIFAR-100.} Tuples report the mean
density and accuracy (\%) for annealing schedules with the same final
target. Shading marks the first $20$ epochs. Curves averaged over $3$
runs.}
\vspace{-18pt}
\label{fig:density}
\end{wrapfigure}
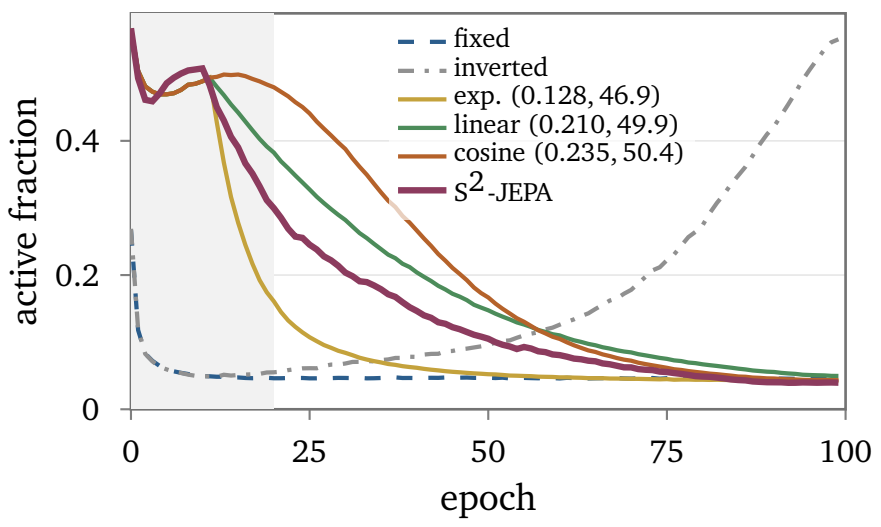

Correcting update magnitude leaves a second possible cause. A fixed sparse
target restricts the active coordinates available during early feature
formation. We examine this effect by annealing the target mean from $\mu=0$ to
$\mu=-2.5$. Although the fixed and annealed runs reach similar final
densities, annealing improves online accuracy by $12.5$ points and also
increases the update path. To separate these effects, we train both schedules
at matched total paths of $P=371$ and $P=1390$. Increasing the path improves
accuracy by $10.3$ points on average, while annealing contributes a further
$1.4$--$2.2$ points at either path. Sparsification timing therefore affects
accuracy beyond the final density and total parameter movement (more results in \cref{tab:s5_abrupt}).

To study how coordinate availability affects learning, we compare exponential,
linear, and cosine annealing schedules with the same final target
(\cref{fig:density}). Accuracy increases with the mean density observed
during training, even though the final active fractions differ by at most
$0.007$. Interestingly, reversing the schedule produces lower accuracy despite ending at a
substantially higher density. These results show that retaining active
coordinates during feature formation matters and that final sparsity alone
does not explain the observed accuracy differences.

This points to a natural next step: \textit{can we combine sparsity
scheduling with update-magnitude control?} Doing so by hand is expensive. The
anneal shape and length and the LR multiplier come from sweeps, and the right
choice, including whether to rescale the LR, changes with the optimizer and
setting (\cref{sec:scale}). This raises a harder question:
\textit{can the training run decide for itself when to sparsify and how far to scale its updates, without labels, a reference run, or tuning for each new setting?}

\section{S\texorpdfstring{$^2$}{2}-JEPA: Self-Steered Sparsity Training}
\label{sec:method}

\begin{figure}[t]
\centering
\begingroup%
\definecolor{pipeInk}{HTML}{27343D}%
\definecolor{pipeMuted}{HTML}{6C7680}%
\definecolor{pipeBlue}{HTML}{28628F}%
\definecolor{pipeBlueBg}{HTML}{EDF3F8}%
\definecolor{pipeOrange}{HTML}{AE641C}%
\definecolor{pipeOrangeBg}{HTML}{FAF1E7}%
\definecolor{pipeGreen}{HTML}{087D66}%
\definecolor{pipeGreenBg}{HTML}{E9F4EF}%
\definecolor{pipeGrey}{HTML}{F4F5F6}%
\tikzset{
 pbase/.style={font=\fontsize{9.5}{11}\selectfont,text=pipeInk},
 pflow/.style={-{Latex[length=1.65mm,width=1.15mm]},line width=.85pt},
 pblue/.style={pflow,draw=pipeBlue},
 porange/.style={pflow,draw=pipeOrange},
 pgrey/.style={pflow,draw=pipeMuted!75,line width=.65pt},
 psmall/.style={font=\fontsize{8}{9.5}\selectfont,text=pipeMuted,align=center},
 phead/.style={font=\bfseries\fontsize{11}{12}\selectfont},
 pmodule/.style={draw=pipeInk!35,fill=white,rounded corners=2pt,
   minimum height=.62cm,inner sep=3.5pt,align=center,line width=.65pt},
 psource/.style={align=center,inner sep=3pt,text width=3.05cm,
   minimum height=.80cm,fill=white,rounded corners=3pt},
 pcontrol/.style={align=center,inner sep=3pt,minimum height=.72cm,
   rounded corners=3pt,line width=.85pt,fill=white},
 pjoin/.style={circle,fill=white,draw=pipeMuted!40,inner sep=1.2pt,
   font=\fontsize{7.5}{8}\selectfont,text=pipeMuted},
 ptag/.style={font=\fontsize{8}{9.5}\selectfont,align=center},
}%
\resizebox{0.9\linewidth}{!}{%
\begin{tikzpicture}[pbase,x=1cm,y=1cm]
\path[use as bounding box] (.05,.15) rectangle (13.50,4.80);

\draw[pipeBlue!65,line width=1.1pt,line cap=round]
  (.57,4.40) -- (.35,4.40) -- (.35,3.40) -- (.57,3.40);
\node[align=left,anchor=west,inner sep=0pt,
  font=\bfseries\fontsize{11}{14}\selectfont,text=pipeBlue]
  at (.71,3.90) {Sparsity\\[2pt]pacing};
\node[psource,text width=3.45cm,minimum height=.85cm,fill=pipeBlueBg] (probe) at (4.65,3.90)
 {Labelled probe accuracy\\[1pt]{\fontsize{8}{9.5}\selectfont Probe-guided}};
\node[psource,text width=3.45cm,minimum height=.85cm,fill=pipeBlueBg] (curvature) at (8.87,3.90)
 {Curvature dynamics\\[1pt]{\fontsize{8}{9.5}\selectfont\mbox{Label-free / Reference-free}}};
\draw[pipeBlue,line width=.85pt] (probe.north) -- (4.65,4.60) -- (12.1,4.60);
\draw[pipeBlue,line width=.85pt] (curvature.north) -- (8.87,4.60);
\node[pcontrol,draw=pipeBlue,text width=1.87cm] (mu) at (12.1,3.75)
 {{\fontsize{8.5}{10}\selectfont Target mean}\\[1pt]$\mu_{t+1}$};
\draw[pblue] (12.1,4.60) -- (mu.north);

\path[fill=pipeGrey,draw=pipeInk!25,rounded corners=7pt,line width=.65pt]
 (2.65,1.75) rectangle (11.25,3.05);
\node[font=\bfseries\fontsize{9.5}{11}\selectfont] at (6.95,2.80) {S$^2$-JEPA};
\node[pmodule,minimum width=1.85cm] (enc) at (4.00,2.22) {Encoder $f_\theta$};
\node[pmodule,minimum width=2.12cm] (proj) at (6.95,2.22) {Projector $g_\phi$};
\node[align=center,font=\fontsize{9}{10.5}\selectfont] (z) at (9.79,2.22)
 {Projector\\representations $\mathbf z$};
\draw[pgrey] (enc.east) -- (proj.west);
\draw[pgrey] (proj.east) -- (z.west);
\draw[pblue] (4.65,3.05) -- (probe.south);
\draw[pblue] (8.87,3.05) -- (curvature.south);
\draw[pblue] (mu.south) -- (12.1,2.75) -- (11.25,2.75);

\node[psource,text width=3.45cm,minimum height=.85cm,fill=pipeOrangeBg] (dense) at (4.65,.95)
 {Dense path length\\[1pt]{\fontsize{8}{9.5}\selectfont Probe-guided / Label-free}};
\node[psource,text width=3.45cm,minimum height=.85cm,fill=pipeOrangeBg] (activity) at (8.87,.95)
 {Representation density\\[1pt]{\fontsize{8}{9.5}\selectfont\color{pipeGreen} Reference-free}};
\draw[porange] (8.87,1.75) -- (activity.north);
\draw[pipeOrange,line width=.85pt] (dense.south) -- (4.65,.33) -- (1.45,.33);
\draw[pipeOrange,line width=.85pt] (activity.south) -- (8.87,.33) -- (4.65,.33);
\node[pcontrol,draw=pipeOrange,text width=1.87cm] (alpha) at (1.45,1.56)
 {{\fontsize{8.5}{10}\selectfont Update scale}\\[1pt]$\alpha_{t+1}$};
\draw[porange] (1.45,.33) -- (alpha.south);
\draw[porange] (alpha.north) -- (1.45,2.45) -- (2.65,2.45);
\draw[porange] (4.65,1.75) -- (4.65,1.56) -- (alpha.east);
\node[psmall,fill=white,inner sep=2pt,text=pipeOrange] at (3.57,1.56) {Path length};
\draw[pipeOrange!65,line width=1.1pt,line cap=round]
  (12.985,1.40) -- (13.205,1.40) -- (13.205,.50) -- (12.985,.50);
\node[align=right,anchor=east,inner sep=0pt,
  font=\bfseries\fontsize{11}{14}\selectfont,text=pipeOrange]
  at (12.94,.95) {Magnitude\\[2pt]correction};
\end{tikzpicture}%
}%
\endgroup%
\caption{\textbf{Overview of S$^2$-JEPA.} Two feedback loops adapt the target and the update scale during training. \emph{Sparsity pacing} (blue) sets the target mean $\mu_{t+1}$ using labelled probe accuracy or curvature dynamics, while \emph{magnitude correction} (orange) sets the update scale $\alpha_{t+1}$ using dense path length or representation density. The three variants differ only in the signals they use.}
\label{fig:controller}
\end{figure}
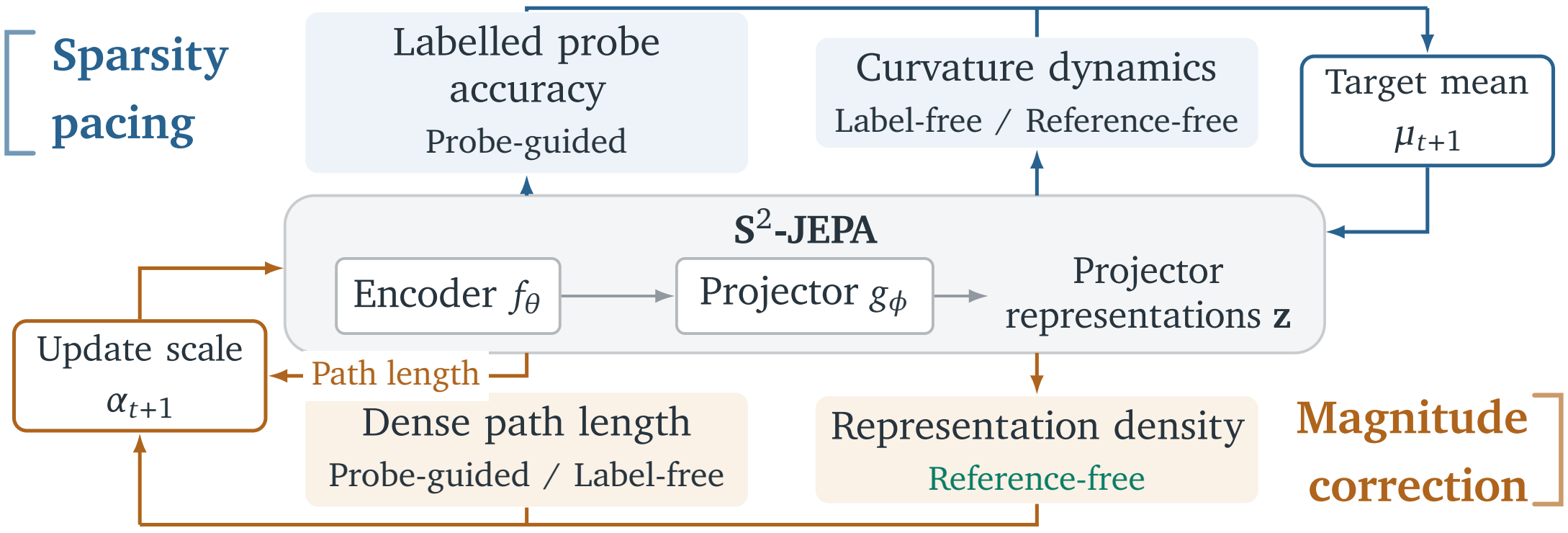

To answer this question, we introduce S$^2$-JEPA, which measures both effects
during training and adjusts each correction as the run progresses
(\cref{fig:controller}). Sparsity pacing controls when to increase sparsity, while magnitude correction scales the updates. Both use only signals from the current run, without labels or a reference run. After a ten-epoch warm-up with $\mu=0$ and $\alpha=1$, the warm-up density serves as the reference. Measurements from each epoch set controls for the next.

\subsection{Sparsity pacing from curvature dynamics}
\label{sec:capacityloop}
\label{sec:labelfree}

In \cref{sec:capacity}, we showed that accuracy depends on how long coordinates
remain available during training, in addition to the final density. Sparsity
should therefore increase at a rate that allows the model to adapt to each
target. Abrupt target changes recover poorly (\cref{tab:s5_abrupt}), so we
decrease $\mu$ in small steps and allow training to respond before proceeding
to the next target. Small steps also limit the change in the matching
distribution between consecutive targets.

\begin{proposition}[Continuity under target shifts]
\label{prop:cont}
Let $\rho_\mu=\mathcal{RGN}_p(\mu,\sigma)$ with fixed $p>0$ and $\sigma>0$,
and let $\Delta=|\mu-\mu'|$. Then $W_2(\rho_\mu,\rho_{\mu'})\leq\Delta$, the
product distributions over $D$ independent coordinates are within
$\sqrt{D}\Delta$, and their projections along any unit vector $c$ are within
$\|c\|_1\Delta$. It bounds how much each step changes the matching target but does not by itself set the step size; \cref{app:proofs} gives the proof.
\end{proposition}

To determine whether the model has adapted to its current target, we track the
largest Hessian eigenvalue $\lambda_{\max,t}$ of the training loss, estimated
once per epoch by power iteration. In our runs, this estimate generally decreases after each target change and can jump sharply after a large one (Fig. 5d). We therefore use its recent trend as a practical signal of whether sparsification can continue or the current target should be held. We define
$q_t=\log\lambda_{\max,t}$, estimate its slope $s_t$ over the previous five
epochs, and compute the variability $\hat\sigma_t$ of its increments. The
target is then updated as
\begin{equation}
\label{eq:lawa}
\mu_{t+1}=\max\{\mu_{\min},\mu_t-\delta_t\},
\qquad
\delta_t=\begin{cases}
0,     & |q_t-q_{t-1}|>2\hat\sigma_t,\\
0.05,  & s_t<-0.02,\\
0.025, & \text{otherwise}.
\end{cases}
\end{equation}
Here $\hat\sigma_t$ is the standard deviation of the last ten increments of $q_t$. A large curvature change in either direction holds $\mu$ fixed, while falling
curvature permits a larger decrease. Because the rule depends on changes in
$\log\lambda_{\max}$, its thresholds are independent of the overall curvature
scale. We restrict $\mu$ to decrease monotonically, since allowing it to move
back toward dense produces much denser final codes
(\cref{app:pacing}). Curvature controls the rate of
sparsification, while $\mu_{\min}$ sets its endpoint, analogous to $k$ in
top-$k$ selection. We use $\mu_{\min}=-2.5$ in general and $-3$ on
ImageNet-100. All other constants are shared across settings and were fixed before the reported runs (\cref{app:constants}).

\subsection{Magnitude correction from representation density}
\label{sec:reffree}

In \cref{sec:magnitude}, we estimated the missing update magnitude from density using
$m^\star=\sqrt{f_0/f_\mu}$, where $f_0$ was obtained from a separate dense
run. The warm-up allows S$^2$-JEPA to estimate this reference within the
current run. We record its final active fraction as $f_{\mathrm{ref}}$, track
the current active fraction using an exponential moving average $f_t$, and
compute $m_t^\star=\sqrt{\frac{f_{\mathrm{ref}}}{f_t}}.$

The density-derived factor provides an initial scale rather than the optimal
correction. As shown in \cref{sec:magnitude}, applying $3.55$ as a fixed
multiplier increased the update path by only $2.56\times$ because changing the
LR also alters the optimization trajectory. We therefore allow the correction
to grow beyond $m_t^\star$ through a ramp factor $r_t$, initialized at $1$.
Each correction defines a target for the next epoch's parameter movement
(\cref{app:variants}). The ramp increases by $5\%$ per epoch, up to a maximum
of $6$, while training remains stable. Stability requires curvature to have
been flat or decreasing over the previous five epochs, no curvature spike, and
at least $90\%$ of the previous movement target to have been reached. If any
condition is unmet, the ramp remains fixed. The update scale $\alpha_t$
multiplies the base LR and approaches $r_tm_t^\star$ through the damped update
\begin{equation}
\label{eq:referencefree_update}
\alpha_{t+1}=\min\!\left\{\alpha_{\max},\,
\alpha_t^{1-\beta}(r_t m_t^\star)^\beta\right\},
\qquad \beta=0.7,\quad\alpha_{\max}=10.
\end{equation}
In log space, this update moves $\alpha_t$ a fraction $\beta$ toward its
target. The damping prevents short-term changes in $f_t$ from producing abrupt
changes in the LR, while $\alpha_{\max}$ bounds the applied multiplier.

\begin{figure}[t]
\centering
\begin{minipage}[t]{0.45\textwidth}
\vspace{0pt}
\centering
\resizebox{\linewidth}{!}{
\begin{tikzpicture}
\color{black}
\definecolor{tMu}{HTML}{B5622A}
\definecolor{tL0}{HTML}{4C8C5A}
\definecolor{tSc}{HTML}{2B5D8C}
\definecolor{tLam}{HTML}{8C3B5E}
\definecolor{tSqrt}{HTML}{2A9D8F}
\begin{groupplot}[
  group style={group size=2 by 2,horizontal sep=1.2cm,
    vertical sep=0.7cm,x descriptions at=edge bottom},
  scale only axis,
  width=3.0cm,height=2.5cm,
  /tikz/font=\fontsize{7.5}{8.5}\selectfont,
  tick label style={font=\fontsize{6.5}{7.5}\selectfont,inner sep=1.2pt},
  /tikz/line width=0.45pt,tick style={line width=0.4pt},
  tick align=outside,tick pos=left,
  major tick length=1.6pt,
  axis line style={draw=black!50},
  xmajorgrids=false,ymajorgrids=true,
  grid style={draw=black!10,line width=0.3pt},
  xmin=0,xmax=100,xtick={0,50,100},
  xlabel near ticks,
  title style={font=\fontsize{7.5}{8.5}\selectfont,at={(0,1.0)},
    anchor=south west,inner sep=1.2pt,yshift=1pt},
  ylabel style={font=\fontsize{7.5}{8.5}\selectfont,
    at={(axis description cs:-0.2,0.5)},anchor=south,rotate=0},
  xlabel={epoch}
]
\nextgroupplot[title={\textbf{(a)} Target mean},ylabel={$\mu_t$},
  ymin=-2.8,ymax=0.3,ytick={0,-1,-2.5}]
\fill[black!6] (axis cs:0,-2.8) rectangle (axis cs:10,0.3);
\addplot[draw=none,forget plot,name path=muhi]
  table[col sep=comma,x=epoch,y=mu_hi]{fig/trace_reffree_3seeds.csv};
\addplot[draw=none,forget plot,name path=mulo]
  table[col sep=comma,x=epoch,y=mu_lo]{fig/trace_reffree_3seeds.csv};
\addplot[tMu!25,forget plot] fill between[of=muhi and mulo];
\addplot[tMu,thick,no marks]
  table[col sep=comma,x=epoch,y=mu]{fig/trace_reffree_3seeds.csv};
\node[font=\fontsize{6}{7}\selectfont,text=tMu,anchor=north east,
  align=right,inner sep=1pt]
  at (axis description cs:0.98,0.96) {$\mu_{\min}=-2.5$\\epochs $68$--$74$};

\nextgroupplot[title={\textbf{(b)} Active fraction},ylabel={active frac.},
  ymode=log,ymin=0.03,ymax=0.8,ytick={0.5,0.1,0.05},
  yticklabels={$0.5$,$0.1$,$0.05$},minor tick num=0]
\fill[black!6] (axis cs:0,0.03) rectangle (axis cs:10,0.8);
\addplot[draw=none,forget plot,name path=l0hi]
  table[col sep=comma,x=epoch,y=l0_hi]{fig/trace_reffree_3seeds.csv};
\addplot[draw=none,forget plot,name path=l0lo]
  table[col sep=comma,x=epoch,y=l0_lo]{fig/trace_reffree_3seeds.csv};
\addplot[tL0!25,forget plot] fill between[of=l0hi and l0lo];
\addplot[tL0,thick,no marks]
  table[col sep=comma,x=epoch,y=l0]{fig/trace_reffree_3seeds.csv};
\node[font=\fontsize{6}{7}\selectfont,text=tL0,anchor=north east,
  inner sep=1pt]
  at (axis description cs:0.98,0.96) {$f_{\mathrm{ref}}\approx0.49$};

\nextgroupplot[title={\textbf{(c)} Update scale},ylabel={$\alpha_t$},
  ymin=0.5,ymax=11.5,ytick={1,3.4,10}]
\fill[black!6] (axis cs:0,0.5) rectangle (axis cs:10,11.5);
\addplot[draw=none,forget plot,name path=schi]
  table[col sep=comma,x=epoch,y=scale_hi]{fig/trace_reffree_3seeds.csv};
\addplot[draw=none,forget plot,name path=sclo]
  table[col sep=comma,x=epoch,y=scale_lo]{fig/trace_reffree_3seeds.csv};
\addplot[tSc!25,forget plot] fill between[of=schi and sclo];
\addplot[tSqrt,dashed,thick,no marks]
  table[col sep=comma,x=epoch,y=mstar]{fig/trace_reffree_3seeds.csv};
\addplot[tSc,thick,no marks]
  table[col sep=comma,x=epoch,y=scale]{fig/trace_reffree_3seeds.csv};
\draw[black!45,dashed,line width=0.4pt] (axis cs:18,0.5) -- (axis cs:18,11.5);
\node[font=\fontsize{6}{7}\selectfont,text=black!65,anchor=north west,
  inner sep=1pt]
  at (axis cs:20,11.2) {ep.~$18$};
\node[font=\fontsize{6}{7}\selectfont,text=tSqrt,anchor=south east,
  inner sep=1pt]
  at (axis cs:99,3.6) {$m_t^\star$};
\node[font=\fontsize{6}{7}\selectfont,text=tSc,anchor=east,
  inner sep=1pt]
  at (axis cs:99,6.8) {$\alpha_{\max}=10$};

\nextgroupplot[title={\textbf{(d)} Curvature feedback},ylabel={$\lambda_t$},
  ymode=log,ymin=30,ymax=8000,ytick={100,1000}]
\fill[black!6] (axis cs:0,30) rectangle (axis cs:10,8000);
\addplot[tLam!45,line width=0.55pt,no marks]
  table[col sep=comma,x=epoch,y=lam6]{fig/trace_reffree_3seeds.csv};
\addplot[tLam!70,line width=0.55pt,no marks]
  table[col sep=comma,x=epoch,y=lam7]{fig/trace_reffree_3seeds.csv};
\addplot[tLam,line width=0.6pt,no marks]
  table[col sep=comma,x=epoch,y=lam5]{fig/trace_reffree_3seeds.csv};
\end{groupplot}
\end{tikzpicture}}
\vspace{-14pt}
\caption{\textbf{S$^2$-JEPA on CIFAR-100.} After warm-up (grey),
the target mean (a) falls in small steps while curvature (d) keeps falling,
and the codes reach about $4\%$ active (b). The update scale (c) grows past
the square-root factor $m_t^\star$ (dashed) to its cap; the vertical line
marks the second eligibility check. Bands: variation across runs.}
\label{fig:trace}
\end{minipage}\hfill
\begin{minipage}[t]{0.52\textwidth}
\vspace{0pt}
\setlength{\intextsep}{0pt}%
\AtBeginEnvironment{algorithmic}{\footnotesize}%
\begin{algorithm}[H]
\caption{S$^2$-JEPA.}
\label{alg:ssc}
\algrenewcommand\algorithmicindent{1em}
\begin{algorithmic}[1]
\LState{Initialize $\mu_1=0$, $\alpha_1=1$, and flag $b=\mathrm{false}$}
\For{each epoch $t=1,\ldots,T$}
\LState{Train with $\mu_t$ and $\alpha_t$; measure curvature, movement, and active fraction}
\If{$t<10$}
\State $\mu_{t+1}\gets0$;\quad $\alpha_{t+1}\gets1$
\Else
\If{$t=10$}
\LState{Fix $f_{\mathrm{ref}}$; $b\gets$ update scaling saturated}
\EndIf
\State Update $\mu_{t+1}$ using \cref{eq:lawa}
\If{$t=18$ and $b$}
\LState{$b\gets$ movement shortfall present}
\EndIf
\If{$b$}
\LState{Set $m_t^\star=\sqrt{f_{\mathrm{ref}}/f_t}$; update $r_t$ (\cref{sec:reffree})}
\LState{Update $\alpha_{t+1}$ using \cref{eq:referencefree_update}}
\Else
\State $\alpha_{t+1}\gets1$
\EndIf
\EndIf
\EndFor
\end{algorithmic}
\end{algorithm}
\end{minipage}
\vspace{-6pt}
\end{figure}

\noindent \textbf{When to correct.}
Smaller gradients reduce parameter movement only when the optimizer does not
compensate for their scale (\cref{sec:magnitude}). Two eligibility checks
therefore control magnitude correction. At the end of warm-up, the first
activates correction only if layerwise update scaling is saturated for at
least $95\%$ of updates. Otherwise, as with AdamW, $\alpha$ remains at $1$
and only sparsity pacing is used. After a short adaptation period, the second
retains correction only while movement remains below its targets and continues
to decrease. If either condition fails, $\alpha$ returns to $1$ for the
remainder of training, while sparsity pacing continues. We evaluate both
checks in \cref{sec:ablations}. \Cref{alg:ssc} summarizes S$^2$-JEPA,
and \cref{fig:trace} shows trends across three CIFAR-100 runs. The target reaches its lower
bound between epochs $68$ and $74$, while the update scale grows beyond the
square-root factor. A linear anneal tuned to this trajectory performs similarly to S$^2$-JEPA on CIFAR-100 but falls about $3$ projector points behind on ImageNet-100 (\cref{app:pacing}).

\noindent \textbf{Levels of autonomy.}
We evaluate S$^2$-JEPA
with three levels of autonomy: probe-guided, label-free, and reference-free. The probe-guided variant uses a labeled probe for sparsity pacing and a dense reference for LR scaling. The label-free variant replaces the labeled probe with loss curvature. The default reference-free variant also replaces the dense reference with warm-up density, requiring neither labels nor an additional run. \cref{app:variants} gives the rules for the first two variants.

\section{Experiments}
\label{sec:experiments}

\begin{table*}[t]
\centering
\caption{\textbf{Accuracy and representation sparsity on CIFAR-100 and
ImageNet-100.} We report frozen linear-probe accuracy (\%) for encoder and projector
representations.
Sparsity is the percentage of zero projector entries on evaluation images.
Non-neg.: nonnegative self-supervised baselines; Rect.: Rectified LpJEPA.
Dense: Rect.\ with $\mu=0$.
Rectified LpJEPA and S$^2$-JEPA use $p=1$.}
\label{tab:s5_cifar}
\begingroup
\fontsize{7.8}{9.2}\selectfont
\renewcommand{\arraystretch}{1.15}
\setlength{\tabcolsep}{3pt}
\renewcommand{\sFiveStat}[2]{$#1_{\pm #2}$}
\providecommand{\sFiveGroup}[2]{%
  \multirow{-#1}{*}{\rotatebox[origin=c]{90}{\scriptsize\shortstack{#2}}}}

\begin{adjustbox}{max width=\textwidth}
\begin{tabular}{@{}c@{\hspace{4pt}}lcc ccc ccc@{}}
\toprule
\multicolumn{4}{c}{} &
\multicolumn{3}{c}{\textbf{CIFAR-100 / ResNet-18}} &
\multicolumn{3}{c}{\textbf{ImageNet-100 / ResNet-50}} \\
\cmidrule(lr){5-7}\cmidrule(lr){8-10}
 & Method &
\shortstack{Label\\feedback} &
\shortstack{External\\reference} &
\shortstack{Sparsity\\(\%) $\uparrow$} &
Encoder $\uparrow$ &
Projector $\uparrow$ &
\shortstack{Sparsity\\(\%) $\uparrow$} &
Encoder $\uparrow$ &
Projector $\uparrow$ \\
\midrule

\rowcolor{sFiveDenseTint}
\cellcolor{white} & SimCLR & \sFiveNo & \sFiveNo &
\sFiveStat{0.00}{0.00} & \sFiveStat{60.70}{0.11} & \sFiveStat{54.96}{0.08} &
\sFiveStat{0.00}{0.00} & \sFiveStat{75.02}{0.12} & \sFiveStat{69.84}{0.15} \\
\rowcolor{sFiveDenseTint}
\cellcolor{white} & VICReg & \sFiveNo & \sFiveNo &
\sFiveStat{0.00}{0.00} & \sFiveStat{63.04}{0.08} & \sFiveStat{55.64}{0.27} &
\sFiveStat{0.00}{0.00} & \sFiveStat{79.08}{0.09} & \sFiveStat{70.50}{0.21} \\
\rowcolor{sFiveDenseTint}
\cellcolor{white}\sFiveGroup{3}{Dense} & LeJEPA & \sFiveNo & \sFiveNo &
\sFiveStat{0.00}{0.00} & \sFiveStat{54.87}{0.33} & \sFiveStat{44.88}{0.24} &
\sFiveStat{0.00}{0.00} & \sFiveStat{70.64}{0.38} & \sFiveStat{56.16}{0.27} \\
\midrule

 & NCL-ReLU & \sFiveNo & \sFiveNo &
\sFiveStat{95.44}{0.06} & \sFiveStat{52.90}{0.07} & \sFiveStat{46.55}{0.12} &
\sFiveStat{94.72}{0.10} & \sFiveStat{75.90}{0.52} & \sFiveStat{62.84}{0.43} \\
\sFiveGroup{2}{Non-\\neg.} & NCL-RepReLU & \sFiveNo & \sFiveNo &
\sFiveStat{97.15}{0.17} & \sFiveStat{53.88}{0.47} & \sFiveStat{42.33}{0.44} &
\sFiveStat{95.21}{0.13} & \sFiveStat{75.97}{0.18} & \sFiveStat{60.90}{0.15} \\
\midrule

\rowcolor{sFiveDenseTint}
\cellcolor{white} & $\mathcal{RGN}_{1}(0,\sigma_{\mathrm{GN}})$ & \sFiveNo & \sFiveNo &
\sFiveStat{44.33}{0.09} & \sFiveStat{57.24}{0.78} & \sFiveStat{48.13}{0.57} &
\sFiveStat{26.14}{0.28} & \sFiveStat{76.88}{0.26} & \sFiveStat{69.86}{0.69} \\
 & $\mathcal{RGN}_{1}(-2.0,\sigma_{\mathrm{GN}})$ & \sFiveNo & \sFiveNo &
\sFiveStat{94.31}{0.01} & \sFiveStat{49.14}{0.54} & \sFiveStat{37.31}{0.20} &
\sFiveStat{93.51}{0.08} & \sFiveStat{72.53}{1.41} & \sFiveStat{63.25}{0.54} \\
\sFiveGroup{3}{Rect.\\LpJEPA} & $\mathcal{RGN}_{1}(-2.5,\sigma_{\mathrm{GN}})$ & \sFiveNo & \sFiveNo &
\sFiveStat{95.49}{0.04} & \sFiveStat{44.56}{0.76} & \sFiveStat{32.28}{0.30} &
\sFiveStat{95.62}{0.20} & \sFiveStat{70.98}{0.17} & \sFiveStat{61.80}{0.10} \\
\midrule

 & Fixed ($k{=}20/80$) & \sFiveNo & \sFiveNo &
\sFiveStat{96.09}{0.00} & \sFiveStat{53.93}{0.34} & \sFiveStat{37.93}{0.16} &
\sFiveStat{96.09}{0.00} & \sFiveStat{74.86}{0.37} & \sFiveStat{62.62}{0.15} \\
\sFiveGroup{2}{Top-$k$} & Annealed ($k{=}20/80$) & \sFiveNo & \sFiveNo &
\sFiveStat{96.09}{0.00} & \sFiveStat{56.16}{0.52} & \sFiveStat{41.40}{0.32} &
\sFiveStat{96.09}{0.00} & \sFiveStat{75.66}{0.56} & \sFiveStat{64.58}{0.39} \\
\midrule

\rowcolor{sFiveProbeTint}
\cellcolor{white} & Probe-guided & \sFiveYes & \sFiveYes &
\cellcolor{sFiveProbeCell}\sFiveStat{96.17}{0.03} &
\sFiveStat{60.75}{0.47} & \sFiveStat{48.83}{0.61} &
\cellcolor{sFiveProbeCell}\sFiveStat{94.54}{0.04} &
\sFiveStat{75.94}{0.14} & \sFiveStat{61.36}{0.31} \\
\rowcolor{sFiveReferenceTint}
\cellcolor{white} & Label-free & \sFiveNo & \sFiveYes &
\cellcolor{sFiveReferenceCell}\sFiveStat{96.02}{0.04} &
\sFiveStat{60.62}{0.29} & \sFiveStat{48.38}{0.17} &
\cellcolor{sFiveReferenceCell}\sFiveStat{95.07}{0.03} &
\sFiveStat{75.22}{0.17} & \sFiveStat{60.36}{0.13} \\
\rowcolor{sFiveAutonomousTint}
\cellcolor{white}\sFiveGroup{3}{S$^2$-JEPA\\(ours)} & Reference-free & \sFiveNo & \sFiveNo &
\cellcolor{sFiveAutonomousCell}\sFiveStat{95.91}{0.02} &
\sFiveStat{58.97}{0.31} & \sFiveStat{46.73}{0.35} &
\cellcolor{sFiveAutonomousCell}\sFiveStat{95.26}{0.39} &
\sFiveStat{74.73}{0.86} & \sFiveStat{66.04}{0.38} \\

\bottomrule
\end{tabular}
\end{adjustbox}
\endgroup
\end{table*}

We first evaluate whether S$^2$-JEPA recovers the accuracy lost under fixed
sparse targets (\cref{sec:s5_autonomy}) and whether these gains extend across
datasets, backbones, and optimizers (\cref{sec:scale}). We then isolate the
contribution of each component (\cref{sec:ablations}) and evaluate downstream performance (\cref{sec:s5_downstream}). 

\noindent \textbf{Setup.}
Following \citet{kuang2026}, we train ResNet-18 \citep{resnet} on CIFAR-100~\citep{cifar} and STL-10~\citep{stl10}, ResNet-50 on ImageNet-100 \rev{and ImageNet-1K}~\citep{imagenet}, and ViT-S~\citep{vit} on CIFAR-100. Unless stated otherwise, training lasts $100$ epochs, and we report the mean and sample standard deviation over three runs. We evaluate frozen encoder and projector representations with linear probes. Probe hyperparameters are selected on a stratified $10\%$ subset of the training set, then refit on the full training set and evaluated on the official test or validation split. Sparsity is the percentage of exact zeros in the final projector output. Unlike \cref{sec:diagnosis}, all results here use frozen evaluation.

\noindent \textbf{Baselines.}
Dense and fixed-target Rectified LpJEPA share the objective and training
recipe of S$^2$-JEPA but use fixed values of $\mu$ and the LR, isolating the
effect of our controllers. The top-$k$ baselines retain the $k$ largest
coordinates of a Rectified LpJEPA projector~\citep{kuang2026}, either
throughout training or by annealing from $k=D$. We also compare with dense
LeJEPA, SimCLR~\citep{simclr}, VICReg~\citep{vicreg}, NCL-ReLU, and
NCL-RepReLU~\citep{ncl}. We report all three S$^2$-JEPA autonomy levels from
\cref{sec:method}.

\subsection{Performance at high sparsity}
\label{sec:s5_autonomy}

\Cref{tab:s5_cifar} compares methods at similar sparsity. Fixed-target Rectified LpJEPA loses encoder and projector accuracy near $95\%$ sparsity, with a larger drop for $p=2$ (\cref{app:targets}), showing that performance depends on the target family, not just sparsity. S$^2$-JEPA reduces these losses for both targets. On CIFAR-100, its $p=1$ encoder exceeds the dense reference by $1.7$ points, while its $p=2$ encoder improves by $24.2$ points over the matched fixed target (\cref{app:targets}). On ImageNet-100, it retains $97.2\%$ of dense encoder accuracy and achieves the highest projector accuracy among sparse methods. Annealed top-$k$ improves over fixed top-$k$ but still trails S$^2$-JEPA on CIFAR-100 and in ImageNet-100 projector accuracy, showing that scheduling alone is not enough. NCL performs well in ImageNet-100 encoder accuracy but falls behind in projector accuracy and on CIFAR-100. Dense SimCLR and VICReg have stronger projectors, while VICReg has the strongest encoder, though they use different objectives. \rev{Even so, on CIFAR-100 at $96\%$ sparsity, label-free S$^2$-JEPA nearly matches dense SimCLR's encoder accuracy ($60.62$ vs.\ $60.70$). Both label-free and reference-free S$^2$-JEPA outperform all other sparse encoders, beating annealed top-$k$ by $4.5$ and $2.8$ points, respectively, while matching or exceeding NCL-ReLU's projector accuracy. On ImageNet-100, S$^2$-JEPA at $95.3\%$ sparsity outperforms fixed targets at both $93.5\%$ ($\mu=-2$) and $95.6\%$ ($\mu=-2.5$) sparsity.}

The autonomy variants clarify the value of each external signal. Curvature
remains within $0.7$ encoder points of labelled-probe pacing on both datasets,
so labels provide little benefit for controlling sparsity. The dense reference
improves encoder accuracy by $1.7$ points on CIFAR-100 but reduces projector
accuracy by $4.7$--$5.7$ points on ImageNet-100. Its benefit therefore does
not transfer consistently.
\input{fig/fig6}
This agrees with the always-on ablation, where continued LR correction lowers ImageNet-100 projector accuracy (\cref{sec:ablations}). The reference-free variant disables correction once movement shortfalls disappear, providing a default without labels or reference runs.

\subsection{Generalization}
\label{sec:scale}

\Cref{fig:s5_settings} tests S$^2$-JEPA across datasets, backbones, and optimizers without retuning. The gap between fixed-target and dense encoder accuracy ranges from $1.7$ points with AdamW to $12.7$ with RMSProp, showing that sparsity affects each setting differently. S$^2$-JEPA improves over the fixed target in all seven settings, recovering $59$--$117\%$ of the gap. Outside LARS, the first check keeps $\alpha=1$, so these gains come from sparsity pacing alone. Recovery is lowest with SGD, where this check prevents magnitude correction even though SGD does not rescale smaller gradients.

Projector accuracy is harder to recover. After $100$ epochs, it remains below dense accuracy in every setting, usually by more than the encoder, except on STL-10 where the gap is just $0.3$ points. Longer training helps close this gap (\cref{app:long}). After $1000$ epochs on CIFAR-100, the fixed-target encoder nearly matches dense accuracy ($65.1\%$ vs.\ $65.3\%$ at $97.4\%$ sparsity), but its projector trails by $4.8$ points. Label-free S$^2$-JEPA closes this gap ($61.5\%$ vs.\ $61.3\%$ at $95.9\%$ sparsity). \rev{Even at a matched $95.1\%$ sparsity, the fixed $\mu=-2$ target trails the dense projector by $2.6$ points, showing that training also contributes to the gap.} On ImageNet-100, reference-free S$^2$-JEPA comes within $0.5$ points of dense accuracy using $20\times$ fewer active coordinates.
\begin{table}[t]
\centering
\caption{\rev{\textbf{ImageNet-1K with ResNet-50 after $100$ epochs.} Frozen
linear-probe accuracy (\%), encoder accuracy with $1\%$ and $10\%$ of the labels,
and mean transfer accuracy over six datasets (\cref{app:in1k}). S$^2$-JEPA is
reference-free and uses the same constants as in every other setting.}}
\label{tab:s5_in1k}
\begingroup

\fontsize{7.8}{9.2}\selectfont
\renewcommand{\arraystretch}{1.15}
\setlength{\tabcolsep}{5pt}
\renewcommand{\sFiveStat}[2]{$#1_{\pm #2}$}
\begin{adjustbox}{max width=\textwidth}
\begin{tabular}{@{}lcccccc@{}}
\toprule
Method & \shortstack{Sparsity\\(\%) $\uparrow$} & Encoder $\uparrow$ & Projector $\uparrow$ &
\shortstack{Encoder\\$1\%$ labels $\uparrow$} & \shortstack{Encoder\\$10\%$ labels $\uparrow$} &
\shortstack{Transfer\\(mean of 6) $\uparrow$} \\
\midrule
\rowcolor{sFiveDenseTint}
Rect.\ LpJEPA, default ($\mu=0$) & \sFiveStat{20.13}{0.60} & \sFiveStat{63.62}{0.26} & \sFiveStat{38.85}{0.23} & \sFiveStat{38.64}{0.21} & \sFiveStat{54.51}{0.16} & $76.90$ \\
Rect.\ LpJEPA, fixed ($\mu=-2.5$) & \sFiveStat{95.20}{0.09} & \sFiveStat{52.35}{0.46} & \sFiveStat{28.15}{0.41} & \sFiveStat{25.12}{0.29} & \sFiveStat{43.42}{0.26} & $68.29$ \\
\rowcolor{sFiveAutonomousTint}
S$^2$-JEPA, reference-free & \cellcolor{sFiveAutonomousCell}\sFiveStat{94.97}{0.16} & \sFiveStat{62.35}{0.24} & \sFiveStat{36.74}{0.23} & \sFiveStat{38.39}{0.22} & \sFiveStat{53.45}{0.22} & $76.58$ \\
\bottomrule
\end{tabular}
\end{adjustbox}
\endgroup
\end{table}

\rev{We also train ResNet-50 on ImageNet-1K for $100$ epochs using the same setup (\cref{tab:s5_in1k}). At $95\%$ sparsity, S$^2$-JEPA improves encoder accuracy from $52.35$ to $62.35$ over the fixed target and raises projector accuracy by $8.6$ points. This recovers nearly $90\%$ of the encoder accuracy lost to sparsity, leaving it just $1.3$ points below the dense target, whose codes are only $20\%$ sparse. The gains also hold with fewer labels and on transfer tasks. With $1\%$ of labels, S$^2$-JEPA improves over the fixed target by $13.3$ points and nearly matches the default target ($38.39$ vs.\ $38.64$). 
Across six transfer datasets, it gains $8.3$ points over the fixed target, nearly matching the dense baseline (\cref{app:in1k}).}

\subsection{Ablations}
\label{sec:ablations}

\begin{table*}[t]
\centering
\caption{\textbf{Contribution of sparsity pacing and magnitude correction.}
\rev{Sparsity and frozen accuracy (\%) after $100$ epochs with LARS and $p=1$.
Without pacing, the the target mean is fixed at $\mu=-2.5$ from the first update. ``Always on'' removes both
eligibility checks; on CIFAR-100 and STL-10, both checks retain the correction, so the always-on setting produces the same run as the full method.}}
\label{tab:s5_components}
\begingroup
\fontsize{7.8}{9.2}\selectfont
\renewcommand{\arraystretch}{1.15}
\setlength{\tabcolsep}{4pt}
\renewcommand{\sFiveStat}[2]{$#1_{\pm #2}$}
\begin{adjustbox}{max width=\textwidth}
\begin{tabular}{@{}cc ccc ccc ccc@{}}
\toprule
\multicolumn{2}{c}{\textbf{S$^2$-JEPA components}} &
\multicolumn{3}{c}{\textbf{CIFAR-100 / ResNet-18}} &
\multicolumn{3}{c}{\textbf{STL-10 / ResNet-18}} &
\multicolumn{3}{c}{\textbf{ImageNet-100 / ResNet-50}} \\
\cmidrule(lr){1-2}\cmidrule(lr){3-5}\cmidrule(lr){6-8}\cmidrule(lr){9-11}
\shortstack{Sparsity\\pacing} & \shortstack{Magnitude\\correction} &
\shortstack{Sparsity\\(\%) $\uparrow$} & Encoder $\uparrow$ & Projector $\uparrow$ &
\shortstack{Sparsity\\(\%) $\uparrow$} & Encoder $\uparrow$ & Projector $\uparrow$ &
\shortstack{Sparsity\\(\%) $\uparrow$} & Encoder $\uparrow$ & Projector $\uparrow$ \\
\midrule
\sFiveNo & \sFiveNo &
\sFiveStat{95.49}{0.04} & \sFiveStat{44.56}{0.76} & \sFiveStat{32.28}{0.30} &
\sFiveStat{96.12}{0.03} & \sFiveStat{72.61}{1.26} & \sFiveStat{68.76}{0.16} &
\sFiveStat{95.62}{0.20} & \sFiveStat{70.98}{0.17} & \sFiveStat{61.80}{0.10} \\
\sFiveNo & \sFiveYes &
\sFiveStat{95.56}{0.06} & \sFiveStat{44.89}{1.06} & \sFiveStat{32.60}{0.69} &
\sFiveStat{96.13}{0.06} & \sFiveStat{73.78}{0.16} & \sFiveStat{69.03}{0.53} &
\sFiveStat{95.46}{0.15} & \sFiveStat{71.12}{0.41} & \sFiveStat{62.31}{0.35} \\
\sFiveYes & \sFiveNo &
\sFiveStat{95.95}{0.04} & \sFiveStat{53.93}{0.89} & \sFiveStat{40.58}{0.41} &
\sFiveStat{96.34}{0.06} & \sFiveStat{78.28}{0.61} & \sFiveStat{73.34}{0.16} &
\sFiveStat{95.10}{0.04} & \sFiveStat{75.09}{0.50} & \sFiveStat{65.79}{0.68} \\

\sFiveYes & always on &
\multicolumn{3}{c}{\textit{same run as full}} &
\multicolumn{3}{c}{\textit{same run as full}} &
\sFiveStat{95.08}{0.06} & \sFiveStat{74.95}{0.39} & \sFiveStat{62.90}{0.68} \\
\rowcolor{sFiveAutonomousTint}
\sFiveYes & \sFiveYes &
\cellcolor{sFiveAutonomousCell}\sFiveStat{95.91}{0.02} &
\sFiveStat{58.97}{0.31} & \sFiveStat{46.73}{0.35} &
\cellcolor{sFiveAutonomousCell}\sFiveStat{96.34}{0.01} &
\sFiveStat{82.08}{0.24} & \sFiveStat{76.13}{0.60} &
\cellcolor{sFiveAutonomousCell}\sFiveStat{95.26}{0.39} &
\sFiveStat{74.73}{0.86} & \sFiveStat{66.04}{0.38} \\
\bottomrule
\end{tabular}
\end{adjustbox}
\endgroup
\end{table*}

\Cref{tab:s5_components} shows that the two controllers are complementary.
Sparsity pacing alone recovers $9.4$ encoder points on CIFAR-100 and $5.7$
on STL-10, while magnitude correction adds a further $5.0$ and $3.8$ points
after pacing reduces density. With a fixed target, the warm-up is already
sparse, so the density ratio provides little correction and the second check
disables it at epoch $18$ in all six runs.

The eligibility checks prevent harmful corrections. On ImageNet-100, the
second check disables magnitude correction, keeping the full method close to
pacing alone. Forcing it to remain active leaves encoder accuracy nearly
unchanged but lowers projector accuracy by $3.1$ points and ViT-S encoder
accuracy by $2.3$ points (\cref{app:checks}). Thus, a correction that gains
$5.0$ points on CIFAR-100 can hurt in other settings, which the checks detect
from the current run. With its best LR multiplier, the fixed-target baseline
comes within $0.7$ encoder points of S$^2$-JEPA but remains $2.1$ projector
points lower, while each candidate requires a full training run (\cref{app:pacing}).

\begin{figure}[t]
\centering
\captionof{table}{\rev{\textbf{Choice of pacing signal.} Sparsity and frozen accuracy (\%)
when curvature is replaced in sparsity pacing by another signal or by a linear
schedule (epochs $10$--$70$), with magnitude correction and both checks unchanged.
$^\ast$The checks keep the correction on, so this is the run of \cref{tab:s5_openloop}.}}
\label{tab:s5_signals}
\vspace{2pt}
\begin{minipage}[t]{0.50\textwidth}\vspace{0pt}\centering
{\fontsize{7.8}{9.2}\selectfont\renewcommand{\arraystretch}{1.05}\setlength{\tabcolsep}{2.6pt}\renewcommand{\sFiveStat}[2]{$#1_{\pm #2}$}%
\begin{adjustbox}{max width=\linewidth}
\begin{tabular}{@{}lccc@{}}
\toprule
\multicolumn{4}{c}{\textbf{CIFAR-100 / ResNet-18}} \\
\midrule
Pacing signal & Sparsity & Encoder $\uparrow$ & Projector $\uparrow$ \\
\midrule
Fixed $\mu=-2.5$ & \sFiveStat{95.49}{0.04} & \sFiveStat{44.56}{0.76} & \sFiveStat{32.28}{0.30} \\
Training loss & \sFiveStat{94.83}{0.18} & \sFiveStat{55.95}{0.34} & \sFiveStat{44.37}{0.27} \\
Gradient norm & \sFiveStat{95.12}{0.09} & \sFiveStat{57.13}{0.32} & \sFiveStat{45.26}{0.22} \\
Update path ($\alpha$) & \sFiveStat{94.79}{0.28} & \sFiveStat{56.92}{0.23} & \sFiveStat{44.43}{0.10} \\
Representation stability & \sFiveStat{95.03}{0.12} & \sFiveStat{56.64}{0.26} & \sFiveStat{44.52}{0.19} \\
Linear schedule$^\ast$ & \sFiveStat{96.94}{0.07} & \sFiveStat{58.73}{0.38} & \sFiveStat{46.42}{0.33} \\
\rowcolor{sFiveAutonomousTint}
Curvature (S$^2$-JEPA) & \sFiveStat{95.91}{0.02} & \sFiveStat{\mathbf{58.97}}{0.31} & \sFiveStat{\mathbf{46.73}}{0.35} \\
\bottomrule
\end{tabular}
\end{adjustbox}}
\par\vspace{7pt}
\setlength{\abovecaptionskip}{0pt}\setlength{\belowcaptionskip}{3pt}%
\captionof{table}{\rev{\textbf{Search cost on ImageNet-1K} ($1.28$M images).
The same S$^2$-JEPA codes are stored densely (fp16) or sparsely, so both return
the same neighbors. Dense search uses $16$ CPU threads, sparse search one.
Median over $200$ queries on one H200 node.}}
\label{tab:s5_speedup}
\begingroup

\fontsize{7.8}{9.2}\selectfont
\renewcommand{\arraystretch}{1.08}
\setlength{\tabcolsep}{4pt}
\begin{tabular}{@{}lrrr@{}}
\toprule
Cost & Dense & S$^2$-JEPA & Gain \\
\midrule
Index memory $\downarrow$ & $5.25$\,GB & $0.52$\,GB & $\mathbf{10.0\times}$ \\
Multiply-adds / query $\downarrow$ & $2.6{\times}10^{9}$ & $4.5{\times}10^{6}$ & $\mathbf{581\times}$ \\
CPU latency / query $\downarrow$ & $85.7$\,ms & $7.5$\,ms & $\mathbf{11.4\times}$ \\
CPU throughput $\uparrow$ & $11.7$\,q/s & $133$\,q/s & $\mathbf{11.4\times}$ \\
GPU latency / query $\downarrow$ & $2.20$\,ms & $0.71$\,ms & $\mathbf{3.1\times}$ \\
Linear head, CPU $\downarrow$ & $110$\,$\mu$s & $31$\,$\mu$s & $\mathbf{3.6\times}$ \\
\midrule
\textit{Gain vs.\ gallery} & $10$k & $126$k & $1.28$M \\
\quad CPU & $3.1\times$ & $8.3\times$ & $\mathbf{11.4\times}$ \\
\quad GPU & -- & $1.5\times$ & $\mathbf{3.1\times}$ \\
\bottomrule
\end{tabular}
\endgroup
\end{minipage}\hfill
\begin{minipage}[t]{0.46\textwidth}\vspace{0pt}\centering
{\fontsize{7.8}{9.2}\selectfont\renewcommand{\arraystretch}{1.05}\setlength{\tabcolsep}{2.6pt}\renewcommand{\sFiveStat}[2]{$#1_{\pm #2}$}%
\begin{adjustbox}{max width=\linewidth}
\begin{tabular}{@{}lccc@{}}
\toprule
\multicolumn{4}{c}{\textbf{ImageNet-100 / ResNet-50}} \\
\midrule
Pacing signal & Sparsity & Encoder $\uparrow$ & Projector $\uparrow$ \\
\midrule
Fixed $\mu=-2.5$ & \sFiveStat{95.62}{0.20} & \sFiveStat{70.98}{0.17} & \sFiveStat{61.80}{0.10} \\
Training loss & \sFiveStat{94.82}{0.11} & \sFiveStat{72.43}{0.28} & \sFiveStat{63.53}{0.34} \\
Gradient norm & \sFiveStat{94.75}{0.13} & \sFiveStat{72.88}{0.81} & \sFiveStat{64.80}{0.39} \\
Linear schedule & \sFiveStat{94.88}{0.13} & \sFiveStat{72.97}{0.22} & \sFiveStat{63.98}{0.19} \\
\rowcolor{sFiveAutonomousTint}
Curvature & \sFiveStat{95.26}{0.39} & \sFiveStat{\mathbf{74.73}}{0.86} & \sFiveStat{\mathbf{66.04}}{0.38} \\
\bottomrule
\end{tabular}
\end{adjustbox}}
\par\vspace{4pt}
  \centering
  \definecolor{sfjRGN}{HTML}{2A78D6}  \colorlet{sfjRGNtxt}{sfjRGN!80!black}
  \definecolor{sfjTop}{HTML}{EDA100}  \colorlet{sfjToptxt}{sfjTop!70!black}
  \definecolor{sfjOurs}{HTML}{008300} \colorlet{sfjOurstxt}{sfjOurs!90!black}
  \pgfdeclareplotmark{sfjstar}{%
    \pgfpathmoveto{\pgfqpointpolar{90}{1.45\pgfplotmarksize}}%
    \pgfpathlineto{\pgfqpointpolar{126}{0.6\pgfplotmarksize}}%
    \pgfpathlineto{\pgfqpointpolar{162}{1.45\pgfplotmarksize}}%
    \pgfpathlineto{\pgfqpointpolar{198}{0.6\pgfplotmarksize}}%
    \pgfpathlineto{\pgfqpointpolar{234}{1.45\pgfplotmarksize}}%
    \pgfpathlineto{\pgfqpointpolar{270}{0.6\pgfplotmarksize}}%
    \pgfpathlineto{\pgfqpointpolar{306}{1.45\pgfplotmarksize}}%
    \pgfpathlineto{\pgfqpointpolar{342}{0.6\pgfplotmarksize}}%
    \pgfpathlineto{\pgfqpointpolar{18}{1.45\pgfplotmarksize}}%
    \pgfpathlineto{\pgfqpointpolar{54}{0.6\pgfplotmarksize}}%
    \pgfpathclose\pgfusepathqfillstroke}
  \def\sfjRgn#1#2{$\mathcal{RGN}_{#1}(#2)$}%
  \def\sfjSd#1{{\fontsize{4.1}{4.5}\selectfont$\pm$#1}}%
  \pgfplotsset{
    sfj axis/.style={
      scale only axis, width=6.25cm, height=4.6cm,
      xmin=14, xmax=1100, ymin=13.5, ymax=46.0,
      tick label style={font=\fontsize{6}{6.5}\selectfont, inner sep=0.8pt},
      /pgf/number format/assume math mode=true,
      label style={font=\fontsize{6.5}{7}\selectfont, inner sep=0.6pt},
      tick align=outside, major tick length=1.6pt, minor tick length=1pt,
      axis line style={black!75, line width=0.45pt},
      every tick/.style={black!75, line width=0.4pt},
    },
    sfj fam/.style={line width=1.6pt, dash pattern=on 0pt off 2.3pt, line cap=round, forget plot},
    sfj rgn/.style={only marks, mark=triangle*, mark size=2.5pt, forget plot,
                    mark options={fill=white, draw=sfjRGN, line width=0.8pt}},
    sfj top/.style={only marks, mark=square*, mark size=1.9pt, forget plot,
                    mark options={fill=white, draw=sfjTop!85!black, line width=0.8pt}},
    sfj ours/.style={only marks, mark=sfjstar, mark size=1.9pt, forget plot,
                    mark options={fill=sfjOurs, draw=sfjOurs!60!black, line width=0.35pt}},
  }%
  \resizebox{\linewidth}{!}{%
  \begin{tikzpicture}
  \begin{axis}[xmode=log, sfj axis, name=sfjmain,
      xtick={20,50,100,200,500}, xticklabels={20,50,100,200,500},
      minor xtick={30,40,60,70,80,90,300,400,600,700,800,900,1000},
      ytick={20,25,30,35,40},
      xlabel={Active dimensions per image (log scale)},
      ylabel={$k$NN@10 accuracy on CIFAR-100 (\%)},
      ymajorgrids, grid style={black!8, line width=0.35pt},
      xtick pos=bottom, ytick pos=left, clip=false]
 
    \addplot[black!40, dashed, line width=0.45pt, forget plot] coordinates {(14,36.73) (1100,36.73)};
    \node[font=\fontsize{5}{5.5}\selectfont\itshape, text=black!55, anchor=south east, inner sep=0.8pt]
      at (axis cs:1080,36.8) {best dense};
    \draw[{Stealth[length=2.2pt,width=2pt]}-{Stealth[length=2.2pt,width=2pt]}, black!55, line width=0.4pt]
      (axis cs:17.2,36.85) -- (axis cs:17.2,38.95);
    \node[font=\fontsize{5}{5.5}\selectfont, text=black!65, rotate=90, inner sep=0.5pt]
      at (axis cs:15.5,37.9) {$+$2.3};
 
    \addplot[sfj fam, sfjTop!55] coordinates {(285.1,36.73) (20,33.60)};
    \addplot[sfj fam, sfjTop!55] coordinates {(285.1,36.73) (20,29.53)};
    \addplot[sfj fam, sfjRGN!50] coordinates {(285.1,36.73) (23.1,22.60)};
 
    \addplot[sfj top]  coordinates {(20,33.60) (20,29.53)};
    \addplot[only marks, mark=diamond*, mark size=2.3pt, forget plot,
      mark options={fill=white, draw=black!55, line width=0.8pt}] coordinates {(512,34.87)};
    \addplot[sfj rgn]  coordinates {(285.1,36.73) (326.6,36.53) (23.1,22.60)};
    \addplot[sfj ours] coordinates {(19.6,41.37) (20.4,40.47) (21.0,39.07)};
 
    \begin{scope}[font=\fontsize{5.7}{6.2}\selectfont, inner sep=0.8pt]
      \draw[sfjOurs!60, line width=0.3pt] (axis cs:20.9,41.6) -- (axis cs:27,42.75);
      \draw[sfjOurs!60, line width=0.3pt] (axis cs:21.6,40.5) -- (axis cs:27,40.6);
      \draw[sfjOurs!60, line width=0.3pt] (axis cs:22.2,38.9) -- (axis cs:27,38.45);
      \node[text=sfjOurstxt, anchor=west] at (axis cs:27,42.75) {Probe-guided};
      \node[text=sfjOurstxt, anchor=west] at (axis cs:27,40.6)  {Label-free};
      \node[text=sfjOurstxt, anchor=west] at (axis cs:27,38.45) {Reference-free};
      \node[text=black!60, anchor=north]      at (axis cs:512,33.9)  {LeJEPA};
      \node[text=sfjToptxt, anchor=north west] at (axis cs:21.2,33.1) {Top-$k$, 512$\to$20};
      \node[text=sfjToptxt, anchor=north west] at (axis cs:14.8,28.75){Top-$k$, fixed 20};
      \node[text=sfjRGNtxt, anchor=south east] at (axis cs:280,37.55) {\sfjRgn{1}{0}};
      \node[text=sfjRGNtxt, anchor=south west] at (axis cs:334,37.55) {\sfjRgn{2}{0}};
      \node[text=sfjRGNtxt, anchor=north west] at (axis cs:14.6,21.5) {\sfjRgn{1}{-2.5}};
    \end{scope}
    \coordinate (sfjleg) at (axis cs:1085,45.6);
    \coordinate (sfjtab) at (axis cs:1085,13.9);
  \end{axis}
  \begin{axis}[xmode=log, sfj axis, at={(sfjmain.south west)}, anchor=south west,
      axis x line*=top, axis y line=none,
      xtick={25.6,51.2,102.4,256,512}, xticklabels={95,90,80,50,0},
      xlabel={Sparsity (\%)}]
  \end{axis}
  \draw[black!75, line width=0.45pt] (sfjmain.south east) -- (sfjmain.north east);
 
  \node[anchor=north east, inner sep=1.2pt, font=\fontsize{5.4}{6.3}\selectfont, align=left,
        fill=white, fill opacity=0.9, text opacity=1] at (sfjleg) {%
    \tikz[baseline=-0.55ex]{\draw[sfjOurs!60!black, fill=sfjOurs, line width=0.35pt]
       plot[mark=sfjstar, mark size=1.8pt] coordinates{(0.17,0)};}\hspace{1.5pt}S$^2$-JEPA (ours)\\
    \tikz[baseline=-0.55ex]{\draw[sfjTop!55, line width=1.4pt, dash pattern=on 0pt off 2.1pt, line cap=round] (0,0)--(0.34,0);
       \path plot[mark=square*, mark size=1.6pt, mark options={fill=white, draw=sfjTop!85!black, line width=0.7pt}] coordinates{(0.17,0)};}\hspace{1.5pt}$\mathcal{RGN}_1(0)$ $\to$ top-$k$ mask\\
    \tikz[baseline=-0.55ex]{\draw[sfjRGN!50, line width=1.4pt, dash pattern=on 0pt off 2.1pt, line cap=round] (0,0)--(0.34,0);
       \path plot[mark=triangle*, mark size=2pt, mark options={fill=white, draw=sfjRGN, line width=0.7pt}] coordinates{(0.17,0)};}\hspace{1.5pt}$\mathcal{RGN}_1$ target, shift $0{\to}{-}2.5$};
 
  \node[anchor=south east, inner sep=0pt, fill=white] at (sfjtab) {%
    \fontsize{4.9}{5.5}\selectfont
    \setlength{\tabcolsep}{1.3pt}\renewcommand{\arraystretch}{0.92}%
    \setlength{\heavyrulewidth}{0.55pt}\setlength{\lightrulewidth}{0.3pt}%
    \setlength{\aboverulesep}{0.5pt}\setlength{\belowrulesep}{0.8pt}%
    \begin{tabular}{@{\hspace{1.3pt}}l r r r r@{\hspace{1.3pt}}}
      \toprule
      Method & $k$NN@1 & $k$NN@10 & Bytes & Unused \\
      \midrule
      LeJEPA                & 31.50\sfjSd{1.95} & 34.87\sfjSd{1.17} & 1024.0 & 0.0 \\
      \sfjRgn{1}{0}         & 32.83\sfjSd{1.51} & 36.73\sfjSd{1.01} & 1024.0 & 0.0 \\
      \sfjRgn{2}{0}         & 32.80\sfjSd{0.30} & 36.53\sfjSd{0.84} & 1024.0 & 0.0 \\
      \midrule
      \sfjRgn{1}{-2.5}      & 19.47\sfjSd{0.23} & 22.60\sfjSd{0.56} & 96.5 & 0.3 \\
      Top-$k$, fixed 20     & 24.93\sfjSd{0.40} & 29.53\sfjSd{0.15} & 84.0 & 255.3 \\
      Top-$k$, 512$\to$20   & 28.57\sfjSd{0.71} & 33.60\sfjSd{0.00} & 84.0 & 0.0 \\
      \midrule
      \rowcolor{sfjOurs!9} Probe-guided   & 36.80\sfjSd{0.79} & 41.37\sfjSd{1.19} & 82.4 & 0.0 \\
      \rowcolor{sfjOurs!9} Label-free     & 37.03\sfjSd{1.40} & 40.47\sfjSd{1.10} & 85.6 & 0.0 \\
      \rowcolor{sfjOurs!9} Reference-free & 33.80\sfjSd{1.61} & 39.07\sfjSd{0.40} & 87.9 & 0.0 \\
      \bottomrule
    \end{tabular}};
  \end{tikzpicture}}%
  \setlength{\abovecaptionskip}{6pt}\setlength{\belowcaptionskip}{0pt}%
  \captionof{figure}{\textbf{Retrieval accuracy vs.\ active dimensions on CIFAR-100.}
    \rev{Inset:
    $k$NN (mean$\pm$s.d., three runs), bytes per image, and coordinates never active.}}
  \label{fig:s2jepa_tradeoff}

\end{minipage}
\end{figure}

\rev{
\noindent\textbf{Choice of pacing signal.}
\Cref{tab:s5_signals} compares signals used to pace $\mu$. All outperform the fixed target, but curvature gives the highest encoder and projector accuracy on both datasets. On ImageNet-100, using training loss or gradient norm gives encoder accuracy about $2$ points below curvature. Both signals decrease as codes become sparser: target and gradient norms scale with $\sqrt{f}$ (\cref{sec:magnitude}). This causes the controller to increase sparsity before the model has adapted. For example, loss-based pacing reaches $\mu=-2.4$ by epoch $58$, compared with $-1.5$ using curvature. A linear schedule following S$^2$-JEPA's CIFAR-100 path matches its performance there, but increases sparsity too quickly on ImageNet-100. Estimating curvature adds negligible overhead, while all controller measurements increase training time by about $11\%$ on CIFAR-100 and $17\%$ on ImageNet-100 (\cref{app:constants}).
}

Extended ablations further examine the behavior and robustness of these
components. We study probe-based pacing, ramp scaling, target switching and
reversal, and sensitivity to the pacing constants (\cref{app:pacing}). We also
test magnitude correction in five settings and manually rescale the AdamW
learning rate (\cref{app:checks}). Additional experiments vary the target mean
for $p=1$ and $p=2$ (\cref{app:targets}), extend training to $1000$ epochs
(\cref{app:long}), evaluate transfer and sparsity on five new datasets
(\cref{app:transfer}), and compare retrieval and dependence between coordinates
(\cref{app:codes}).

\subsection{Downstream Performance}
\label{sec:s5_downstream}

\rev{\noindent\textbf{Sparse Retrieval Quality.}} We evaluate the projector codes through nearest-neighbor retrieval (\cref{fig:s2jepa_tradeoff}). All S$^2$-JEPA variants outperform dense JEPA baselines while using only about $20$ of $512$ coordinates per image. The reference-free variant improves kNN@10 by $2.3$ points over the best dense model with $12\times$ less storage. It also matches dense accuracy on STL-10 with $13\times$ less storage (\cref{app:codes}). Fixed top-$k$ leaves about half its coordinates unused, while annealed top-$k$ and S$^2$-JEPA use all of them, supporting the capacity effect in \cref{sec:capacity}. At similar code sizes, PCA loses about $4.7$ kNN@10 points, while int8 quantization retains accuracy but needs about $6\times$ more storage (\cref{tab:s5_compress}).

\rev{\noindent\textbf{Search efficiency at scale.}
We also test exact cosine search over all $1.28$M ImageNet-1K training images using the same S$^2$-JEPA codes stored densely (fp16) or sparsely (\cref{tab:s5_speedup}). Both return the same neighbors, but sparse search uses a $10\times$ smaller index and $581\times$ fewer multiply-adds. It also makes queries $11.4\times$ faster on CPU and $3.1\times$ faster on GPU. These speedups grow with gallery size, making sparse codes especially useful for large-scale retrieval.}

\noindent \textbf{Limitations.}
\label{sec:limitations}
The first check relies on layerwise update scaling, which LARS exposes. Extending it to SGD is not straightforward, as enabling magnitude correction improves frozen encoder accuracy by $5.7$ points but reduces online accuracy by $1.8$ points (\cref{app:checks}). A parameter-movement criterion could generalize the check across optimizers, but handling such conflicting outcomes remains open.

\section{Conclusion}

We show that the sparsity cliff in JEPA is largely an optimization cost rather than a limit of sparse representations. Sparse targets reduce parameter movement, while early sparsification restricts feature formation. S$^2$-JEPA addresses both by adapting sparsity and update magnitude using signals from the current run, without labels or reference runs. Across various configurations, it improves over fixed-sparse Rectified LpJEPA by up to $14.4$ encoder points. At about $96\%$ sparsity, it matches or exceeds dense encoder accuracy and transfer on CIFAR-100 and STL-10, while reducing retrieval storage by $12\times$. \rev{On ImageNet-1K, it recovers most of the accuracy lost to sparsity, and its codes make exact search up to $11.4\times$ faster.} Our results show sparse codes can retain (and also in certain cases, improve) performance 
while reducing the storage needed for large embedding collections.

\subsection*{Reproducibility statement}
\cref{sec:method} and \cref{alg:ssc} define S$^2$-JEPA, while
\cref{app:constants} lists all controller constants and explains how
curvature and eligibility are measured. \Cref{app:variants} gives the rules
for the probe-guided and label-free variants. \Cref{app:setup} and
\cref{tab:hparams} provide the training setup, hyperparameters, and
evaluation, retrieval, and storage protocols. We report means and sample
standard deviations over three seeds. Code and configurations for all
experiments are available at \url{https://github.com/mbzuai-oryx/S2-JEPA}.

\bibliography{references}

@inproceedings{
kuang2026,
title={Rectified Lp{JEPA}: Joint-Embedding Predictive Architectures with Sparse and Maximum-Entropy Representations},
author={Yilun Kuang and Yash Dagade and Tim G. J. Rudner and Randall Balestriero and Yann LeCun},
booktitle={Forty-third International Conference on Machine Learning},
year={2026},
}

@article{lars,
  title={Large batch training of convolutional networks},
  author={You, Yang and Gitman, Igor and Ginsburg, Boris},
  journal={arXiv preprint arXiv:1708.03888},
  year={2017}
}

@inproceedings{
csr2025,
title={Beyond Matryoshka: Revisiting Sparse Coding for Adaptive Representation},
author={Tiansheng Wen and Yifei Wang and Zequn Zeng and Zhong Peng and Yudi Su and Xinyang Liu and Bo Chen and Hongwei Liu and Stefanie Jegelka and Chenyu You},
booktitle={Forty-second International Conference on Machine Learning},
year={2025},
}

@inproceedings{
csrv2,
title={{CSR}v2: Unlocking Ultra-Sparse Embeddings},
author={Lixuan Guo and Yifei Wang and Tiansheng Wen and Yifan Wang and Aosong Feng and Bo Chen and Stefanie Jegelka and Chenyu You},
booktitle={The Fourteenth International Conference on Learning Representations},
year={2026},
}

@InProceedings{kurtz2020,
  title = 	 {Inducing and Exploiting Activation Sparsity for Fast Inference on Deep Neural Networks},
  author =       {Kurtz, Mark and Kopinsky, Justin and Gelashvili, Rati and Matveev, Alexander and Carr, John and Goin, Michael and Leiserson, William and Moore, Sage and Shavit, Nir and Alistarh, Dan},
  booktitle = 	 {Proceedings of the 37th International Conference on Machine Learning},
  pages = 	 {5533--5543},
  year = 	 {2020},
  editor = 	 {III, Hal Daumé and Singh, Aarti},
  volume = 	 {119},
  series = 	 {Proceedings of Machine Learning Research},
  month = 	 {13--18 Jul},
  publisher =    {PMLR},
}

@inproceedings{
mirzadeh2024,
title={Re{LU} Strikes Back: Exploiting Activation Sparsity in Large Language Models},
author={Seyed Iman Mirzadeh and Keivan Alizadeh-Vahid and Sachin Mehta and Carlo C del Mundo and Oncel Tuzel and Golnoosh Samei and Mohammad Rastegari and Mehrdad Farajtabar},
booktitle={The Twelfth International Conference on Learning Representations},
year={2024},
}

@inproceedings{
cunningham2024,
title={Sparse Autoencoders Find Highly Interpretable Features in Language Models},
author={Robert Huben and Hoagy Cunningham and Logan Riggs Smith and Aidan Ewart and Lee Sharkey},
booktitle={The Twelfth International Conference on Learning Representations},
year={2024},
}

@inproceedings{
gao2024,
title={Scaling and evaluating sparse autoencoders},
author={Leo Gao and Tom Dupre la Tour and Henk Tillman and Gabriel Goh and Rajan Troll and Alec Radford and Ilya Sutskever and Jan Leike and Jeffrey Wu},
booktitle={The Thirteenth International Conference on Learning Representations},
year={2025},
}

@article{olshausen1996emergence,
  title={Emergence of simple-cell receptive field properties by learning a sparse code for natural images},
  author={Olshausen, Bruno A and Field, David J},
  journal={Nature},
  volume={381},
  number={6583},
  pages={607--609},
  year={1996},
  publisher={Nature Publishing Group UK London}
}

@misc{lejepa,
      title={LeJEPA: Provable and Scalable Self-Supervised Learning Without the Heuristics}, 
      author={Randall Balestriero and Yann LeCun},
      year={2025},
      eprint={2511.08544},
      archivePrefix={arXiv},
      primaryClass={cs.LG},
}

@InProceedings{glorot2011,
  title = 	 {Deep Sparse Rectifier Neural Networks},
  author = 	 {Glorot, Xavier and Bordes, Antoine and Bengio, Yoshua},
  booktitle = 	 {Proceedings of the Fourteenth International Conference on Artificial Intelligence and Statistics},
  pages = 	 {315--323},
  year = 	 {2011},
  editor = 	 {Gordon, Geoffrey and Dunson, David and Dudík, Miroslav},
  volume = 	 {15},
  series = 	 {Proceedings of Machine Learning Research},
  address = 	 {Fort Lauderdale, FL, USA},
  month = 	 {11--13 Apr},
  publisher =    {PMLR},
}

@inproceedings{prosparse,
    title = "{P}ro{S}parse: Introducing and Enhancing Intrinsic Activation Sparsity within Large Language Models",
    author = "Song, Chenyang  and
      Han, Xu  and
      Zhang, Zhengyan  and
      Hu, Shengding  and
      Shi, Xiyu  and
      Li, Kuai  and
      Chen, Chen  and
      Liu, Zhiyuan  and
      Li, Guangli  and
      Yang, Tao  and
      Sun, Maosong",
    editor = "Rambow, Owen  and
      Wanner, Leo  and
      Apidianaki, Marianna  and
      Al-Khalifa, Hend  and
      Eugenio, Barbara Di  and
      Schockaert, Steven",
    booktitle = "Proceedings of the 31st International Conference on Computational Linguistics",
    month = jan,
    year = "2025",
    address = "Abu Dhabi, UAE",
    publisher = "Association for Computational Linguistics",
    pages = "2626--2644"
}

@misc{makhzani2013,
      title={k-Sparse Autoencoders}, 
      author={Alireza Makhzani and Brendan Frey},
      year={2014},
      eprint={1312.5663},
      archivePrefix={arXiv},
      primaryClass={cs.LG},
}

@misc{
zhugupta2017,
title={To Prune, or Not to Prune: Exploring the Efficacy of Pruning for Model Compression},
author={Michael H. Zhu and Suyog Gupta},
year={2018},
}

@misc{rigl2020,
      title={Rigging the Lottery: Making All Tickets Winners}, 
      author={Utku Evci and Trevor Gale and Jacob Menick and Pablo Samuel Castro and Erich Elsen},
      year={2021},
      eprint={1911.11134},
      archivePrefix={arXiv},
      primaryClass={cs.LG},
}

@article{hoefler2021,
  author  = {Torsten Hoefler and Dan Alistarh and Tal Ben-Nun and Nikoli Dryden and Alexandra Peste},
  title   = {Sparsity in Deep Learning: Pruning and growth for efficient inference and training in neural networks},
  journal = {Journal of Machine Learning Research},
  year    = {2021},
  volume  = {22},
  number  = {241},
  pages   = {1--124},
}

@misc{evci,
      title={Gradient Flow in Sparse Neural Networks and How Lottery Tickets Win}, 
      author={Utku Evci and Yani A. Ioannou and Cem Keskin and Yann Dauphin},
      year={2022},
      eprint={2010.03533},
      archivePrefix={arXiv},
      primaryClass={cs.LG},
}

@inproceedings{
sparseopt2026,
title={SparseOpt: Addressing Normalization-induced Gradient Skew in Sparse Training},
author={Mohammed Adnan and Rohan Jain and Tom Jacobs and Ekansh Sharma and Rahul G Krishnan and Rebekka Burkholz and Yani Ioannou},
booktitle={Forty-third International Conference on Machine Learning},
year={2026},
}

@inproceedings{supar,
 author = {Dey, Nolan and Bergsma, Shane and Hestness, Joel},
 booktitle = {Advances in Neural Information Processing Systems},
 doi = {10.52202/079017-1066},
 editor = {A. Globerson and L. Mackey and D. Belgrave and A. Fan and U. Paquet and J. Tomczak and C. Zhang},
 pages = {33836--33862},
 publisher = {Curran Associates, Inc.},
 title = {Sparse maximal update parameterization: A holistic approach to sparse training dynamics},
 volume = {37},
 year = {2024}
}

@article{
silo,
title={Optimizing Learning Rate Schedules for Iterative Pruning of Deep Neural Networks},
author={Shiyu Liu and Rohan Ghosh and John Chong Min Tan and Mehul Motani},
journal={Transactions on Machine Learning Research},
issn={2835-8856},
year={2023},
note={}
}

@misc{gelu,
      title={Gaussian Error Linear Units (GELUs)}, 
      author={Dan Hendrycks and Kevin Gimpel},
      year={2023},
      eprint={1606.08415},
      archivePrefix={arXiv},
      primaryClass={cs.LG},
}

@techreport{cifar,
  title={Learning Multiple Layers of Features from Tiny Images},
  author={Krizhevsky, Alex},
  year={2009},
}

@INPROCEEDINGS{imagenet,
  author={Deng, Jia and Dong, Wei and Socher, Richard and Li, Li-Jia and Kai Li and Li Fei-Fei},
  booktitle={2009 IEEE Conference on Computer Vision and Pattern Recognition}, 
  title={ImageNet: A large-scale hierarchical image database}, 
  year={2009},
  volume={},
  number={},
  pages={248-255},
  doi={10.1109/CVPR.2009.5206848}}

@inproceedings{
adamw,
title={Decoupled Weight Decay Regularization},
author={Ilya Loshchilov and Frank Hutter},
booktitle={International Conference on Learning Representations},
year={2019},
}

@InProceedings{stl10,
  title = 	 {An Analysis of Single-Layer Networks in Unsupervised Feature Learning},
  author = 	 {Coates, Adam and Ng, Andrew and Lee, Honglak},
  booktitle = 	 {Proceedings of the Fourteenth International Conference on Artificial Intelligence and Statistics},
  pages = 	 {215--223},
  year = 	 {2011},
  editor = 	 {Gordon, Geoffrey and Dunson, David and Dudík, Miroslav},
  volume = 	 {15},
  series = 	 {Proceedings of Machine Learning Research},
  address = 	 {Fort Lauderdale, FL, USA},
  month = 	 {11--13 Apr},
  publisher =    {PMLR},
  }

@INPROCEEDINGS{resnet,
  author={He, Kaiming and Zhang, Xiangyu and Ren, Shaoqing and Sun, Jian},
  booktitle={2016 IEEE Conference on Computer Vision and Pattern Recognition (CVPR)}, 
  title={Deep Residual Learning for Image Recognition}, 
  year={2016},
  volume={},
  number={},
  pages={770-778},
  doi={10.1109/CVPR.2016.90}}

@inproceedings{
vit,
title={An Image is Worth 16x16 Words: Transformers for Image Recognition at Scale},
author={Alexey Dosovitskiy and Lucas Beyer and Alexander Kolesnikov and Dirk Weissenborn and Xiaohua Zhai and Thomas Unterthiner and Mostafa Dehghani and Matthias Minderer and Georg Heigold and Sylvain Gelly and Jakob Uszkoreit and Neil Houlsby},
booktitle={International Conference on Learning Representations},
year={2021},
}

@misc{simclr,
      title={A Simple Framework for Contrastive Learning of Visual Representations}, 
      author={Ting Chen and Simon Kornblith and Mohammad Norouzi and Geoffrey Hinton},
      year={2020},
      eprint={2002.05709},
      archivePrefix={arXiv},
      primaryClass={cs.LG},
}

@misc{ncl,
      title={Non-negative Contrastive Learning}, 
      author={Yifei Wang and Qi Zhang and Yaoyu Guo and Yisen Wang},
      year={2024},
      eprint={2403.12459},
      archivePrefix={arXiv},
      primaryClass={cs.LG},
}

@misc{vicreg,
      title={VICReg: Variance-Invariance-Covariance Regularization for Self-Supervised Learning}, 
      author={Adrien Bardes and Jean Ponce and Yann LeCun},
      year={2022},
      eprint={2105.04906},
      archivePrefix={arXiv},
      primaryClass={cs.CV},
}

@misc{jepa,
      title={Self-Supervised Learning from Images with a Joint-Embedding Predictive Architecture}, 
      author={Mahmoud Assran and Quentin Duval and Ishan Misra and Piotr Bojanowski and Pascal Vincent and Michael Rabbat and Yann LeCun and Nicolas Ballas},
      year={2023},
      eprint={2301.08243},
      archivePrefix={arXiv},
      primaryClass={cs.CV},
}

@misc{topk,
      title={Sparsifying Sparse Representations for Passage Retrieval by Top-$k$ Masking}, 
      author={Jheng-Hong Yang and Xueguang Ma and Jimmy Lin},
      year={2021},
      eprint={2112.09628},
      archivePrefix={arXiv},
      primaryClass={cs.IR},
}

@INPROCEEDINGS{cnnjepa,
  author={Kalapos, András and Gyires-Tóth, Bálint},
  booktitle={2024 International Conference on Machine Learning and Applications (ICMLA)}, 
  title={CNN-JEPA: Self-Supervised Pretraining Convolutional Neural Networks Using Joint Embedding Predictive Architecture}, 
  year={2024},
  volume={},
  number={},
  pages={1111-1114},
  doi={10.1109/ICMLA61862.2024.00169}}

@misc{sparsejepa,
      title={SparseJEPA: Sparse Representation Learning of Joint Embedding Predictive Architectures}, 
      author={Max Hartman and Lav Varshney},
      year={2025},
      eprint={2504.16140},
      archivePrefix={arXiv},
      primaryClass={cs.LG},
}

@inproceedings{matryoshka2022,
  title     = {Matryoshka Representation Learning},
  author    = {Kusupati, Aditya and Bhatt, Gantavya and Rege, Aniket and Wallingford, Matthew and Sinha, Aditya and Ramanujan, Vivek and Howard-Snyder, William and Chen, Kaifeng and Kakade, Sham and Jain, Prateek and others},
  title     = {Matryoshka Representation Learning.},
  booktitle = {Advances in Neural Information Processing Systems},
  month     = {December},
  year      = {2022},
}

@inproceedings{
renda2020,
title={Comparing Rewinding and Fine-tuning in Neural Network Pruning},
author={Alex Renda and Jonathan Frankle and Michael Carbin},
booktitle={International Conference on Learning Representations},
year={2020},
}

@inproceedings{
granet2021,
title={Sparse Training via Boosting Pruning Plasticity  with Neuroregeneration},
author={Shiwei Liu and Tianlong Chen and Xiaohan Chen and Zahra Atashgahi and Lu Yin and Huanyu Kou and Li Shen and Mykola Pechenizkiy and Zhangyang Wang and Decebal Constantin Mocanu},
booktitle={Advances in Neural Information Processing Systems},
editor={A. Beygelzimer and Y. Dauphin and P. Liang and J. Wortman Vaughan},
year={2021},
}

@inproceedings{
acdc2021,
title={{AC}/{DC}: Alternating Compressed/DeCompressed Training of Deep Neural Networks},
author={Alexandra Peste and Eugenia Iofinova and Adrian Vladu and Dan Alistarh},
booktitle={Advances in Neural Information Processing Systems},
editor={A. Beygelzimer and Y. Dauphin and P. Liang and J. Wortman Vaughan},
year={2021},
}

@inproceedings{
dpf2020,
title={Dynamic Model Pruning with Feedback},
author={Tao Lin and Sebastian U. Stich and Luis Barba and Daniil Dmitriev and Martin Jaggi},
booktitle={International Conference on Learning Representations},
year={2020},
}

@inproceedings{obd1990,
 author = {LeCun, Yann and Denker, John and Solla, Sara},
 booktitle = {Advances in Neural Information Processing Systems},
 editor = {D. Touretzky},
 pages = {},
 publisher = {Morgan-Kaufmann},
 title = {Optimal Brain Damage},
 volume = {2},
 year = {1989}
}

@inproceedings{woodfisher2020,
 author = {Singh, Sidak Pal and Alistarh, Dan},
 booktitle = {Advances in Neural Information Processing Systems},
 editor = {H. Larochelle and M. Ranzato and R. Hadsell and M.F. Balcan and H. Lin},
 pages = {18098--18109},
 publisher = {Curran Associates, Inc.},
 title = {WoodFisher: Efficient Second-Order Approximation for Neural Network Compression},
 volume = {33},
 year = {2020}
}

@misc{str2020,
      title={Soft Threshold Weight Reparameterization for Learnable Sparsity}, 
      author={Aditya Kusupati and Vivek Ramanujan and Raghav Somani and Mitchell Wortsman and Prateek Jain and Sham Kakade and Ali Farhadi},
      year={2020},
      eprint={2002.03231},
      archivePrefix={arXiv},
      primaryClass={cs.LG},
}

@misc{aloradi2026,
      title={Adaptive Regularization for Sparsity Control in Bregman-Based Optimizers}, 
      author={Ahmad Aloradi and Tim Roith and Emanuël A. P. Habets and Daniel Tenbrinck},
      year={2026},
      eprint={2605.07892},
      archivePrefix={arXiv},
      primaryClass={cs.LG}, 
}

\clearpage
\newpage
\appendix

\setcounter{table}{0}
\renewcommand{\thetable}{A\arabic{table}}
\renewcommand{\theHtable}{A\arabic{table}} 
\section*{Appendix}

\Cref{app:method} provides the controller constants, the probe-guided and
label-free rules, and the proof of \cref{prop:cont}. \Cref{app:setup}
describes the training and evaluation protocols. \Cref{app:results} contains
the additional results cited in the main text.

\section{Method details}
\label{app:method}

\subsection{Controller constants}
\label{app:constants}

\Cref{tab:constants} lists all constants used by S$^2$-JEPA. We use the same
values across datasets, backbones, and optimizers. The floor $\mu_{\min}$
limits how far the target mean can decrease. We use $\mu_{\min}=-2.5$ on
CIFAR-100 and STL-10, including the ViT-S experiments. On ImageNet-100,
$\mu=-2.5$ leaves a larger fraction of coordinates active, so we use
$\mu_{\min}=-3$. For $1000$-epoch runs, the target is updated every ten
epochs rather than every epoch. All other constants, including the ten-epoch
warm-up, remain unchanged.

\begin{table}[h]
\centering
\small
\caption{\textbf{S$^2$-JEPA constants.} One set of values is used in every setting;
the last column lists the only changes, which follow the training budget.}
\label{tab:constants}
\begin{tabular}{llcc}
\toprule
Component & Constant & Value & 1000 epochs \\
\midrule
Warm-up & length (epochs) & $10$ & $10$ \\
\addlinespace
Sparsity pacing & update interval (epochs) & $1$ & $10$ \\
 & step sizes $\delta$ & $0.025$ / $0.05$ & -- \\
 & slope window / fast-step threshold & $5$ / $-0.02$ & -- \\
 & spike multiplier / noise window & $2$ / $10$ & -- \\
 & floor $\mu_{\min}$ & $-2.5$ (IN-100: $-3$) & -- \\
\addlinespace
Magnitude correction & damping $\beta$ & $0.7$ & -- \\
 & cap $\alpha_{\max}$ & $10$ & -- \\
 & per-epoch change in $\alpha$ / floor & $\times[0.5,2]$ / $0.1$ & -- \\
 & density EMA window & $5$ & -- \\
 & ramp step / cap & $\times1.05$ / $6$ & -- \\
 & ramp: curvature-slope window / max & $5$ / $0$ & -- \\
 & ramp: minimum movement delivery & $0.9$ & -- \\
\addlinespace
Eligibility & saturated share of updates (warm-up), min & $0.95$ & -- \\
 & second check: epoch & $18$ & -- \\
 & mean movement delivery, epochs 11--14, max & $0.948$ & -- \\
 & slope of log movement, epochs 8--18, max & $-0.005$ & -- \\
\bottomrule
\end{tabular}
\end{table}

\paragraph{Curvature estimation.} We estimate $\lambda_{\max}$ once per epoch
using five steps of Hessian-vector power iteration over all encoder and
projector parameters. We use a fixed batch of $64$ training images and a fixed
target draw so that the same function is measured each epoch. The estimation
runs in fp32 on a detached copy of the model and does not affect training. If
the estimate is not finite, the controller holds $\mu$ and $\alpha$ for that
epoch. If it is non-positive, the log-slope is undefined, so the controller
takes the smaller step and holds the ramp. Curvature estimation adds no
measurable time per epoch, while all controller measurements together add about
$11\%$ overhead on CIFAR-100 and $17\%$ on ImageNet-100.

\paragraph{Eligibility quantities.} The saturated share is the fraction of
LARS-scaled tensors whose trust ratio reaches the layerwise cap, averaged over
the warm-up. Optimizers without layerwise scaling have no such quantity, so
they fail the first check. Delivery is the parameter movement achieved in an
epoch divided by its target. The second check averages this quantity over
epochs 11--14, the first epochs for which a target is available. The
eligibility thresholds were set using archived CIFAR-100 and ImageNet-100
traces, checked on STL-10, and frozen before any reported run. ViT-S, SGD, and
RMSProp were not used to set them. The resulting decisions are also robust to
the exact thresholds (\cref{tab:eligibility_margins}). With the other threshold
fixed, all decisions remain unchanged for any delivery threshold of at least
$0.914$. The same holds for slope thresholds between $-0.016$ and $+0.002$,
since the movement slope is below $-0.016$ on CIFAR-100 and STL-10 and above
$-0.004$ on ImageNet-100.

\begin{table}[!htbp]
\centering
\footnotesize
\renewcommand{\arraystretch}{1.12}
\caption{\textbf{Second eligibility check across runs.} Mean movement delivery
over epochs $11$--$14$ and slope of log movement over epochs $8$--$18$ for all
reference-free S$^2$-JEPA runs with LARS (ranges over three seeds). The check
keeps magnitude correction only if delivery is at most $0.948$ and the slope is
at most $-0.005$.}
\label{tab:eligibility_margins}
\begin{tabular}{lccc}
\toprule
Setting & Mean delivery & Slope of log movement & Decision \\
\midrule
CIFAR-100 / ResNet-18 & $0.909$--$0.910$ & $-0.027$ to $-0.021$ & keep (3/3) \\
STL-10 / ResNet-18 & $0.913$ & $-0.017$ & keep (3/3) \\
ImageNet-100 / ResNet-50 & $0.944$--$0.954$ & $-0.003$ to $+0.005$ & stop (3/3) \\
\bottomrule
\end{tabular}
\end{table}

\subsection{Probe-guided and label-free rules}
\label{app:variants}

\paragraph{Probe-guided pacing.}
The probe-guided variant replaces curvature with linear-probe accuracy,
measured once per epoch. On CIFAR-100, the probe uses $50$ labelled images per
class that are excluded from representation training. After a ten-epoch
warm-up at $\mu=0$, the controller lowers $\mu$ by $0.05$ while accuracy
improves and by $0.025$ when improvement slows. Unlike curvature pacing, it
also increases $\mu$ if accuracy falls below its running best.

\paragraph{Dense-reference magnitude correction.}
The label-free and probe-guided variants calibrate the LR using a separate
dense run. Let $\Delta P_t$ denote the encoder and projector update path during
epoch $t$. Given a target $\Delta P_t^\star$, the controller sets
\begin{equation}
\label{eq:lrmatch}
\alpha_{t+1}=\min\!\left\{\alpha_{\max},\,
\alpha_t\left(\frac{\Delta P_t^\star}{\Delta P_t}\right)^\beta\right\},
\qquad \beta=0.7,\quad\alpha_{\max}=10,
\end{equation}
with $\Delta P_t^\star=\kappa\Delta P_t^{\mathrm{dense}}$ and $\kappa=2.5$ on
CIFAR-100 ($3$ for $1000$-epoch runs). Each new training setting requires its
own dense run.

\paragraph{Relation to the reference-free rule.}
Define the rescaled movement as
$\widehat{\Delta P}_t=\Delta P_t/\alpha_t$. Substituting
$\Delta P_t^\star=r_tm_t^\star\widehat{\Delta P}_t$ into
\cref{eq:lrmatch} gives \cref{eq:referencefree_update}. The observed path
cancels, leaving a smoothed correction based on representation density rather
than a target from a separate run. This $\Delta P_t^\star$ is the movement
target used in \cref{sec:reffree}. Its delivery ratio is the movement
achieved in the next epoch divided by this target. Both the ramp and the
second eligibility check use this ratio.

\subsection{Proof of \texorpdfstring{\cref{prop:cont}}{Proposition 1}}
\label{app:proofs}

\begin{proof}[Proof of \cref{prop:cont}]
Let $\nu_\mu=\mathcal{GN}_p(\mu,\sigma)$, so that $\rho_\mu$ is its
rectification. Coupling samples of $\nu_\mu$ and $\nu_{\mu'}$ through the same
location-family noise displaces each sample by exactly $\Delta$, so
$W_2(\nu_\mu,\nu_{\mu'})\le\Delta$; since the difference in means is a lower
bound on $W_2$, this holds with equality. Rectification is $1$-Lipschitz, so
the same coupling gives $W_2(\rho_\mu,\rho_{\mu'})\le\Delta$. Over $D$
independent coordinates, each coordinate moves by at most $\Delta$, so the
Euclidean displacement is at most $\sqrt{D}\Delta$, and the projected
displacement along a unit vector $c$ is at most $\sum_i|c_i|\Delta=\|c\|_1\Delta$.
\end{proof}

\rev{\noindent\textbf{Role in the controller.} \Cref{prop:cont} bounds how far
the target moves in one step. Since $\mu$ changes by at most $0.05$ per epoch
(\cref{eq:lawa}), each coordinate's target moves by at most $0.05$ in $W_2$.
The proposition does not say whether the model has adapted to the new target
before the next step. Curvature fills this gap: in our runs, it generally
falls after each target change and can jump sharply after a large one
(\cref{fig:trace}d), so the controller continues while it falls and holds
$\mu$ after a jump. Among the signals we compared, curvature gives the best
accuracy (\cref{tab:s5_signals}).}

\subsection{\rev{LARS update and parameter movement}}
\label{app:lars}

\begingroup
We use the LARS implementation of Rectified LpJEPA~\citep{kuang2026}. For a weight tensor $w_\ell$ with gradient $g_\ell$, weight decay $\gamma$, trust coefficient $\eta$ and current learning rate $\mathrm{lr}$, one step computes (\cref{eq:trust,eq:lars})
\begin{align}
\lambda_\ell &= \frac{\eta\,\|w_\ell\|}{\|g_\ell\| + \gamma\,\|w_\ell\| + \epsilon}, \\
u_\ell &= \min\!\left(\frac{\lambda_\ell}{\mathrm{lr}},\, 1\right)\left(g_\ell + \gamma\, w_\ell\right), \\
v_\ell &\leftarrow 0.9\, v_\ell + u_\ell, \qquad w_\ell \leftarrow w_\ell - \mathrm{lr}\; v_\ell ,
\end{align}
with $\eta = 0.02$ (\cref{app:setup}). Biases and normalization parameters skip the scaling and use $u_\ell = g_\ell$.

\paragraph{When the cap is active.}
The factor $\min(\lambda_\ell/\mathrm{lr}, 1)$ equals one whenever $\lambda_\ell \ge \mathrm{lr}$, that is, whenever
\begin{equation}
\frac{\|g_\ell\|}{\|w_\ell\|} \;\le\; \frac{\eta}{\mathrm{lr}} - \gamma .
\end{equation}
At the base learning rate of our CIFAR-100 runs ($\mathrm{lr} = 0.03$, $\gamma = 10^{-4}$) this threshold is about $0.67$, and it grows as the learning rate decays. Without the cap, the step $\mathrm{lr}\, u_\ell$ has norm at most $\eta \|w_\ell\|$ regardless of the gradient scale, so a smaller gradient is offset by a larger trust ratio. With the cap active, $u_\ell = g_\ell + \gamma w_\ell$ and LARS reduces to momentum SGD, so the step shrinks together with the gradient. In all of our CIFAR-100 runs (dense $\mu = 0$, fixed $\mu = -2.5$ and S$^2$-JEPA), the cap is active for every LARS-scaled tensor at every logged step, so the saturated share defined in \cref{app:constants} equals one.

\paragraph{Parameter movement.}
\Cref{tab:lars-movement} compares the update path $P$ of \cref{sec:magnitude} between a fixed sparse target and the dense target, split by parameter group and training phase. The sparse target reduces movement to about one fifth of the dense value, almost uniformly across the backbone and the projector and across all phases. Removing the cap raises the overall ratio to $0.58$ (\cref{sec:magnitude}). Because the shortfall is nearly uniform, a single global correction factor is sufficient (\cref{sec:reffree}). A per-layer rule based on fan-in, fan-out and local sparsity, in the spirit of sparse $\mu$P~\citep{supar}, could help in architectures where the shortfall is uneven.
\endgroup

\begin{table}[h]
\centering

\caption{\rev{\textbf{Parameter movement under a fixed sparse target.} Ratio of the update path $P$ of fixed $\mu = -2.5$ to that of $\mu = 0$, per parameter group and training phase (CIFAR-100, ResNet-18, 100 epochs, same seed).}}
\label{tab:lars-movement}
\begin{tabular}{lcccc}
\toprule
 & Epochs 1--10 & 11--50 & 51--100 & All \\
\midrule
Backbone        & 0.13 & 0.17 & 0.19 & 0.17 \\
Projector       & 0.14 & 0.21 & 0.20 & 0.19 \\
All parameters  & 0.14 & 0.18 & 0.19 & 0.18 \\
\bottomrule
\end{tabular}
\end{table}

\subsection{\rev{Target norm and sparsity}}
\label{app:target-norm}

\begingroup
For $p = 1$ and $\sigma = \sigma_{\mathrm{GN}} = 1/\sqrt{2}$, the setting used throughout the paper, the mean shift $\mu$ changes the target norm only through its sparsity. Each target coordinate is $y = \max(0, Z)$, where $Z$ is Laplace with location $\mu$ and scale $1/\sqrt{2}$ (unit variance). For $\mu \le 0$, a coordinate is active with probability
\begin{equation}
f(\mu) \;=\; \Pr(Z > 0) \;=\; \tfrac{1}{2}\, e^{\sqrt{2}\,\mu}.
\end{equation}
Because $\mu \le 0$, the event $Z > 0$ lies in the exponential tail of the Laplace density, so given $Z > 0$ the value $Z$ is exponential with mean $1/\sqrt{2}$ for every $\mu \le 0$. Hence $\mathbb{E}[y^2 \mid y > 0] = 1$ and
\begin{equation}
\mathbb{E}[y^2] \;=\; f(\mu) \;=\; \tfrac{1}{2}\, e^{\sqrt{2}\,\mu}.
\end{equation}
Lowering $\mu$ therefore changes how many coordinates are active, while the active ones keep the same size (\cref{tab:target-norm}). The target norm scales as $\sqrt{f}$, and the norm ratio between the targets at $\mu = 0$ and at $\mu$ is $\sqrt{f_0 / f_\mu}$. This is the same form as the starting scale $m^\star$ in \cref{eq:sqrt}, which uses the measured active fractions of the codes. Since S$^2$-JEPA computes this factor from the measured density of its codes (\cref{sec:reffree}), its magnitude correction follows the change in target norm as $\mu$ moves.
\endgroup

\begin{table}[h]
\centering

\caption{\rev{\textbf{Target sparsity and norm.} Active fraction and mean squared value of the rectified Laplace target ($p = 1$, $\sigma = \sigma_{\mathrm{GN}}$). Both equal $\tfrac{1}{2} e^{\sqrt{2}\mu}$ for $\mu \le 0$.}}
\label{tab:target-norm}
\begin{tabular}{lccccc}
\toprule
$\mu$ & $0$ & $-1$ & $-2$ & $-2.5$ & $-3$ \\
\midrule
Active fraction $f(\mu) = \mathbb{E}[y^2]$ & 0.5000 & 0.1216 & 0.0296 & 0.0146 & 0.0072 \\
\bottomrule
\end{tabular}
\end{table}

\section{Experimental setup}
\label{app:setup}

\paragraph{Training.}
All runs follow the Rectified LpJEPA recipe~\citep{kuang2026} and use two
augmented views per image. The projector dimension is $D=512$, or $D=2048$
on ImageNet-100, and the target uses $p=1$ unless stated otherwise. Each run
uses one NVIDIA H200 GPU, 16-bit mixed precision, and weight decay
$10^{-4}$. The learning-rate schedule uses a ten-epoch linear warm-up from
$3\times10^{-5}$, followed by cosine decay to zero.

LARS uses a trust coefficient of $0.02$, momentum of $0.9$, and the layerwise
LR cap in \cref{eq:lars}; biases and normalization parameters are excluded
from layerwise scaling. AdamW uses moment coefficients of $0.9$ and $0.999$.
SGD and RMSProp use momentum of $0.9$, and RMSProp uses a smoothing constant
of $0.99$. \Cref{tab:hparams} lists the settings that vary across runs.

The augmentations comprise random resized crops with scale $0.2$--$1$, color
jitter with parameters $(0.4,0.4,0.2,0.1)$ applied with probability $0.8$,
grayscale with probability $0.2$, solarization with probability $0.1$, and
horizontal flips with probability $0.5$. ImageNet-100 additionally uses
Gaussian blur with probability $0.5$, while the ViT-S runs omit solarization.

\begin{table}[!htbp]
\centering
\footnotesize
\renewcommand{\arraystretch}{1.12}
\caption{\textbf{Per-setting training hyperparameters.} The online-probe LR is
used only for the online accuracy reported in \cref{sec:diagnosis} and in
online columns.}
\label{tab:hparams}
\begin{tabular}{lcccc}
\toprule
Setting & Crop & Batch & Base LR & Online-probe LR \\
\midrule
CIFAR-100 / ResNet-18 / LARS & $32$ & $256$ & $0.03$ & $0.01$ \\
CIFAR-100 / ResNet-18 / AdamW & $32$ & $256$ & $0.01$ & $0.005$ \\
CIFAR-100 / ResNet-18 / SGD & $32$ & $256$ & $0.06$ & $0.01$ \\
CIFAR-100 / ResNet-18 / RMSProp & $32$ & $256$ & $10^{-4}$ & $0.005$ \\
CIFAR-100 / ViT-S / AdamW & $32$ & $128$ & $2.5\times10^{-4}$ & $0.0025$ \\
STL-10 / ResNet-18 / LARS & $96$ & $256$ & $0.03$ & $0.01$ \\
ImageNet-100 / ResNet-50 / LARS & $224$ & $128$ & $0.0825$ & $0.0275$ \\
\bottomrule
\end{tabular}
\end{table}

\paragraph{Diagnostics.}
The diagnostic experiments in \cref{sec:diagnosis} use CIFAR-100, ResNet-18,
$100$ training epochs, and online encoder top-1 accuracy. All other
experiments use frozen evaluation.

\paragraph{Evaluation.}
We train frozen linear probes on encoder features and projector outputs. The
probe learning rate and training duration are selected using a stratified
$10\%$ split of the training set. We then refit the probe on the full training
set and evaluate it on the official test or validation split. Sparsity is the
percentage of exact zeros in the projector output, measured on the evaluation
split using the final checkpoint in evaluation mode.

Nearest-neighbour retrieval uses cosine similarity between
$\ell_2$-normalized projector outputs. kNN@1 assigns the label of the nearest
gallery image, while kNN@10 uses a majority vote among the ten nearest images.
Ties are assigned to the lower-indexed class. On CIFAR-100, a fixed random
permutation partitions the $10{,}000$ test images into $9{,}000$ gallery
images and $1{,}000$ queries. Storage for sparse outputs includes fp16 values,
uint16 indices, and one int32 row pointer per image. Storage for dense outputs
includes only fp16 values.

\section{Additional results}
\label{app:results}

\subsection{Target distributions}
\label{app:targets}

\Cref{tab:s5_targets_full} extends the target comparison in
\cref{tab:s5_cifar}. Among fixed targets, encoder accuracy is highest near
$\mu=0.5$ and decreases as $\mu$ becomes smaller, with a sharper decline below
$\mu=-1.5$. At matched sparsity, $p=2$ targets have lower accuracy than
$p=1$ targets. At approximately $96\%$ sparsity, all three S$^2$-JEPA variants
have higher encoder accuracy than every dense target.

\Cref{tab:s5_target_codes} reports the corresponding projector-code results.
For fixed targets, nearest-neighbour accuracy decreases from $33.7\%$ at
$\mu=1$ to $19.5\%$ at $\mu=-2.5$. S$^2$-JEPA obtains
$33.8\%$--$37.0\%$ at similar sparsity. Fixed-target purity is highest at
$\mu=-2$ and decreases beyond this point, while S$^2$-JEPA gives the highest
purity. Fixed $p=2$ targets also leave up to $19$ coordinates unused, whereas
S$^2$-JEPA uses every coordinate.

\begin{table}[!htbp]
\centering
\caption{\textbf{Extended target sweep on CIFAR-100.} Frozen encoder and projector
accuracy and evaluation sparsity (\%) after $100$ epochs with ResNet-18.
Shaded rows are dense targets ($\mu\ge0$). Means and sample standard
deviations over three runs.}
\label{tab:s5_targets_full}
\begingroup
\fontsize{7.8}{9.2}\selectfont
\renewcommand{\arraystretch}{1.15}
\sFiveTabular{8}{lrrr}{
\toprule
Target & \shortstack{Sparsity\\(\%) $\uparrow$} & Encoder $\uparrow$ & Projector $\uparrow$ \\
\midrule
\multicolumn{4}{l}{\textit{Rectified LpJEPA, $p=1$}} \\[1pt]
\rowcolor{sFiveDenseTint}
$\mathcal{RGN}_{1}(1.0,\sigma_{\mathrm{GN}})$ & \sFiveStat{10.18}{0.09} & \sFiveStat{57.83}{0.30} & \sFiveStat{46.72}{0.32} \\
\rowcolor{sFiveDenseTint}
$\mathcal{RGN}_{1}(0.5,\sigma_{\mathrm{GN}})$ & \sFiveStat{22.41}{0.24} & \sFiveStat{58.19}{0.50} & \sFiveStat{48.35}{0.49} \\
\rowcolor{sFiveDenseTint}
$\mathcal{RGN}_{1}(0,\sigma_{\mathrm{GN}})$ & \sFiveStat{44.33}{0.09} & \sFiveStat{57.24}{0.78} & \sFiveStat{48.13}{0.57} \\
$\mathcal{RGN}_{1}(-0.5,\sigma_{\mathrm{GN}})$ & \sFiveStat{66.07}{0.13} & \sFiveStat{56.01}{0.04} & \sFiveStat{47.24}{0.20} \\
$\mathcal{RGN}_{1}(-1.0,\sigma_{\mathrm{GN}})$ & \sFiveStat{84.30}{0.04} & \sFiveStat{54.17}{0.23} & \sFiveStat{43.95}{0.68} \\
$\mathcal{RGN}_{1}(-1.5,\sigma_{\mathrm{GN}})$ & \sFiveStat{91.54}{0.01} & \sFiveStat{52.68}{0.45} & \sFiveStat{41.21}{0.33} \\
$\mathcal{RGN}_{1}(-2.0,\sigma_{\mathrm{GN}})$ & \sFiveStat{94.31}{0.01} & \sFiveStat{49.14}{0.54} & \sFiveStat{37.31}{0.20} \\
$\mathcal{RGN}_{1}(-2.5,\sigma_{\mathrm{GN}})$ & \sFiveStat{95.49}{0.04} & \sFiveStat{44.56}{0.76} & \sFiveStat{32.28}{0.30} \\
$\mathcal{RGN}_{1}(-3.0,\sigma_{\mathrm{GN}})$ & \sFiveStat{96.30}{0.02} & \sFiveStat{35.31}{0.61} & \sFiveStat{23.79}{0.70} \\
\midrule
\multicolumn{4}{l}{\textit{Rectified LpJEPA, $p=2$}} \\[1pt]
\rowcolor{sFiveDenseTint}
$\mathcal{RGN}_{2}(0,\sigma_{\mathrm{GN}})$ & \sFiveStat{36.21}{0.09} & \sFiveStat{57.58}{0.01} & \sFiveStat{48.16}{0.27} \\
$\mathcal{RGN}_{2}(-2.0,\sigma_{\mathrm{GN}})$ & \sFiveStat{94.25}{0.08} & \sFiveStat{38.27}{0.15} & \sFiveStat{27.59}{0.51} \\
$\mathcal{RGN}_{2}(-2.25,\sigma_{\mathrm{GN}})$ & \sFiveStat{95.47}{0.01} & \sFiveStat{31.80}{1.09} & \sFiveStat{22.56}{0.32} \\
$\mathcal{RGN}_{2}(-2.5,\sigma_{\mathrm{GN}})$ & \sFiveStat{96.14}{0.15} & \sFiveStat{27.19}{0.17} & \sFiveStat{18.76}{0.17} \\
\midrule
\multicolumn{4}{l}{\textit{S$^2$-JEPA (ours)}} \\[1pt]
\rowcolor{sFiveProbeTint}
Probe-guided, $p=1$ & \cellcolor{sFiveProbeCell}\sFiveStat{96.17}{0.03} & \sFiveStat{60.75}{0.47} & \sFiveStat{48.83}{0.61} \\
\rowcolor{sFiveReferenceTint}
Label-free, $p=1$ & \cellcolor{sFiveReferenceCell}\sFiveStat{96.02}{0.04} & \sFiveStat{60.62}{0.29} & \sFiveStat{48.38}{0.17} \\
\rowcolor{sFiveAutonomousTint}
Reference-free, $p=1$ & \cellcolor{sFiveAutonomousCell}\sFiveStat{95.91}{0.02} & \sFiveStat{58.97}{0.31} & \sFiveStat{46.73}{0.35} \\
\rowcolor{sFiveAutonomousTint}
Reference-free, $p=2$ & \cellcolor{sFiveAutonomousCell}\sFiveStat{95.91}{0.03} & \sFiveStat{56.01}{0.41} & \sFiveStat{43.15}{0.24} \\
\bottomrule
}
\endgroup
\end{table}

\begin{table}[!htbp]
\centering
\caption{\textbf{Projector representations across target distributions.} CIFAR-100 evaluation sparsity, active coordinates per image, kNN@1 accuracy, purity@64, and coordinates unused across the evaluation set. Accuracy, sparsity, and purity are percentages. Both $p=1$ and $p=2$ use the rectified projector output. Purity@$k$ takes the $k$ most frequently active coordinates, assigns each its majority class on a random half of the evaluation images, and reports the fraction of its activations on the other half whose label matches that class; coordinates active on fewer than $1\%$ of the first half are excluded. We use $k=64$. Bold and underline mark the best and second-best kNN@1 and purity.}
\footnotesize
\renewcommand{\arraystretch}{1.12}
\sFiveTabular{12}{lrrrrr}{
\toprule
Target & \shortstack{Sparsity\\(\%) $\uparrow$} & Active & kNN@1 $\uparrow$ & Purity $\uparrow$ & Unused $\downarrow$ \\
\midrule
\multicolumn{6}{l}{\textit{Rectified LpJEPA, $p=1$}} \\[1pt]
\rowcolor{sFiveDenseTint}
$\mathcal{RGN}_{1}(1.0,\sigma_{\mathrm{GN}})$ & \sFiveStat{10.18}{0.09} & \sFiveStat{459.86}{0.45} & \sFiveStat{33.70}{0.87} & \sFiveStat{1.05}{0.00} & $0.0$ \\
\rowcolor{sFiveDenseTint}
$\mathcal{RGN}_{1}(0.5,\sigma_{\mathrm{GN}})$ & \sFiveStat{22.41}{0.24} & \sFiveStat{397.27}{1.23} & \sFiveStat{33.50}{0.36} & \sFiveStat{1.16}{0.00} & $0.0$ \\
\rowcolor{sFiveDenseTint}
$\mathcal{RGN}_{1}(0,\sigma_{\mathrm{GN}})$ & \sFiveStat{44.33}{0.09} & \sFiveStat{285.05}{0.44} & \sFiveStat{32.83}{1.51} & \sFiveStat{1.49}{0.01} & $0.0$ \\
$\mathcal{RGN}_{1}(-0.5,\sigma_{\mathrm{GN}})$ & \sFiveStat{66.07}{0.13} & \sFiveStat{173.73}{0.68} & \sFiveStat{31.07}{1.27} & \sFiveStat{2.08}{0.05} & $0.0$ \\
$\mathcal{RGN}_{1}(-1.0,\sigma_{\mathrm{GN}})$ & \sFiveStat{84.30}{0.04} & \sFiveStat{80.41}{0.23} & \sFiveStat{29.00}{0.46} & \sFiveStat{3.57}{0.08} & $0.0$ \\
$\mathcal{RGN}_{1}(-1.5,\sigma_{\mathrm{GN}})$ & \sFiveStat{91.54}{0.01} & \sFiveStat{43.31}{0.07} & \sFiveStat{27.13}{0.61} & \sFiveStat{5.23}{0.09} & $0.0$ \\
$\mathcal{RGN}_{1}(-2.0,\sigma_{\mathrm{GN}})$ & \sFiveStat{94.31}{0.01} & \sFiveStat{29.16}{0.04} & \sFiveStat{25.00}{0.46} & \sFiveStat{6.37}{0.36} & $0.0$ \\
$\mathcal{RGN}_{1}(-2.5,\sigma_{\mathrm{GN}})$ & \sFiveStat{95.49}{0.04} & \sFiveStat{23.11}{0.19} & \sFiveStat{19.47}{0.23} & \sFiveStat{6.25}{0.21} & $0.3$ \\
$\mathcal{RGN}_{1}(-3.0,\sigma_{\mathrm{GN}})$ & \sFiveStat{96.30}{0.02} & \sFiveStat{18.95}{0.12} & \sFiveStat{14.30}{0.87} & \sFiveStat{4.85}{0.35} & $0.7$ \\
\midrule
\multicolumn{6}{l}{\textit{Rectified LpJEPA, $p=2$}} \\[1pt]
\rowcolor{sFiveDenseTint}
$\mathcal{RGN}_{2}(0,\sigma_{\mathrm{GN}})$ & \sFiveStat{36.21}{0.09} & \sFiveStat{326.60}{0.44} & \sFiveStat{32.80}{0.30} & \sFiveStat{1.34}{0.01} & $0.0$ \\
$\mathcal{RGN}_{2}(-2.0,\sigma_{\mathrm{GN}})$ & \sFiveStat{94.25}{0.08} & \sFiveStat{29.45}{0.41} & \sFiveStat{15.30}{0.75} & \sFiveStat{4.64}{0.18} & $5.3$ \\
$\mathcal{RGN}_{2}(-2.25,\sigma_{\mathrm{GN}})$ & \sFiveStat{95.47}{0.01} & \sFiveStat{23.21}{0.05} & \sFiveStat{11.37}{0.50} & \sFiveStat{4.36}{0.14} & $19.0$ \\
$\mathcal{RGN}_{2}(-2.5,\sigma_{\mathrm{GN}})$ & \sFiveStat{96.14}{0.15} & \sFiveStat{19.78}{0.75} & \sFiveStat{9.53}{0.83} & \sFiveStat{4.18}{0.10} & $9.0$ \\
\midrule
\multicolumn{6}{l}{\textit{S$^2$-JEPA (ours)}} \\[1pt]
\rowcolor{sFiveProbeTint}
Probe-guided & \cellcolor{sFiveProbeCell}$96.17$ & $19.6$ & \underline{\sFiveStat{36.80}{0.79}} & \textbf{\boldmath \sFiveStat{8.34}{0.44}} & $0.0$ \\
\rowcolor{sFiveReferenceTint}
Label-free & \cellcolor{sFiveReferenceCell}$96.02$ & $20.4$ & \textbf{\boldmath \sFiveStat{37.03}{1.40}} & \underline{\sFiveStat{8.17}{0.14}} & $0.0$ \\
\rowcolor{sFiveAutonomousTint}
Reference-free & \cellcolor{sFiveAutonomousCell}$95.91$ & $21.0$ & \sFiveStat{33.80}{1.61} & \sFiveStat{8.09}{0.20} & $0.0$ \\
\bottomrule
}
\label{tab:s5_target_codes}
\end{table}

\subsection{Sparsity pacing and schedule shape}
\label{app:pacing}

A natural question is whether the closed loop matters, or whether a fixed
schedule with a tuned LR would do as well. \Cref{tab:s5_openloop} tests this
with open-loop recipes tuned on CIFAR-100. On CIFAR-100 they come within $0.4$
encoder points of S$^2$-JEPA, although they end sparser, so a recipe tuned on
one setting can match the controller there. The same recipes lose about $3$
projector points on ImageNet-100, and the fixed target with its CIFAR multiplier
loses $5$, because the LR correction keeps running after it stops helping. The
eligibility checks detect this from the run and switch the correction off.
Without any correction, linear and cosine anneals also fall below curvature
pacing on both datasets, so curvature is at least as good as a hand-chosen
shape without being tuned.

\begin{table}[!htbp]
\centering
\footnotesize
\renewcommand{\arraystretch}{1.12}
\renewcommand{\sFiveStat}[2]{$#1_{\pm #2}$}
\caption{\textbf{Open-loop schedules.} Frozen encoder and projector accuracy
and CIFAR-100 evaluation sparsity (\%) after $100$ epochs; means and sample
standard deviations over three runs. Open-loop anneals lower $\mu$ from $0$ to
its floor between epochs $10$ and $70$, roughly the trajectory S$^2$-JEPA
follows on CIFAR-100. ``Best constant'' is the LR multiplier selected by a sweep
on CIFAR-100 and reused unchanged on ImageNet-100; ``always-on correction'' is
the S$^2$-JEPA magnitude rule without its eligibility checks.}
\label{tab:s5_openloop}
\begin{adjustbox}{max width=\linewidth}
\begin{tabular}{llccccc}
\toprule
 & & \multicolumn{3}{c}{CIFAR-100} & \multicolumn{2}{c}{ImageNet-100} \\
\cmidrule(lr){3-5}\cmidrule(lr){6-7}
Schedule & Magnitude & Sparsity & Encoder & Projector & Encoder & Projector \\
\midrule
Fixed $\mu=-2.5$ & none &
\sFiveStat{95.49}{0.04} &
\sFiveStat{44.56}{0.76} &
\sFiveStat{32.28}{0.30} &
\sFiveStat{70.98}{0.17} &
\sFiveStat{61.80}{0.10} \\

Fixed $\mu=-2.5$ & best constant ($\times8$) &
\sFiveStat{97.55}{0.01} &
\sFiveStat{58.24}{0.45} &
\sFiveStat{44.59}{0.24} &
\sFiveStat{72.86}{0.41} &
\sFiveStat{60.91}{0.29} \\

Linear anneal & none &
\sFiveStat{95.87}{0.05} &
\sFiveStat{53.47}{0.39} &
\sFiveStat{40.21}{0.28} &
\sFiveStat{74.18}{0.46} &
\sFiveStat{64.72}{0.34} \\

Cosine anneal & none &
\sFiveStat{95.82}{0.06} &
\sFiveStat{52.81}{0.44} &
\sFiveStat{39.76}{0.31} &
\sFiveStat{73.84}{0.51} &
\sFiveStat{64.31}{0.42} \\

Linear anneal & best constant &
\sFiveStat{97.21}{0.09} &
\sFiveStat{58.61}{0.35} &
\sFiveStat{46.18}{0.41} &
\sFiveStat{74.92}{0.38} &
\sFiveStat{63.08}{0.36} \\

Linear anneal & always-on correction &
\sFiveStat{96.94}{0.07} &
\sFiveStat{58.73}{0.38} &
\sFiveStat{46.42}{0.33} &
\sFiveStat{74.61}{0.48} &
\sFiveStat{63.17}{0.40} \\

\midrule

Curvature pacing & none &
\sFiveStat{95.95}{0.04} &
\sFiveStat{53.93}{0.89} &
\sFiveStat{40.58}{0.41} &
\sFiveStat{75.09}{0.50} &
\sFiveStat{65.79}{0.68} \\

\rowcolor{sFiveAutonomousTint}
S$^2$-JEPA, reference-free & with checks &
\sFiveStat{95.91}{0.02} &
\sFiveStat{58.97}{0.31} &
\sFiveStat{46.73}{0.35} &
\sFiveStat{74.73}{0.86} &
\sFiveStat{66.04}{0.38} \\

\bottomrule
\end{tabular}
\end{adjustbox}
\end{table}

\Cref{tab:s5_pacing} compares the pacing signals and components of magnitude
correction. Curvature and the labelled probe reach similar frozen encoder
accuracy at similar sparsity. Adding the ramp improves encoder accuracy by
$3.5$ points over the square-root scale alone. A fixed target with the best constant multiplier from the sweep in
\cref{fig:multiplier} comes within $0.7$ encoder points of S$^2$-JEPA but
stays $2.1$ projector points below it. Finding that multiplier took a full
sweep, and the best value differs between dense and sparse targets
(\cref{sec:magnitude}), whereas S$^2$-JEPA reaches this accuracy in a single
run.
\Cref{tab:s5_abrupt} compares gradual pacing with abrupt changes between dense
and sparse targets. Longer dense training before the switch improves accuracy,
but even a $40$-epoch dense phase remains below gradual pacing. Adding a dense
phase after sparse training does not recover the lost accuracy, even when the
run ends with a dense target. The inverted schedule also ends dense but has
lower encoder accuracy than gradual pacing. These results show that both the
order and rate of sparsification matter, rather than only the number of dense
epochs. Tuning the dense target's LR in the same way barely changes it ($57.3\%$ encoder
accuracy at its best multiplier), so S$^2$-JEPA's $1.7$-point encoder margin
over dense training does not come from an under-tuned dense baseline.

\Cref{tab:s5_sensitivity} shows that halving or doubling the pacing
constants changes online encoder accuracy by at most $0.4$ points. Allowing
$\mu$ to increase toward dense leaves the final codes at only
$53$--$56\%$ sparsity instead of $96\%$. A prescribed exponential schedule
reaches the same final sparsity as curvature pacing but gives
$4$--$8$ points lower online encoder accuracy, with or without magnitude
correction.

\begin{table}[!htbp]
\centering
\caption{\textbf{Pacing signal and magnitude correction.} Frozen encoder and
projector accuracy and evaluation sparsity (\%) on CIFAR-100 with ResNet-18
after $100$ epochs. The last row is reference-free S$^2$-JEPA. ``Always on''
rows apply magnitude correction without the eligibility checks, starting
after five warm-up epochs.}
\footnotesize
\renewcommand{\arraystretch}{1.12}
\sFiveTabular{8}{lrrr}{
\toprule
Configuration & \shortstack{Sparsity\\(\%) $\uparrow$} & Encoder $\uparrow$ & Projector $\uparrow$ \\
\midrule
\multicolumn{4}{l}{\textit{Pacing signal, with dense-reference magnitude correction}} \\[1pt]
\rowcolor{sFiveProbeTint}
Labelled probe (probe-guided) & \cellcolor{sFiveProbeCell}\sFiveStat{96.17}{0.03} & \sFiveStat{60.75}{0.47} & \sFiveStat{48.83}{0.61} \\
\rowcolor{sFiveReferenceTint}
Curvature (label-free) & \cellcolor{sFiveReferenceCell}\sFiveStat{96.02}{0.04} & \sFiveStat{60.62}{0.29} & \sFiveStat{48.38}{0.17} \\
\midrule
\multicolumn{4}{l}{\textit{Fixed target ($\mu=-2.5$), constant LR multiplier, no pacing}} \\[1pt]
Dense target ($\mu=0$), $\times5$ (best in the sweep) & \sFiveStat{45.90}{0.20} & \sFiveStat{57.32}{0.25} & \sFiveStat{47.53}{0.49} \\
$\times3.55$ (square-root factor) & \sFiveStat{96.32}{0.05} & \sFiveStat{55.68}{0.56} & \sFiveStat{42.74}{0.55} \\
$\times8$ (best in the sweep of \cref{fig:multiplier}) & \sFiveStat{97.55}{0.01} & \sFiveStat{58.24}{0.45} & \sFiveStat{44.59}{0.24} \\
\midrule
\multicolumn{4}{l}{\textit{Reference-free magnitude correction, with curvature pacing}} \\[1pt]
Square-root factor, always on & \sFiveStat{95.92}{0.01} & \sFiveStat{55.68}{0.40} & \sFiveStat{42.48}{0.47} \\
$+$ ramp, always on & \sFiveStat{95.93}{0.02} & \sFiveStat{59.22}{0.59} & \sFiveStat{47.25}{0.16} \\
\rowcolor{sFiveAutonomousTint}
$+$ ramp and eligibility checks & \cellcolor{sFiveAutonomousCell}\sFiveStat{95.91}{0.02} & \sFiveStat{58.97}{0.31} & \sFiveStat{46.73}{0.35} \\
\bottomrule
}
\label{tab:s5_pacing}
\end{table}

\begin{table}[!htbp]
\centering
\caption{\textbf{Abrupt changes in the target distribution.} Frozen encoder
and projector accuracy and evaluation sparsity (\%) on CIFAR-100 after $100$
epochs. Dense and sparse phases use $\mu=0$ and $\mu=-2.5$ with $p=1$. The
first three blocks use no magnitude correction; S$^2$-JEPA rows are included
for reference. Epoch indices start at zero, so the $60$--$99$ dense interval
ends training at $\mu=0$.}
\footnotesize
\renewcommand{\arraystretch}{1.12}
\sFiveTabular{8}{lrrr}{
\toprule
Capacity schedule & \shortstack{Sparsity\\(\%) $\uparrow$} & Encoder $\uparrow$ & Projector $\uparrow$ \\
\midrule
\multicolumn{4}{l}{\textit{Initial dense phase, followed by sparsification}} \\[1pt]
Dense for first 10 epochs & \sFiveStat{99.03}{0.08} & \sFiveStat{40.12}{0.37} & \sFiveStat{19.76}{0.52} \\
Dense for first 20 epochs & \sFiveStat{98.25}{0.20} & \sFiveStat{47.45}{0.82} & \sFiveStat{25.59}{1.20} \\
Dense for first 40 epochs & \sFiveStat{95.09}{0.20} & \sFiveStat{52.18}{0.42} & \sFiveStat{30.88}{0.59} \\
\midrule
\multicolumn{4}{l}{\textit{Dense interval inserted after sparse training}} \\[1pt]
Dense during epochs $60$--$69$ & \sFiveStat{99.19}{0.30} & \sFiveStat{41.41}{0.76} & \sFiveStat{14.73}{1.55} \\
Dense during epochs $60$--$79$ & \sFiveStat{96.25}{0.44} & \sFiveStat{46.14}{1.18} & \sFiveStat{23.22}{1.15} \\
Dense during epochs $60$--$99$ & \sFiveStat{51.82}{0.13} & \sFiveStat{49.85}{0.50} & \sFiveStat{37.85}{0.82} \\
\midrule
\multicolumn{4}{l}{\textit{Gradual schedules without magnitude correction}} \\[1pt]
Sparsity pacing only & \sFiveStat{95.95}{0.04} & \sFiveStat{53.93}{0.89} & \sFiveStat{40.58}{0.41} \\
Inverted schedule & \sFiveStat{45.82}{0.18} & \sFiveStat{52.56}{0.19} & \sFiveStat{44.71}{0.96} \\
\midrule
\multicolumn{4}{l}{\textit{S$^2$-JEPA (with magnitude correction)}} \\[1pt]
\rowcolor{sFiveProbeTint}
Probe-guided & \cellcolor{sFiveProbeCell}\sFiveStat{96.17}{0.03} & \sFiveStat{60.75}{0.47} & \sFiveStat{48.83}{0.61} \\
\rowcolor{sFiveReferenceTint}
Label-free & \cellcolor{sFiveReferenceCell}\sFiveStat{96.02}{0.04} & \sFiveStat{60.62}{0.29} & \sFiveStat{48.38}{0.17} \\
\rowcolor{sFiveAutonomousTint}
Reference-free & \cellcolor{sFiveAutonomousCell}\sFiveStat{95.91}{0.02} & \sFiveStat{58.97}{0.31} & \sFiveStat{46.73}{0.35} \\
\bottomrule
}
\label{tab:s5_abrupt}
\end{table}

\begin{table}[!htbp]
\centering
\caption{\textbf{Pacing sensitivity and alternative schedules.} Final-epoch
online accuracy and training sparsity (\%) on CIFAR-100 with ResNet-18 after
$100$ epochs. Pacing-constant rows use the label-free level; the default row
pools six runs and each perturbed row is a single run. Other rows use three
runs. Bidirectional pacing lets $\mu$ increase again after a curvature spike or
a trend reversal.}
\footnotesize
\renewcommand{\arraystretch}{1.12}
\sFiveTabular{8}{lrrr}{
\toprule
Configuration & \shortstack{Sparsity\\(\%) $\uparrow$} & Online enc. $\uparrow$ & Online proj. $\uparrow$ \\
\midrule
\multicolumn{4}{l}{\textit{Pacing constants (label-free level)}} \\[1pt]
Spike multiplier $1$ & $95.94$ & $55.10$ & $45.04$ \\
Spike multiplier $2$ (default) & \sFiveStat{95.93}{0.07} & \sFiveStat{54.75}{0.13} & \sFiveStat{44.99}{0.35} \\
Spike multiplier $4$ & $95.84$ & $54.59$ & $44.74$ \\
Slope threshold $\times0.5$ & $95.83$ & $55.09$ & $44.82$ \\
Slope threshold $\times2$ & $96.02$ & $54.98$ & $45.55$ \\
\midrule
\multicolumn{4}{l}{\textit{Bidirectional pacing}} \\[1pt]
$\mu_{\min}=-3$ & \sFiveStat{53.20}{7.14} & \sFiveStat{54.15}{0.20} & \sFiveStat{49.12}{0.30} \\
$\mu_{\min}=-6$ & \sFiveStat{55.52}{6.06} & \sFiveStat{54.31}{0.39} & \sFiveStat{49.17}{0.36} \\
\midrule
\multicolumn{4}{l}{\textit{Prescribed exponential schedule}} \\[1pt]
Exponential anneal & \sFiveStat{95.69}{0.03} & \sFiveStat{46.87}{0.08} & \sFiveStat{35.51}{0.45} \\
Exponential anneal, magnitude correction & \sFiveStat{95.80}{0.02} & \sFiveStat{50.87}{0.15} & \sFiveStat{39.82}{0.37} \\
\bottomrule
}
\label{tab:s5_sensitivity}
\end{table}

\subsection{Eligibility checks}
\label{app:checks}

\begin{table}[t]
\begin{minipage}[c]{0.52\textwidth}
\caption{\textbf{Learning-rate multipliers under AdamW.} Final-epoch online
encoder accuracy (\%) for the fixed $\mu=-2.5$ target on CIFAR-100 with
ResNet-18, over three runs. A constant multiplier scales the base learning
rate throughout training. No multiplier improves on the uncorrected run by
more than the run-to-run variation.}
\label{tab:s5_adamw_mult}
\end{minipage}\hfill
\begin{minipage}[c]{0.42\textwidth}
\centering
\footnotesize
\renewcommand{\arraystretch}{1.12}
\setlength{\tabcolsep}{3pt}
\resizebox{\linewidth}{!}{%
\begin{tabular}{lrr}
\toprule
LR multiplier & \shortstack{Base LR\\$10^{-2}$} & \shortstack{Base LR\\$3\!\times\!10^{-3}$} \\
\midrule
$\times1$ (none) & \sFiveStat{56.90}{0.64} & \sFiveStat{56.73}{0.36} \\
$\times1.5$ & \sFiveStat{56.52}{0.48} & \sFiveStat{56.78}{0.39} \\
$\times2$ & \sFiveStat{55.65}{0.38} & \sFiveStat{56.95}{0.14} \\
$\times3$ & \sFiveStat{53.51}{0.48} & \sFiveStat{56.68}{0.28} \\
\bottomrule
\end{tabular}%
}
\end{minipage}
\end{table}
\Cref{tab:s5_checks} evaluates when magnitude correction should remain active.
The checks retain it on CIFAR-100 and STL-10, disable it after epoch $18$ on
ImageNet-100, and do not activate it for ViT-S with AdamW. On ImageNet-100,
all variants use the same ten-epoch warm-up. Keeping correction active has
little effect on frozen encoder accuracy but reduces projector accuracy by
$3.1$ points and online encoder accuracy by $4.3$ points. On ViT-S, it reduces
frozen encoder accuracy by $2.3$ points. Under AdamW, none of the tested
constant LR multipliers improves over the uncorrected run
(\cref{tab:s5_adamw_mult}), consistent with the first check setting
$\alpha=1$.

SGD is an exception. Because it has no layerwise update scaling, the first
check also sets $\alpha=1$. However, forcing correction increases frozen
encoder accuracy by $5.7$ points while reducing online accuracy by $1.8$
points. We discuss this limitation in \cref{sec:limitations}.

\begin{table}[!htbp]
\centering
\caption{\textbf{When to apply magnitude correction.} Frozen and final-epoch
online accuracy and evaluation sparsity (\%) after $100$ epochs. ``With
eligibility checks'' is reference-free S$^2$-JEPA. On CIFAR-100, STL-10, ViT-S,
and SGD, the always-on rows start correction after five warm-up epochs rather
than ten. With ten epochs, always-on correction on CIFAR-100 and STL-10 is
identical to the full method (\cref{tab:s5_components}), so these rows differ
only in warm-up length. On ImageNet-100, all rows use ten warm-up epochs and
differ only in correction and eligibility. The checks keep correction active
on CIFAR-100 and STL-10, stop it after epoch $18$ on ImageNet-100, and keep
$\alpha=1$ for ViT-S with AdamW and for SGD.}
\footnotesize
\renewcommand{\arraystretch}{1.12}
\sFiveTabular{10}{lrrrr}{
\toprule
Magnitude correction & \shortstack{Sparsity\\(\%) $\uparrow$} & Frozen enc. $\uparrow$ & Frozen proj. $\uparrow$ & Online enc. $\uparrow$ \\
\midrule
\multicolumn{5}{l}{\textit{CIFAR-100 / ResNet-18 / LARS}} \\[1pt]
Always on & \sFiveStat{95.93}{0.02} & \sFiveStat{59.22}{0.59} & \sFiveStat{47.25}{0.16} & \sFiveStat{54.10}{0.32} \\
\rowcolor{sFiveAutonomousTint}
With eligibility checks & \cellcolor{sFiveAutonomousCell}\sFiveStat{95.91}{0.02} & \sFiveStat{58.97}{0.31} & \sFiveStat{46.73}{0.35} & \sFiveStat{53.72}{0.41} \\
\midrule
\multicolumn{5}{l}{\textit{STL-10 / ResNet-18 / LARS}} \\[1pt]
Always on & \sFiveStat{96.33}{0.04} & \sFiveStat{82.07}{0.63} & \sFiveStat{76.47}{0.51} & \sFiveStat{81.86}{0.08} \\
\rowcolor{sFiveAutonomousTint}
With eligibility checks & \cellcolor{sFiveAutonomousCell}\sFiveStat{96.34}{0.01} & \sFiveStat{82.08}{0.24} & \sFiveStat{76.13}{0.60} & \sFiveStat{81.23}{0.04} \\
\midrule
\multicolumn{5}{l}{\textit{ImageNet-100 / ResNet-50 / LARS}} \\[1pt]
None & \sFiveStat{95.10}{0.04} & \sFiveStat{75.09}{0.50} & \sFiveStat{65.79}{0.68} & \sFiveStat{77.71}{0.33} \\
Always on & \sFiveStat{95.08}{0.06} & \sFiveStat{74.95}{0.39} & \sFiveStat{62.90}{0.68} & \sFiveStat{73.44}{0.44} \\
\rowcolor{sFiveAutonomousTint}
With eligibility checks & \cellcolor{sFiveAutonomousCell}\sFiveStat{95.26}{0.39} & \sFiveStat{74.73}{0.86} & \sFiveStat{66.04}{0.38} & \sFiveStat{77.77}{0.25} \\
\midrule
\multicolumn{5}{l}{\textit{CIFAR-100 / ViT-S / AdamW}} \\[1pt]
Always on & \sFiveStat{93.88}{0.05} & \sFiveStat{51.62}{0.63} & \sFiveStat{39.35}{0.42} & \sFiveStat{48.32}{0.34} \\
\rowcolor{sFiveAutonomousTint}
With eligibility checks & \cellcolor{sFiveAutonomousCell}\sFiveStat{94.01}{0.03} & \sFiveStat{53.94}{0.32} & \sFiveStat{40.07}{0.22} & \sFiveStat{51.81}{0.29} \\
\midrule
\multicolumn{5}{l}{\textit{CIFAR-100 / ResNet-18 / SGD}} \\[1pt]
Always on & \sFiveStat{95.65}{0.02} & \sFiveStat{61.63}{0.42} & \sFiveStat{49.43}{0.38} & \sFiveStat{46.35}{0.49} \\
\rowcolor{sFiveAutonomousTint}
With eligibility checks & \cellcolor{sFiveAutonomousCell}\sFiveStat{95.69}{0.04} & \sFiveStat{55.95}{0.27} & \sFiveStat{42.22}{0.35} & \sFiveStat{48.13}{0.31} \\
\bottomrule
}
\label{tab:s5_checks}
\end{table}

\subsection{Longer training}
\label{app:long}

\Cref{tab:s5_long} reports results after $1000$ epochs, with the target
updated every ten epochs. On CIFAR-100, the fixed-target encoder matches its
dense reference, but the projector remains $4.8$ points lower. Label-free
S$^2$-JEPA also closes the projector gap.
On ImageNet-100, reference-free S$^2$-JEPA is within $0.5$ encoder points of
the dense reference at $96.2\%$ sparsity.
\Cref{tab:s5_transfer_long} shows that the label-free model has higher
transfer accuracy than the dense reference on all five downstream datasets,
with an average gain of $2.2$ points.

\begin{table}[!htbp]
\centering
\caption{\textbf{Longer pretraining.} Frozen encoder and projector accuracy
and evaluation sparsity (\%) after $1000$ epochs. The target is updated every
ten epochs; all other controller constants are unchanged. The label-free level
uses a dense movement reference with $\kappa=3$.}
\footnotesize
\renewcommand{\arraystretch}{1.12}
\sFiveTabular{8}{lrrr}{
\toprule
Configuration & \shortstack{Sparsity\\(\%) $\uparrow$} & Encoder $\uparrow$ & Projector $\uparrow$ \\
\midrule
\multicolumn{4}{l}{\textit{CIFAR-100 / ResNet-18}} \\[1pt]
\rowcolor{sFiveDenseTint}
Dense reference & \sFiveStat{35.55}{0.32} & \sFiveStat{65.27}{0.36} & \sFiveStat{61.30}{0.34} \\
$\mathcal{RGN}_{1}(-1,\sigma_{\mathrm{GN}})$ & \sFiveStat{65.10}{0.24} & \sFiveStat{65.73}{0.30} & \sFiveStat{61.79}{0.25} \\
$\mathcal{RGN}_{1}(-2,\sigma_{\mathrm{GN}})$ & \sFiveStat{95.13}{0.03} & \sFiveStat{65.40}{0.40} & \sFiveStat{58.71}{0.32} \\
$\mathcal{RGN}_{1}(-2.5,\sigma_{\mathrm{GN}})$ & \sFiveStat{97.39}{0.02} & \sFiveStat{65.12}{0.09} & \sFiveStat{56.46}{0.10} \\
\rowcolor{sFiveReferenceTint}
S$^2$-JEPA, label-free, $\kappa=3$ & \cellcolor{sFiveReferenceCell}\sFiveStat{95.79}{0.04} & \sFiveStat{67.26}{0.35} & \sFiveStat{61.49}{0.41} \\
\midrule
\multicolumn{4}{l}{\textit{ImageNet-100 / ResNet-50}} \\[1pt]
\rowcolor{sFiveDenseTint}
Dense reference & \sFiveStat{25.68}{0.29} & \sFiveStat{84.58}{0.70} & \sFiveStat{78.21}{0.58} \\
\rowcolor{sFiveAutonomousTint}
S$^2$-JEPA, reference-free & \cellcolor{sFiveAutonomousCell}\sFiveStat{96.24}{0.31} & \sFiveStat{84.12}{0.14} & \sFiveStat{75.26}{0.37} \\
\bottomrule
}
\label{tab:s5_long}
\end{table}

\begin{table}[!htbp]
\centering
\caption{\textbf{Transfer after longer pretraining.} Frozen encoder accuracy
(\%) on five downstream datasets after $1000$ CIFAR-100 epochs, with projector
sparsity measured on CIFAR-100 evaluation images. Mean is the average over the
five datasets. Label-free S$^2$-JEPA uses a dense movement reference with
$\kappa=3$.}
\footnotesize
\renewcommand{\arraystretch}{1.12}
\begin{adjustbox}{max width=\linewidth}
\sFiveTabular{14}{lrrrrrrr}{
\toprule
Method & \shortstack{Sparsity\\(\%) $\uparrow$} & DTD $\uparrow$ & CIFAR-10 $\uparrow$ & Flowers $\uparrow$ & Food $\uparrow$ & Pets $\uparrow$ & Mean $\uparrow$ \\
\midrule
\rowcolor{sFiveDenseTint}
Dense reference & $35.55$ & \sFiveStat{35.83}{0.27} & \sFiveStat{77.89}{0.13} & \sFiveStat{54.01}{0.60} & \sFiveStat{26.95}{0.41} & \sFiveStat{35.17}{0.30} & $45.97$ \\
\rowcolor{sFiveReferenceTint}
S$^2$-JEPA, label-free & \cellcolor{sFiveReferenceCell}$95.79$ & \textbf{\boldmath \sFiveStat{37.61}{0.95}} & \textbf{\boldmath \sFiveStat{79.77}{0.16}} & \textbf{\boldmath \sFiveStat{57.22}{0.52}} & \textbf{\boldmath \sFiveStat{29.18}{0.18}} & \textbf{\boldmath \sFiveStat{37.04}{0.40}} & \textbf{48.16} \\
\bottomrule
}
\end{adjustbox}
\label{tab:s5_transfer_long}
\end{table}

\subsection{Transfer and sparsity on new domains}
\label{app:transfer}

\begin{table}[t]
\begin{minipage}[c]{0.52\textwidth}
\caption{\textbf{Retrieval at matched storage on CIFAR-100.} kNN@10 accuracy
(\%) and bytes per image. PCA is fitted on the gallery images of the dense
$\mathcal{RGN}_1(0,\sigma_{\mathrm{GN}})$ projector and stored in fp16; int8
uses per-vector symmetric quantization with one fp16 scale.}
\label{tab:s5_compress}
\end{minipage}\hfill
\begin{minipage}[c]{0.42\textwidth}
\centering
\footnotesize
\renewcommand{\arraystretch}{1.12}
\setlength{\tabcolsep}{3pt}
\resizebox{\linewidth}{!}{%
\begin{tabular}{lrr}
\toprule
Representation & Bytes $\downarrow$ & kNN@10 $\uparrow$ \\
\midrule
Dense, fp16 & $1024$ & \sFiveStat{36.73}{1.01} \\
Dense, int8 & $514$ & \sFiveStat{36.77}{0.93} \\
Dense, PCA-80 & $160$ & \sFiveStat{32.07}{0.42} \\
Dense, PCA-40 & $80$ & \sFiveStat{31.93}{0.60} \\
Dense, PCA-20 & $40$ & \sFiveStat{32.20}{0.82} \\
\rowcolor{sFiveAutonomousTint}
S$^2$-JEPA, reference-free & $87.9$ & \sFiveStat{39.07}{0.40} \\
\bottomrule
\end{tabular}%
}
\end{minipage}
\end{table}

We freeze the CIFAR-100 models and fit linear probes on five downstream
datasets (\cref{tab:s5_transfer_encoder}). S$^2$-JEPA improves mean encoder
accuracy by $8.7$ points over the fixed target and $2.0$ points over annealed
top-$k$, while matching its dense reference. After $1000$ epochs, the
label-free variant is $2.2$ points more accurate on average than the dense
reference (\cref{tab:s5_transfer_long}).

Among models with at least $90\%$ projector sparsity, an S$^2$-JEPA variant
achieves the highest accuracy on each downstream dataset. The reference-free
variant also matches or improves on its dense reference across all five
datasets, although dense VICReg and SimCLR perform best overall
(\cref{tab:s5_transfer_encoder}). Moreover, representations trained at about
$96\%$ sparsity on CIFAR-100 remain $95.1$--$96.0\%$ sparse on each downstream
dataset, whereas the sparsity of dense targets varies by up to ten points
(\cref{tab:s5_domain_sparsity}). S$^2$-JEPA therefore retains its storage
reduction across domains.

\begin{table}[!htbp]
\centering
\fontsize{8}{9.4}\selectfont
\renewcommand{\arraystretch}{1.12}
\begin{adjustbox}{max width=\linewidth}
\sFiveTabular{16}{lrrrrrrr}{
\toprule
Method & \shortstack{Sparsity\\(\%) $\uparrow$} & DTD $\uparrow$ & CIFAR-10 $\uparrow$ & Flowers $\uparrow$ & Food $\uparrow$ & Pets $\uparrow$ & Mean $\uparrow$ \\
\midrule
\multicolumn{8}{l}{\textit{Dense references}} \\[1pt]
\rowcolor{sFiveDenseTint}
SimCLR & $0.00$ & \sFiveStat{36.47}{1.68} & \sFiveStat{78.48}{0.48} & \sFiveStat{52.28}{1.57} & \sFiveStat{29.47}{0.34} & \sFiveStat{37.12}{0.43} & $46.76$ \\
\rowcolor{sFiveDenseTint}
VICReg & $0.00$ & \sFiveStat{37.52}{0.57} & \sFiveStat{80.78}{0.33} & \sFiveStat{57.02}{0.79} & \sFiveStat{30.82}{0.16} & \sFiveStat{38.69}{0.95} & $48.97$ \\
\rowcolor{sFiveDenseTint}
LeJEPA & $0.00$ & \sFiveStat{34.93}{1.13} & \sFiveStat{76.17}{0.24} & \sFiveStat{45.26}{2.21} & \sFiveStat{27.15}{0.25} & \sFiveStat{31.70}{0.86} & $43.04$ \\
\rowcolor{sFiveDenseTint}
$\mathcal{RGN}_{1}(0,\sigma_{\mathrm{GN}})$ & $44.33$ & \sFiveStat{36.47}{0.87} & \sFiveStat{77.95}{0.46} & \sFiveStat{49.61}{0.66} & \sFiveStat{28.24}{0.08} & \sFiveStat{33.64}{0.34} & $45.18$ \\
\rowcolor{sFiveDenseTint}
$\mathcal{RGN}_{2}(0,\sigma_{\mathrm{GN}})$ & $36.21$ & \sFiveStat{36.13}{0.66} & \sFiveStat{77.66}{0.38} & \sFiveStat{49.06}{1.35} & \sFiveStat{28.10}{0.07} & \sFiveStat{32.63}{1.34} & $44.72$ \\
\midrule
\multicolumn{8}{l}{\textit{Sparse baselines}} \\[1pt]
NCL-ReLU & $95.44$ & \sFiveStat{33.58}{0.75} & \sFiveStat{75.38}{0.24} & \sFiveStat{48.80}{0.24} & \sFiveStat{27.42}{0.04} & \sFiveStat{32.46}{0.31} & $43.53$ \\
NCL-RepReLU & $97.15$ & \sFiveStat{33.93}{0.17} & \sFiveStat{76.17}{0.22} & \sFiveStat{49.18}{0.45} & \sFiveStat{27.65}{0.19} & \sFiveStat{32.59}{1.59} & $43.90$ \\
$\mathcal{RGN}_{1}(-2.5,\sigma_{\mathrm{GN}})$ & $95.49$ & \sFiveStat{28.90}{1.50} & \sFiveStat{68.74}{0.57} & \sFiveStat{41.12}{0.81} & \sFiveStat{20.95}{0.66} & \sFiveStat{25.11}{0.44} & $36.96$ \\
Top-$k$, fixed $20$ & $96.09$ & \sFiveStat{34.45}{0.59} & \sFiveStat{76.19}{0.76} & \sFiveStat{45.52}{0.39} & \sFiveStat{26.45}{0.29} & \sFiveStat{30.85}{0.87} & $42.69$ \\
Top-$k$, $512\to20$ & $96.09$ & \sFiveStat{34.95}{0.51} & \sFiveStat{76.80}{0.61} & \sFiveStat{47.64}{0.33} & \sFiveStat{27.34}{0.20} & \sFiveStat{31.72}{1.05} & $43.69$ \\
\midrule
\multicolumn{8}{l}{\textit{S$^2$-JEPA (ours)}} \\[1pt]
\rowcolor{sFiveProbeTint}
Probe-guided & \cellcolor{sFiveProbeCell}$96.17$ & \sFiveStat{36.45}{1.33} & \underline{\sFiveStat{79.41}{0.31}} & \textbf{\boldmath \sFiveStat{53.40}{0.67}} & \textbf{\boldmath \sFiveStat{29.72}{0.33}} & \textbf{\boldmath \sFiveStat{36.73}{0.02}} & \textbf{47.14} \\
\rowcolor{sFiveReferenceTint}
Label-free & \cellcolor{sFiveReferenceCell}$96.02$ & \textbf{\boldmath \sFiveStat{37.34}{1.23}} & \textbf{\boldmath \sFiveStat{79.78}{0.65}} & \underline{\sFiveStat{52.55}{1.29}} & \underline{\sFiveStat{29.40}{0.34}} & \underline{\sFiveStat{34.71}{1.22}} & \underline{46.76} \\
\rowcolor{sFiveAutonomousTint}
Reference-free & \cellcolor{sFiveAutonomousCell}$95.91$ & \underline{\sFiveStat{36.60}{0.77}} & \sFiveStat{78.74}{0.50} & \sFiveStat{50.61}{0.73} & \sFiveStat{28.73}{0.15} & \sFiveStat{33.52}{1.29} & $45.64$ \\
\bottomrule
}
\end{adjustbox}
\caption{\textbf{Transfer of encoder features.} Frozen linear-probe accuracy (\%) on five downstream datasets after $100$ CIFAR-100 pretraining epochs. Sparsity is measured on the pretrained projector\textquotesingle s CIFAR-100 evaluation outputs. Mean is the average over the five datasets. Bold and underline rank methods with at least $90\%$ projector sparsity.}
\label{tab:s5_transfer_encoder}
\end{table}

\begin{table}[!htbp]
\centering
\fontsize{7.5}{9.0}\selectfont
\renewcommand{\arraystretch}{1.12}
\begin{adjustbox}{max width=\linewidth}
\sFiveTabular{16}{lrrrrrrrr}{
\toprule
 & \multicolumn{7}{c}{Projector sparsity (\%) $\uparrow$} & \\
\cmidrule(lr){2-8}
Method / target & \shortstack{CIFAR-100\\in-domain} & DTD & CIFAR-10 & Flowers & Food & Pets & Avg. & \shortstack{Transfer\\acc.\ $\uparrow$} \\
\midrule
\multicolumn{9}{l}{\textit{Dense self-supervised baselines}} \\[1pt]
SimCLR & \sFiveStat{0.00}{0.00} & \sFiveStat{0.00}{0.00} & \sFiveStat{0.00}{0.00} & \sFiveStat{0.00}{0.00} & \sFiveStat{0.00}{0.00} & \sFiveStat{0.00}{0.00} & $0.00$ & $46.76$ \\
VICReg & \sFiveStat{0.00}{0.00} & \sFiveStat{0.00}{0.00} & \sFiveStat{0.00}{0.00} & \sFiveStat{0.00}{0.00} & \sFiveStat{0.00}{0.00} & \sFiveStat{0.00}{0.00} & $0.00$ & $48.97$ \\
LeJEPA & \sFiveStat{0.00}{0.00} & \sFiveStat{0.00}{0.00} & \sFiveStat{0.00}{0.00} & \sFiveStat{0.00}{0.00} & \sFiveStat{0.00}{0.00} & \sFiveStat{0.00}{0.00} & $0.00$ & $43.04$ \\
\midrule
\multicolumn{9}{l}{\textit{Rectified LpJEPA}} \\[1pt]
$\mathcal{RGN}_{1}(0,\sigma_{\mathrm{GN}})$ & \sFiveStat{44.33}{0.09} & \sFiveStat{48.71}{0.60} & \sFiveStat{39.86}{0.21} & \sFiveStat{36.61}{0.62} & \sFiveStat{34.48}{0.31} & \sFiveStat{35.54}{0.07} & $39.04$ & $45.18$ \\
$\mathcal{RGN}_{1}(-2.5,\sigma_{\mathrm{GN}})$ & \sFiveStat{95.49}{0.04} & \sFiveStat{94.64}{0.06} & \sFiveStat{95.47}{0.05} & \sFiveStat{95.56}{0.14} & \sFiveStat{95.30}{0.11} & \sFiveStat{96.04}{0.01} & $95.40$ & $36.96$ \\
$\mathcal{RGN}_{2}(0,\sigma_{\mathrm{GN}})$ & \sFiveStat{36.21}{0.09} & \sFiveStat{41.43}{0.88} & \sFiveStat{31.63}{0.24} & \sFiveStat{28.30}{0.83} & \sFiveStat{25.90}{0.04} & \sFiveStat{27.20}{0.09} & $30.89$ & $44.72$ \\
\midrule
\multicolumn{9}{l}{\textit{Ablation and top-$k$ baselines}} \\[1pt]
Sparsity pacing only & \sFiveStat{95.95}{0.04} & \sFiveStat{95.81}{0.10} & \sFiveStat{95.79}{0.01} & \sFiveStat{96.27}{0.02} & \sFiveStat{96.08}{0.07} & \sFiveStat{96.10}{0.05} & $96.01$ & $42.73$ \\
Fixed top-$k$ & \sFiveStat{96.09}{0.00} & \sFiveStat{96.09}{0.00} & \sFiveStat{96.09}{0.00} & \sFiveStat{96.09}{0.00} & \sFiveStat{96.09}{0.00} & \sFiveStat{96.09}{0.00} & $96.09$ & $42.69$ \\
Annealed top-$k$ & \sFiveStat{96.09}{0.00} & \sFiveStat{96.09}{0.00} & \sFiveStat{96.09}{0.00} & \sFiveStat{96.09}{0.00} & \sFiveStat{96.09}{0.00} & \sFiveStat{96.09}{0.00} & $96.09$ & $43.69$ \\
\midrule
\multicolumn{9}{l}{\textit{S$^2$-JEPA (ours)}} \\[1pt]
\rowcolor{sFiveProbeTint}
Probe-guided & \sFiveStat{96.17}{0.03} & \sFiveStat{95.18}{0.01} & \sFiveStat{95.71}{0.03} & \sFiveStat{96.12}{0.18} & \sFiveStat{96.00}{0.01} & \sFiveStat{95.98}{0.10} & $95.80$ & $47.14$ \\
\rowcolor{sFiveReferenceTint}
Label-free, dense reference & \sFiveStat{96.02}{0.04} & \sFiveStat{95.02}{0.05} & \sFiveStat{95.49}{0.03} & \sFiveStat{96.07}{0.14} & \sFiveStat{95.68}{0.04} & \sFiveStat{95.79}{0.09} & $95.61$ & $46.76$ \\
\rowcolor{sFiveAutonomousTint}
Reference-free & \sFiveStat{95.91}{0.02} & \sFiveStat{95.05}{0.04} & \sFiveStat{95.46}{0.01} & \sFiveStat{95.97}{0.10} & \sFiveStat{95.60}{0.13} & \sFiveStat{95.81}{0.05} & $95.58$ & $45.64$ \\
\bottomrule
}
\end{adjustbox}
\caption{\textbf{Projector sparsity across downstream datasets.} Percentage of zero entries ($\uparrow$) on each dataset\textquotesingle s test images, using the same frozen CIFAR-100/ResNet-18 checkpoint across all columns. Means and sample standard deviations use three runs, and all models train for $100$ epochs. All projector outputs have $512$ coordinates. Avg.\ is the mean sparsity over the five downstream datasets, and Transfer acc.\ is the mean frozen encoder accuracy over the same datasets from \cref{tab:s5_transfer_encoder}.}
\label{tab:s5_domain_sparsity}
\end{table}

\subsection{Representation quality}
\label{app:codes}

\begin{table}[t]
\centering
\caption{\textbf{Pairwise dependence between projector coordinates.} Normalized
HSIC on a class-balanced subset of $1000$ CIFAR-100 test images after $100$
ResNet-18 epochs. The mean covers off-diagonal pairs with defined bandwidths
and positive self-HSIC; valid coordinates are non-constant on the subset.
Values are means and sample standard deviations over three runs, with nHSIC
scaled by $10^3$. Sparsity is measured on the same subset. Encoder and
projector columns report frozen linear-probe accuracy (\%) on the full
CIFAR-100 test set, as in \cref{tab:s5_cifar}.}
\fontsize{8.0}{9.1}\selectfont
\renewcommand{\arraystretch}{1.12}
\sFiveTabular{12}{lrrrrr}{
\toprule
Method / target & \shortstack{Subset sparsity\\(\%) $\uparrow$} & \shortstack{Valid coordinates\\of $512$} & $10^3\,\mathrm{nHSIC}\downarrow$ & Encoder $\uparrow$ & Projector $\uparrow$ \\
\midrule
\multicolumn{6}{l}{\textit{Dense self-supervised baselines}} \\[1pt]
SimCLR & \sFiveStat{0.00}{0.00} & \sFiveStat{512.00}{0.00} & \sFiveStat{12.24}{0.22} & $60.70$ & $54.96$ \\
VICReg & \sFiveStat{0.00}{0.00} & \sFiveStat{512.00}{0.00} & \sFiveStat{30.95}{0.43} & $63.04$ & $55.64$ \\
LeJEPA & \sFiveStat{0.00}{0.00} & \sFiveStat{512.00}{0.00} & \sFiveStat{16.91}{0.14} & $54.87$ & $44.88$ \\
\midrule
\multicolumn{6}{l}{\textit{Nonnegative self-supervised baselines}} \\[1pt]
NCL-ReLU & \sFiveStat{95.39}{0.07} & \sFiveStat{181.67}{8.39} & \sFiveStat{8.74}{0.11} & $52.90$ & $46.55$ \\
NCL-RepReLU & \sFiveStat{96.10}{0.19} & \sFiveStat{293.00}{21.07} & \sFiveStat{7.92}{0.20} & $53.88$ & $42.33$ \\
\midrule
\multicolumn{6}{l}{\textit{Rectified LpJEPA, $p=1$}} \\[1pt]
$\mathcal{RGN}_{1}(1.0,\sigma_{\mathrm{GN}})$ & \sFiveStat{9.86}{0.07} & \sFiveStat{512.00}{0.00} & \sFiveStat{16.78}{0.07} & $57.83$ & $46.72$ \\
$\mathcal{RGN}_{1}(0.5,\sigma_{\mathrm{GN}})$ & \sFiveStat{21.91}{0.34} & \sFiveStat{512.00}{0.00} & \sFiveStat{17.08}{0.09} & $58.19$ & $48.35$ \\
$\mathcal{RGN}_{1}(0,\sigma_{\mathrm{GN}})$ & \sFiveStat{43.83}{0.06} & \sFiveStat{512.00}{0.00} & \sFiveStat{18.21}{0.06} & $57.24$ & $48.13$ \\
$\mathcal{RGN}_{1}(-0.5,\sigma_{\mathrm{GN}})$ & \sFiveStat{65.54}{0.23} & \sFiveStat{512.00}{0.00} & \sFiveStat{19.48}{0.08} & $56.01$ & $47.24$ \\
$\mathcal{RGN}_{1}(-1.0,\sigma_{\mathrm{GN}})$ & \sFiveStat{84.05}{0.04} & \sFiveStat{512.00}{0.00} & \sFiveStat{17.60}{0.08} & $54.17$ & $43.95$ \\
$\mathcal{RGN}_{1}(-1.5,\sigma_{\mathrm{GN}})$ & \sFiveStat{91.46}{0.02} & \sFiveStat{512.00}{0.00} & \sFiveStat{12.91}{0.04} & $52.68$ & $41.21$ \\
$\mathcal{RGN}_{1}(-2.0,\sigma_{\mathrm{GN}})$ & \sFiveStat{94.31}{0.02} & \sFiveStat{512.00}{0.00} & \sFiveStat{10.35}{0.01} & $49.14$ & $37.31$ \\
$\mathcal{RGN}_{1}(-2.5,\sigma_{\mathrm{GN}})$ & \sFiveStat{95.51}{0.03} & \sFiveStat{511.67}{0.58} & \sFiveStat{9.56}{0.10} & $44.56$ & $32.28$ \\
$\mathcal{RGN}_{1}(-3.0,\sigma_{\mathrm{GN}})$ & \sFiveStat{96.30}{0.02} & \sFiveStat{511.00}{1.00} & \sFiveStat{9.38}{0.18} & $35.31$ & $23.79$ \\
\midrule
\multicolumn{6}{l}{\textit{Rectified LpJEPA, $p=2$}} \\[1pt]
$\mathcal{RGN}_{2}(0,\sigma_{\mathrm{GN}})$ & \sFiveStat{35.62}{0.14} & \sFiveStat{512.00}{0.00} & \sFiveStat{18.07}{0.12} & $57.58$ & $48.16$ \\
$\mathcal{RGN}_{2}(-2.0,\sigma_{\mathrm{GN}})$ & \sFiveStat{94.24}{0.07} & \sFiveStat{505.33}{7.23} & \sFiveStat{10.48}{0.05} & $38.27$ & $27.59$ \\
$\mathcal{RGN}_{2}(-2.25,\sigma_{\mathrm{GN}})$ & \sFiveStat{95.46}{0.02} & \sFiveStat{490.00}{1.00} & \sFiveStat{10.00}{0.13} & $31.80$ & $22.56$ \\
$\mathcal{RGN}_{2}(-2.5,\sigma_{\mathrm{GN}})$ & \sFiveStat{96.14}{0.16} & \sFiveStat{497.33}{9.45} & \sFiveStat{10.45}{0.22} & $27.19$ & $18.76$ \\
\midrule
\multicolumn{6}{l}{\textit{S$^2$-JEPA (ours)}} \\[1pt]
\rowcolor{sFiveProbeTint}
Probe-guided & \sFiveStat{96.21}{0.02} & \sFiveStat{512.00}{0.00} & \sFiveStat{7.61}{0.13} & $60.75$ & $48.83$ \\
\rowcolor{sFiveReferenceTint}
Label-free, dense reference & \sFiveStat{96.04}{0.02} & \sFiveStat{512.00}{0.00} & \sFiveStat{7.95}{0.12} & $60.62$ & $48.38$ \\
\rowcolor{sFiveAutonomousTint}
Reference-free & \sFiveStat{95.92}{0.01} & \sFiveStat{512.00}{0.00} & \sFiveStat{8.40}{0.08} & $58.97$ & $46.73$ \\
\bottomrule
}
\label{tab:s5_dependence}
\end{table}

\Cref{tab:s5_code_controls} reports retrieval results on STL-10.
Reference-free S$^2$-JEPA matches dense kNN@1 accuracy and is one point lower
on kNN@10 while using $13\times$ less storage. At similar sparsity, its kNN
accuracy is $8$--$9$ points higher than the fixed target, and its codes have
the highest purity. \Cref{tab:s5_dependence} measures dependence between
projector coordinates using normalized HSIC. S$^2$-JEPA has lower coordinate
dependence than all dense baselines and fixed Rectified LpJEPA targets. The NCL
variants reach similar dependence, but only $182$ and $293$ of their $512$
coordinates are non-constant, respectively, whereas S$^2$-JEPA uses all $512$. Compressing the dense codes instead does not reach the same point
(\cref{tab:s5_compress}). PCA to $20$--$80$ dimensions lowers kNN@10 accuracy
by $4.5$--$4.8$ points, and int8 quantization keeps accuracy but needs about
$6\times$ more storage than S$^2$-JEPA.

\begin{table}[t]
\centering
\caption{\textbf{Projector retrieval on STL-10.} Evaluation sparsity,
active coordinates per image, kNN accuracy with a $7200/800$ gallery/query
split, purity@$64$ (defined in \cref{tab:s5_target_codes}),
 coordinates never active,
and bytes per image (fp16 values, uint16 indices, and an int32 row pointer for
sparse outputs; fp16 values for dense outputs). All outputs have $512$
coordinates. Accuracy, sparsity, and purity are percentages.}
\fontsize{7.8}{9.2}\selectfont
\renewcommand{\arraystretch}{1.12}
\sFiveTabular{16}{lrrrrrrr}{
\toprule
Representation & \shortstack{Sparsity\\(\%) $\uparrow$} & Active & kNN@1 $\uparrow$ & kNN@10 $\uparrow$ & Purity $\uparrow$ & Unused $\downarrow$ & Bytes $\downarrow$ \\
\midrule
\rowcolor{sFiveDenseTint}
$\mathcal{RGN}_{1}(0,\sigma_{\mathrm{GN}})$ & $42.37$ & $295.1$ & \sFiveStat{69.54}{1.92} & \sFiveStat{74.58}{0.59} & \sFiveStat{12.66}{0.04} & $0.0$ & $1024.0$ \\
$\mathcal{RGN}_{1}(-2.5,\sigma_{\mathrm{GN}})$ & $96.12$ & $19.9$ & \sFiveStat{61.46}{0.44} & \sFiveStat{64.96}{0.52} & \sFiveStat{56.56}{0.72} & $0.0$ & $83.5$ \\
\rowcolor{sFiveAutonomousTint}
S$^2$-JEPA, reference-free & \cellcolor{sFiveAutonomousCell}$96.34$ & $18.8$ & \sFiveStat{69.63}{0.98} & \sFiveStat{73.54}{0.69} & \sFiveStat{59.96}{2.54} & $0.0$ & $79.0$ \\
\bottomrule
}
\label{tab:s5_code_controls}
\end{table}

\subsection{\rev{Comparison with a sparse autoencoder}}
\label{app:sae}

\begingroup
An SAE is fitted after
pretraining to reconstruct fixed features through a sparse bottleneck, so its
code keeps whatever the dense features contain. S$^2$-JEPA learns its code
during pretraining, with an invariance objective and a distribution-matching
term that pushes coordinates towards independence. In line with this,
S$^2$-JEPA has lower coordinate dependence than all dense baselines and all
fixed Rectified LpJEPA targets (\cref{tab:s5_dependence}). For a direct
comparison, we fit a TopK SAE with the AuxK dead-latent loss
\citep{gao2024}, using the public implementation of \citet{csr2025}, on the
$512$-dimensional encoder features of dense Rectified LpJEPA ($\mu=0$), with
$2048$ latents and $k=20$. We select its configuration from a grid by probe
accuracy, which favors the SAE. \Cref{tab:sae} uses CIFAR-100 and the
protocol of \cref{tab:s5_target_codes}. The SAE reconstructs its inputs well
(fraction of variance unexplained $0.129\pm0.001$ on the test set), yet
$1749$ of its $2048$ latents never fire on the test set. Both S$^2$-JEPA codes
have about twice the purity of the SAE code and use every coordinate. Fitting
the SAE on projector outputs instead lowers its probe accuracy to
$43.98\pm0.29$. An SAE also leaves the encoder unchanged, whereas S$^2$-JEPA
improves it over the dense model (\cref{tab:s5_cifar}).
\endgroup

\begin{table}[h]
\centering

\caption{\rev{\textbf{Sparse autoencoder vs.\ S$^2$-JEPA codes} on CIFAR-100
with about $20$ active coordinates. Probe is projector-code linear-probe
accuracy (\%); kNN@1, purity@64 and never-active units follow
\cref{tab:s5_target_codes}. Means and sample standard deviations over three
runs.}}
\label{tab:sae}
\fontsize{8.0}{9.1}\selectfont
\renewcommand{\arraystretch}{1.12}
\setlength{\tabcolsep}{4pt}
\begin{adjustbox}{max width=\linewidth}
\begin{tabular}{@{}llcccc@{}}
\toprule
Code & Runs needed & Probe $\uparrow$ & kNN@1 $\uparrow$ & Purity@64 $\uparrow$ & Never active $\downarrow$ \\
\midrule
TopK SAE + AuxK & dense run + SAE fit & \sFiveStat{47.33}{0.55} & \sFiveStat{33.43}{0.49} & \sFiveStat{3.84}{0.13} & $1749\pm22$ / $2048$ \\
S$^2$-JEPA, label-free & dense reference + S$^2$-JEPA & \sFiveStat{\mathbf{48.38}}{0.17} & \sFiveStat{\mathbf{37.03}}{1.40} & \sFiveStat{\mathbf{8.17}}{0.14} & $\mathbf{0}$ / $512$ \\
S$^2$-JEPA, reference-free & one run & \sFiveStat{46.73}{0.35} & \sFiveStat{33.80}{1.61} & \sFiveStat{8.09}{0.20} & $\mathbf{0}$ / $512$ \\
\bottomrule
\end{tabular}
\end{adjustbox}
\end{table}

\subsection{\rev{Results on ImageNet-1K}}
\label{app:in1k}

\rev{We train ResNet-50 on ImageNet-1K for $100$ epochs and compare
reference-free S$^2$-JEPA with Rectified LpJEPA at its default target
($\mu=0$) and at the fixed sparse target $\mu=-2.5$. S$^2$-JEPA uses the same
controller constants as in every other setting (\cref{tab:constants}).
\Cref{tab:s5_in1k} reports linear-probe and low-label accuracy, and
\cref{tab:s5_in1k_transfer} gives frozen encoder transfer to the five datasets
of \cref{tab:s5_transfer_encoder} plus CIFAR-100. S$^2$-JEPA improves on the
fixed target on every dataset, by $8.3$ points on average, and stays within
$1.0$ point of the default target on each one.}

\rev{For retrieval (\cref{tab:s5_speedup}), the gallery holds all $1.28$M training
images and queries come from the validation set. Both indexes store the same
S$^2$-JEPA codes, once as a dense fp16 matrix and once as a sparse matrix, and
use exact cosine search, so they return identical neighbors. Timings are
medians over $200$ queries on one H200 node, with $16$ CPU threads for dense
search and a single thread for the sparse index. On CPU, the speed-up is
$3.1\times$ at $10$k images, $8.3\times$ at $126$k, and $11.4\times$ at
$1.28$M; on GPU it is $1.5\times$ at $126$k and $3.1\times$ at $1.28$M.
Throughput on one CPU stream rises from $11.7$ to $133$ queries per second, and
a linear classifier on the code takes $31$\,$\mu$s instead of $110$\,$\mu$s per
input on CPU.}

\begin{table}[!htbp]
\centering
\caption{\rev{\textbf{Transfer after ImageNet-1K pretraining.} Frozen encoder
linear-probe accuracy (\%) on six downstream datasets after $100$ ImageNet-1K
epochs with ResNet-50. Means and sample standard deviations over three runs.}}
\label{tab:s5_in1k_transfer}
\begingroup

\fontsize{7.8}{9.2}\selectfont
\renewcommand{\arraystretch}{1.15}
\setlength{\tabcolsep}{4pt}
\renewcommand{\sFiveStat}[2]{$#1_{\pm #2}$}
\begin{adjustbox}{max width=\textwidth}
\begin{tabular}{@{}lccccccc@{}}
\toprule
Method & DTD & CIFAR-10 & CIFAR-100 & Flowers & Food-101 & Pets & Mean \\
\midrule
\rowcolor{sFiveDenseTint}
Rect.\ LpJEPA, default ($\mu=0$) & \sFiveStat{72.91}{0.53} & \sFiveStat{86.78}{1.26} & \sFiveStat{66.92}{1.12} & \sFiveStat{89.55}{0.08} & \sFiveStat{66.21}{0.17} & \sFiveStat{79.04}{0.71} & $76.90$ \\
Rect.\ LpJEPA, fixed ($\mu=-2.5$) & \sFiveStat{64.55}{0.21} & \sFiveStat{79.17}{0.26} & \sFiveStat{58.24}{0.34} & \sFiveStat{81.60}{0.19} & \sFiveStat{58.46}{0.20} & \sFiveStat{67.73}{0.33} & $68.29$ \\
\rowcolor{sFiveAutonomousTint}
S$^2$-JEPA, reference-free & \sFiveStat{73.12}{0.22} & \sFiveStat{86.31}{0.20} & \sFiveStat{66.78}{0.27} & \sFiveStat{88.56}{0.32} & \sFiveStat{65.92}{0.19} & \sFiveStat{78.76}{0.24} & $76.58$ \\
\bottomrule
\end{tabular}
\end{adjustbox}
\endgroup
\end{table}

\end{document}